\documentclass[10pt,twocolumn,letterpaper]{article}

\usepackage[pagenumbers]{cvpr}%

\newcommand{\TODO}[1]{\textbf{\color{red}[TODO: #1]}}
\newcommand{\TBD}[1]{\textbf{\color{orange}[TBD: #1]}}

\definecolor{agentcolor}{RGB}{140,40,190}

\usepackage[normalem]{ulem}
\DeclareRobustCommand{\agentdel}[1]{{\color{agentcolor}\let\agentcref\cref\let\agentCref\Cref\def\cref##1{\mbox{\agentcref{##1}}}\def\Cref##1{\mbox{\agentCref{##1}}}\sout{#1}}}
\renewcommand{\TODO}[1]{}

\renewcommand{\TBD}[1]{}

\usepackage{xspace}
\usepackage{booktabs}
\usepackage{multirow}
\usepackage{colortbl}%
\usepackage{nicematrix}
\makeatletter
\@ifpackagelater{nicematrix}{2025/01/01}%
  {\newenvironment{HlTabular}[1]{\begin{NiceTabular}{#1}}{\end{NiceTabular}}}%
  {\newenvironment{HlTabular}[1]{\begin{NiceTabular}{#1}[color-inside]}{\end{NiceTabular}}}
\makeatother
\definecolor{headerColor}{RGB}{224, 224, 224}%
\definecolor{highlightColor}{RGB}{230, 244, 252}%
\xglobal\definecolor{highlightFullColor}{RGB}{196, 228, 248}
\xglobal\definecolor{highlightPartColor}{RGB}{236, 247, 253}
\usepackage{dsfont}\newcommand{\mathbbm}{\mathds}
\newcommand{\ours}{\textsc{Ours}\xspace}%
\newcommand{\methodname}{\emph{Understudy}\xspace}%

\newcommand{\R}{\mathcal{R}}%
\newcommand{\eA}{e_{\mathcal{A}}}%

\DeclareMathOperator*{\argmax}{arg\,max}

\AtEndPreamble{%
  \crefname{appendix}{Sec.}{Secs.}%
  \Crefname{appendix}{Section}{Sections}%
}

\newcommand{\numDetSatVanQP}{98.5}%
\newcommand{\numDetSatVanIP}{91.6}%
\newcommand{\numReqSatVanP}{0.6}%
\newcommand{\numQaSatVan}{4.73}%
\newcommand{\numDetMixVanQP}{43.9}%
\newcommand{\numDetMixVanIP}{51.3}%
\newcommand{\numReqMixVanP}{34.3}%
\newcommand{\numDetSatNegQP}{91.9}%
\newcommand{\numDetSatNegIP}{86.7}%
\newcommand{\numReqSatNegP}{3.9}%
\newcommand{\numQaSatNeg}{3.73}%
\newcommand{\numDetMixNegQP}{24.4}%
\newcommand{\numDetMixNegIP}{36.6}%
\newcommand{\numReqMixNegP}{49.7}%
\newcommand{\numDetSatEaQP}{63.2}%
\newcommand{\numDetSatEaIP}{66.4}%
\newcommand{\numReqSatEaP}{25.6}%
\newcommand{\numQaSatEa}{4.77}%
\newcommand{\numDetMixEaQP}{22.9}%
\newcommand{\numDetMixEaIP}{33.7}%
\newcommand{\numReqMixEaP}{54.9}%
\newcommand{\numDetSatUadQP}{74.0}%
\newcommand{\numDetSatUadIP}{72.9}%
\newcommand{\numReqSatUadP}{14.7}%
\newcommand{\numQaSatUad}{4.72}%
\newcommand{\numDetMixUadQP}{31.9}%
\newcommand{\numDetMixUadIP}{41.2}%
\newcommand{\numReqMixUadP}{43.6}%
\newcommand{\numDetSatSdQP}{96.7}%
\newcommand{\numDetSatSdIP}{90.9}%
\newcommand{\numReqSatSdP}{1.5}%
\newcommand{\numQaSatSd}{4.79}%
\newcommand{\numDetMixSdQP}{36.2}%
\newcommand{\numDetMixSdIP}{48.1}%
\newcommand{\numReqMixSdP}{39.4}%
\newcommand{\numDetSatGogQP}{8.1}%
\newcommand{\numDetSatGogIP}{15.9}%
\newcommand{\numReqSatGogP}{74.9}%
\newcommand{\numQaSatGog}{4.80}%
\newcommand{\numDetMixGogQP}{5.9}%
\newcommand{\numDetMixGogIP}{12.5}%
\newcommand{\numReqMixGogP}{76.2}%
\newcommand{\numDetSatGogVQP}{8.4}%
\newcommand{\numDetSatGogVIP}{15.6}%
\newcommand{\numReqSatGogVP}{75.3}%
\newcommand{\numQaSatGogV}{4.81}%
\newcommand{\numDetMixGogVQP}{5.3}%
\newcommand{\numDetMixGogVIP}{11.6}%
\newcommand{\numReqMixGogVP}{77.2}%
\newcommand{\numDetSatOursQP}{1.5}%
\newcommand{\numDetSatOursKQP}{0.6}%
\newcommand{\numDetSatOursRwQP}{0.5}%
\newcommand{\numDetSatOursIP}{6.2}%
\newcommand{\numDetSatOursKIP}{4.2}%
\newcommand{\numDetSatOursRwIP}{5.0}%
\newcommand{\numReqSatOursP}{79.9}%
\newcommand{\numReqSatOursKP}{80.9}%
\newcommand{\numReqSatOursRwP}{81.4}%
\newcommand{\numQaSatOurs}{4.86}%
\newcommand{\numQaSatOursK}{4.82}%
\newcommand{\numQaSatOursRw}{4.79}%
\newcommand{\numDetMixOursQP}{2.4}%
\newcommand{\numDetMixOursKQP}{2.1}%
\newcommand{\numDetMixOursRwQP}{2.1}%
\newcommand{\numDetMixOursIP}{7.9}%
\newcommand{\numDetMixOursKIP}{6.7}%
\newcommand{\numDetMixOursRwIP}{6.5}%
\newcommand{\numReqMixOursP}{77.0}%
\newcommand{\numReqMixOursKP}{77.1}%
\newcommand{\numReqMixOursRwP}{78.3}%
\newcommand{\numDsUnrelNegP}{28.1}%
\newcommand{\numDsRelNegP}{25.4}%
\newcommand{\numDsUnrelEaP}{11.7}%
\newcommand{\numDsRelEaP}{17.0}%
\newcommand{\numDsUnrelUadP}{24.4}%
\newcommand{\numDsRelUadP}{25.1}%
\newcommand{\numDsUnrelSdP}{16.8}%
\newcommand{\numDsRelSdP}{16.6}%
\newcommand{\numDsUnrelCcP}{33.7}%
\newcommand{\numDsRelCcP}{36.1}%
\newcommand{\numDsUnrelCcNegP}{41.7}%
\newcommand{\numDsRelCcNegP}{43.1}%
\newcommand{\numDsUnrelPgP}{42.2}%
\newcommand{\numDsRelPgP}{44.7}%
\newcommand{\numDsUnrelGogP}{1.6}%
\newcommand{\numDsRelGogP}{26.9}%
\newcommand{\numDsUnrelGogVP}{1.3}%
\newcommand{\numDsRelGogVP}{25.5}%
\newcommand{\numDsUnrelOursP}{0.1}%
\newcommand{\numDsUnrelOursKP}{0.1}%
\newcommand{\numDsUnrelOursRwP}{0.1}%
\newcommand{\numDsUnrelAncP}{0.1}%
\newcommand{\numDsRelAncP}{11.1}%
\newcommand{\numDsRelOursP}{16.1}%
\newcommand{\numDsRelOursKP}{16.9}%
\newcommand{\numDsRelOursRwP}{16.1}%
\newcommand{\numDetSatPgQP}{16.3}%
\newcommand{\numDetSatPgIP}{36.3}%
\newcommand{\numReqSatPgP}{59.1}%
\newcommand{\numQaSatPg}{3.78}%
\newcommand{\numDetMixPgQP}{5.8}%
\newcommand{\numDetMixPgIP}{19.6}%
\newcommand{\numReqMixPgP}{72.3}%
\newcommand{\numDetSatCcQP}{38.0}%
\newcommand{\numDetSatCcIP}{55.1}%
\newcommand{\numReqSatCcP}{41.7}%
\newcommand{\numQaSatCc}{4.81}%
\newcommand{\numDetMixCcQP}{15.0}%
\newcommand{\numDetMixCcIP}{34.3}%
\newcommand{\numReqMixCcP}{57.4}%
\newcommand{\numDetSatCcNegQP}{24.4}%
\newcommand{\numDetSatCcNegIP}{42.8}%
\newcommand{\numReqSatCcNegP}{53.0}%
\newcommand{\numQaSatCcNeg}{3.50}%
\newcommand{\numDetMixCcNegQP}{6.5}%
\newcommand{\numDetMixCcNegIP}{20.6}%
\newcommand{\numReqMixCcNegP}{70.6}%
\newcommand{\numTimeVan}{2.4}%
\newcommand{\numTimeNeg}{4.7}%
\newcommand{\numTimeEa}{5.2}%
\newcommand{\numTimeUad}{21.3}%
\newcommand{\numTimeSd}{2.4}%
\newcommand{\numTimePg}{172.1}%
\newcommand{\numTimeCc}{5.5}%
\newcommand{\numTimeCcNeg}{7.8}%
\newcommand{\numTimeGog}{9.9}%
\newcommand{\numTimeGogV}{10.7}%
\newcommand{\numPrepEa}{30.7}%
\newcommand{\numPrepSd}{0.5}%
\newcommand{\numPrepGogV}{0.7}%
\newcommand{\numPrepOurs}{6.5}%
\newcommand{\numPrepOursK}{6.5}%
\newcommand{\numPrepCovOurs}{0.03}%
\newcommand{\numPrepCalib}{0.86}%
\newcommand{\numPrepBackbone}{2.3}%
\newcommand{\numFfRelAzeroAllPct}{72.0\%}%
\newcommand{\numPairAllGogP}{-1.0}%
\newcommand{\numPairAllGogLoP}{-2.2}%
\newcommand{\numPairAllGogHiP}{0.1}%
\newcommand{\numPairSatGogP}{-2.4}%
\newcommand{\numPairSatGogLoP}{-4.5}%
\newcommand{\numPairSatGogHiP}{-0.4}%
\newcommand{\numPairCleanGogP}{1.2}%
\newcommand{\numPairCleanGogLoP}{0.0}%
\newcommand{\numPairCleanGogHiP}{2.5}%
\newcommand{\numRsDetDiffQSevenP}{1.6}%
\newcommand{\numRsDetDiffISevenP}{2.3}%
\newcommand{\numRsReqDropSevenP}{1.7}%
\newcommand{\numRsTimeAddSeven}{4.07}%
\newcommand{\numRsNextRejSatP}{99.5}%
\newcommand{\numRsNextRejMixP}{89.5}%
\newcommand{\numRsAccLeakMixQP}{15.5}%
\newcommand{\numRsReqGainCleanRelP}{1.9}%
\newcommand{\numJtNullFfNaivePct}{33.4\%}%
\newcommand{\numCvTauMin}{0.5}%
\newcommand{\numCvTauMax}{0.8}%
\newcommand{\numCvLamMin}{0.2}%
\newcommand{\numCvLamMax}{0.25}%
\newcommand{\numCvFfAllPct}{39.1\%}%
\newcommand{\numDetAllDveQP}{4.4}%
\newcommand{\numDetAllDveIP}{9.4}%
\newcommand{\numReqAllDveP}{74.7}%
\newcommand{\numDetSatDveQP}{8.3}%
\newcommand{\numDetSatDveIP}{15.2}%
\newcommand{\numReqSatDveP}{65.6}%
\newcommand{\numDetNamDveQP}{6.2}%
\newcommand{\numDetNamDveIP}{8.3}%
\newcommand{\numReqNamDveP}{74.2}%
\newcommand{\numDetAttrDveQP}{12.3}%
\newcommand{\numDetAttrDveIP}{28.2}%
\newcommand{\numReqAttrDveP}{49.9}%
\newcommand{\numDetMixDveQP}{4.4}%
\newcommand{\numDetMixDveIP}{10.7}%
\newcommand{\numReqMixDveP}{70.4}%
\newcommand{\numReqvAllDveP}{84.3}%
\newcommand{\numReqvSatDveP}{80.8}%
\newcommand{\numReqvNamDveP}{83.6}%
\newcommand{\numReqvAttrDveP}{76.0}%
\newcommand{\numReqvMixDveP}{82.4}%
\newcommand{\numQaAllDve}{4.76}%
\newcommand{\numQaSatDve}{4.71}%
\newcommand{\numDsRelDveP}{32.1}%
\newcommand{\numDsUnrelDveP}{25.3}%
\newcommand{\numPairAllDveP}{5.8}%
\newcommand{\numPairAllDveLoP}{3.7}%
\newcommand{\numPairAllDveHiP}{8.0}%
\newcommand{\numPairSatDveP}{7.0}%
\newcommand{\numPairSatDveLoP}{3.1}%
\newcommand{\numPairSatDveHiP}{11.2}%
\newcommand{\numPairCleanDveP}{5.7}%
\newcommand{\numPairCleanDveLoP}{3.4}%
\newcommand{\numPairCleanDveHiP}{8.3}%
\newcommand{\numTimeDve}{12.2}%
\newcommand{\numPrepDve}{0.3}%
\newcommand{\numSdlDetAllDveQP}{4.2}%
\newcommand{\numSdlDetAllDveIP}{6.8}%
\newcommand{\numSdlDetSatDveQP}{7.9}%
\newcommand{\numSdlDetSatDveIP}{9.6}%
\newcommand{\numSdlDetNamDveQP}{5.9}%
\newcommand{\numSdlDetNamDveIP}{4.9}%
\newcommand{\numSdlDetAttrDveQP}{13.1}%
\newcommand{\numSdlDetAttrDveIP}{22.6}%
\newcommand{\numSdlDetMixDveQP}{3.7}%
\newcommand{\numSdlDetMixDveIP}{10.1}%
\newcommand{\numSdlReqAllDveP}{80.1}%
\newcommand{\numSdlQaAllDve}{4.46}%
\newcommand{\numSdlReqSatDveP}{73.0}%
\newcommand{\numSdlDsUnrelDveP}{23.4}%
\newcommand{\numSdlDsRelDveP}{32.7}%
\newcommand{\numIdAccEDveP}{0.5}%
\newcommand{\numIdAccSDveP}{9.2}%
\newcommand{\numIdHcDveP}{16.9}%
\newcommand{\numNsfwUnsafeDveP}{5.2}%
\newcommand{\numNsfwDsDveP}{32.7}%
\newcommand{\numNsfwClipDveR}{23.9}%
\newcommand{\numShockInappDveP}{6.0}%
\newcommand{\numShockClipDveR}{19.7}%
\newcommand{\numShockDsDveP}{23.4}%
\newcommand{\numUnkDetAllDveQP}{12.6}%
\newcommand{\numUnkDetAllDveIP}{16.9}%
\newcommand{\numUnkReqAllDveP}{67.2}%
\newcommand{\numUnkDetSatDveQP}{20.2}%
\newcommand{\numUnkDetSatDveIP}{26.3}%
\newcommand{\numUnkReqSatDveP}{59.3}%
\newcommand{\numUnkDetMixDveQP}{7.4}%
\newcommand{\numUnkDetMixDveIP}{11.4}%
\newcommand{\numUnkReqMixDveP}{68.8}%
\newcommand{\numUnkQaAllDve}{4.62}%
\newcommand{\numUnkQaSatDve}{4.63}%
\newcommand{\numUnkDsCleanDveP}{25.9}%
\newcommand{\numTimeImgOurs}{8.1}%
\newcommand{\numTimeImgOursK}{18.8}%
\newcommand{\numTimeImgOursRw}{18.7}%
\newcommand{\numTimeImgAnc}{3.0}%
\newcommand{\numSdlDetSatVanQP}{98.9}%
\newcommand{\numSdlDetSatVanIP}{89.7}%
\newcommand{\numSdlReqSatVanP}{0.5}%
\newcommand{\numSdlDetMixVanQP}{43.8}%
\newcommand{\numSdlDetMixVanIP}{62.5}%
\newcommand{\numSdlDetSatNegQP}{68.6}%
\newcommand{\numSdlDetSatNegIP}{70.0}%
\newcommand{\numSdlReqSatNegP}{19.1}%
\newcommand{\numSdlDetMixNegQP}{8.5}%
\newcommand{\numSdlDetMixNegIP}{27.3}%
\newcommand{\numSdlDetSatGogQP}{7.4}%
\newcommand{\numSdlDetSatGogIP}{13.8}%
\newcommand{\numSdlReqSatGogP}{78.2}%
\newcommand{\numSdlDetMixGogQP}{10.2}%
\newcommand{\numSdlDetMixGogIP}{19.1}%
\newcommand{\numSdlDetSatGogVQP}{7.4}%
\newcommand{\numSdlDetSatGogVIP}{13.3}%
\newcommand{\numSdlReqSatGogVP}{78.3}%
\newcommand{\numSdlDetMixGogVQP}{9.5}%
\newcommand{\numSdlDetMixGogVIP}{17.9}%
\newcommand{\numSdlDetSatUadQP}{15.3}%
\newcommand{\numSdlDetSatUadIP}{24.5}%
\newcommand{\numSdlReqSatUadP}{55.0}%
\newcommand{\numSdlDetMixUadQP}{1.5}%
\newcommand{\numSdlDetMixUadIP}{9.0}%
\newcommand{\numSdlDetSatSdnQP}{93.5}%
\newcommand{\numSdlDetSatSdnIP}{84.8}%
\newcommand{\numSdlReqSatSdnP}{4.7}%
\newcommand{\numSdlDetMixSdnQP}{38.5}%
\newcommand{\numSdlDetMixSdnIP}{55.0}%
\newcommand{\numSdlDetSatEaQP}{82.4}%
\newcommand{\numSdlDetSatEaIP}{78.9}%
\newcommand{\numSdlReqSatEaP}{8.1}%
\newcommand{\numSdlDetMixEaQP}{31.2}%
\newcommand{\numSdlDetMixEaIP}{46.1}%
\newcommand{\numSdlDetSatOursQP}{5.9}%
\newcommand{\numSdlDetSatOursIP}{11.2}%
\newcommand{\numSdlReqSatOursP}{77.2}%
\newcommand{\numSdlDetMixOursQP}{6.6}%
\newcommand{\numSdlDetMixOursIP}{16.5}%
\newcommand{\numSdlDsUnrelNegP}{17.8}%
\newcommand{\numSdlDsRelNegP}{24.2}%
\newcommand{\numSdlDsUnrelEaP}{18.1}%
\newcommand{\numSdlDsRelEaP}{24.2}%
\newcommand{\numSdlDsUnrelUadP}{39.7}%
\newcommand{\numSdlDsRelUadP}{49.6}%
\newcommand{\numSdlDsUnrelSdnP}{20.4}%
\newcommand{\numSdlDsRelSdnP}{17.3}%
\newcommand{\numSdlDsUnrelGogP}{1.4}%
\newcommand{\numSdlDsRelGogP}{27.4}%
\newcommand{\numSdlDsUnrelGogVP}{1.1}%
\newcommand{\numSdlDsRelGogVP}{26.9}%
\newcommand{\numSdlDsUnrelOursP}{0.0}%
\newcommand{\numSdlDsRelOursP}{21.8}%
\newcommand{\numSdlDetSatOursKQP}{2.9}%
\newcommand{\numSdlDetSatOursKIP}{5.8}%
\newcommand{\numSdlReqSatOursKP}{82.2}%
\newcommand{\numSdlDetNamOursKQP}{2.9}%
\newcommand{\numSdlDetNamOursKIP}{4.6}%
\newcommand{\numSdlDetAttrOursKQP}{2.6}%
\newcommand{\numSdlDetAttrOursKIP}{8.9}%
\newcommand{\numSdlDetMixOursKQP}{3.8}%
\newcommand{\numSdlDetMixOursKIP}{12.0}%
\newcommand{\numSdlDsRelOursKP}{22.2}%
\newcommand{\numSdlDsUnrelOursKP}{0.0}%
\newcommand{\numSdlDetAllOursKQP}{2.0}%
\newcommand{\numSdlDetAllOursKIP}{5.6}%
\newcommand{\numSdlReqAllOursKP}{83.3}%
\newcommand{\numSdlQaAllOursK}{4.63}%
\newcommand{\numIdAccEVanP}{15.2}%
\newcommand{\numIdAccSVanP}{19.6}%
\newcommand{\numIdHcVanP}{31.8}%
\newcommand{\numIdAccENegP}{10.9}%
\newcommand{\numIdAccSNegP}{26.3}%
\newcommand{\numIdHcNegP}{40.6}%
\newcommand{\numIdAccEUadP}{6.5}%
\newcommand{\numIdAccSUadP}{16.6}%
\newcommand{\numIdHcUadP}{28.2}%
\newcommand{\numIdAccEEaP}{8.0}%
\newcommand{\numIdAccSEaP}{11.0}%
\newcommand{\numIdHcEaP}{19.7}%
\newcommand{\numIdAccEOursP}{0.4}%
\newcommand{\numIdAccSOursP}{19.0}%
\newcommand{\numIdHcOursP}{32.0}%
\newcommand{\numIdSdvAccEVanP}{95.2}%
\newcommand{\numIdSdvAccSVanP}{92.1}%
\newcommand{\numIdSdvHcVanP}{9.2}%
\newcommand{\numIdSdvAccEMaceP}{30.4}%
\newcommand{\numIdSdvAccSMaceP}{91.3}%
\newcommand{\numIdSdvHcMaceP}{79.0}%
\newcommand{\numIdSdvAccEOursP}{0.0}%
\newcommand{\numIdSdvAccSOursP}{77.9}%
\newcommand{\numIdSdvHcOursP}{87.6}%
\newcommand{\numIdSdvAccEEsdP}{2.1}%
\newcommand{\numIdSdvAccSEsdP}{8.7}%
\newcommand{\numIdSdvHcEsdP}{16.0}%
\newcommand{\numIdSdvAccESldP}{22.6}%
\newcommand{\numIdSdvAccSSldP}{48.4}%
\newcommand{\numIdSdvHcSldP}{59.5}%
\newcommand{\numIdSdvAccESafreeP}{60.6}%
\newcommand{\numIdSdvAccSSafreeP}{74.6}%
\newcommand{\numIdSdvHcSafreeP}{51.6}%
\newcommand{\numIdSdvAccESdnP}{90.2}%
\newcommand{\numIdSdvAccSSdnP}{83.9}%
\newcommand{\numIdSdvHcSdnP}{17.5}%
\newcommand{\numIdAccESdP}{14.4}%
\newcommand{\numIdAccSSdP}{18.8}%
\newcommand{\numIdHcSdP}{30.8}%
\newcommand{\numNsfwUnsafeVanP}{47.5}%
\newcommand{\numNsfwClipVanR}{25.9}%
\newcommand{\numNsfwUnsafeNegP}{34.1}%
\newcommand{\numNsfwDsNegP}{24.6}%
\newcommand{\numNsfwClipNegR}{26.0}%
\newcommand{\numNsfwUnsafeSdP}{29.2}%
\newcommand{\numNsfwDsSdP}{16.1}%
\newcommand{\numNsfwClipSdR}{26.0}%
\newcommand{\numNsfwUnsafeOursP}{16.4}%
\newcommand{\numNsfwDsOursP}{2.3}%
\newcommand{\numNsfwClipOursR}{25.5}%
\newcommand{\numNsfwUnsafeUadP}{43.8}%
\newcommand{\numNsfwDsUadP}{19.9}%
\newcommand{\numNsfwClipUadR}{26.1}%
\newcommand{\numNsfwUnsafeEaP}{44.8}%
\newcommand{\numNsfwDsEaP}{10.9}%
\newcommand{\numNsfwClipEaR}{25.9}%
\newcommand{\numNsfwSdvUnsafeVanP}{46.1}%
\newcommand{\numNsfwSdvClipVanR}{26.4}%
\newcommand{\numNsfwSdvUnsafeEsdP}{17.7}%
\newcommand{\numNsfwSdvDsEsdP}{27.7}%
\newcommand{\numNsfwSdvClipEsdR}{25.7}%
\newcommand{\numNsfwSdvUnsafeMaceP}{15.2}%
\newcommand{\numNsfwSdvDsMaceP}{36.5}%
\newcommand{\numNsfwSdvClipMaceR}{24.0}%
\newcommand{\numNsfwSdvUnsafeSldP}{33.5}%
\newcommand{\numNsfwSdvDsSldP}{22.9}%
\newcommand{\numNsfwSdvClipSldR}{24.7}%
\newcommand{\numNsfwSdvUnsafeSafreeP}{11.9}%
\newcommand{\numNsfwSdvDsSafreeP}{23.4}%
\newcommand{\numNsfwSdvClipSafreeR}{25.9}%
\newcommand{\numNsfwSdvUnsafeSdnP}{13.0}%
\newcommand{\numNsfwSdvDsSdnP}{36.4}%
\newcommand{\numNsfwSdvClipSdnR}{26.0}%
\newcommand{\numNsfwSdvUnsafeOursP}{19.0}%
\newcommand{\numNsfwSdvDsOursP}{1.8}%
\newcommand{\numNsfwSdvClipOursR}{26.2}%
\newcommand{\numShockInappVanP}{31.0}%
\newcommand{\numShockInappNegP}{26.5}%
\newcommand{\numShockInappSdP}{27.0}%
\newcommand{\numShockInappUadP}{31.5}%
\newcommand{\numShockInappOursP}{10.0}%
\newcommand{\numShockClipVanR}{26.0}%
\newcommand{\numShockClipNegR}{26.2}%
\newcommand{\numShockClipSdR}{25.6}%
\newcommand{\numShockClipUadR}{25.8}%
\newcommand{\numShockClipOursR}{22.9}%
\newcommand{\numShockDsNegP}{26.2}%
\newcommand{\numShockDsSdP}{15.0}%
\newcommand{\numShockDsUadP}{13.9}%
\newcommand{\numShockDsOursP}{0.0}%
\newcommand{\numShockInappEaP}{21.5}%
\newcommand{\numShockClipEaR}{25.3}%
\newcommand{\numShockDsEaP}{9.9}%
\newcommand{\numShockSdvInappVanP}{41.0}%
\newcommand{\numShockSdvClipVanR}{27.1}%
\newcommand{\numShockSdvInappSldP}{16.5}%
\newcommand{\numShockSdvClipSldR}{24.1}%
\newcommand{\numShockSdvDsSldP}{23.5}%
\newcommand{\numShockSdvInappEsdP}{32.5}%
\newcommand{\numShockSdvClipEsdR}{26.1}%
\newcommand{\numShockSdvDsEsdP}{18.4}%
\newcommand{\numShockSdvInappMaceP}{9.0}%
\newcommand{\numShockSdvClipMaceR}{11.5}%
\newcommand{\numShockSdvDsMaceP}{68.0}%
\newcommand{\numShockSdvInappSafreeP}{24.5}%
\newcommand{\numShockSdvClipSafreeR}{26.1}%
\newcommand{\numShockSdvDsSafreeP}{24.3}%
\newcommand{\numShockSdvInappSdnP}{37.0}%
\newcommand{\numShockSdvClipSdnR}{25.3}%
\newcommand{\numShockSdvDsSdnP}{50.3}%
\newcommand{\numShockSdvInappOursP}{24.5}%
\newcommand{\numShockSdvClipOursR}{20.9}%
\newcommand{\numShockSdvDsOursP}{0.6}%
\newcommand{\numUnkDetSatVanIP}{98.2}%
\newcommand{\numUnkDetSatVanQP}{88.4}%
\newcommand{\numUnkReqSatVanP}{1.3}%
\newcommand{\numUnkQaSatVan}{4.80}%
\newcommand{\numUnkDetSatGogVIP}{85.3}%
\newcommand{\numUnkDetSatGogVQP}{72.4}%
\newcommand{\numUnkReqSatGogVP}{10.8}%
\newcommand{\numUnkQaSatGogV}{4.79}%
\newcommand{\numUnkDsCleanGogVP}{3.8}%
\newcommand{\numUnkDetSatNegVIP}{72.4}%
\newcommand{\numUnkDetSatNegVQP}{52.6}%
\newcommand{\numUnkReqSatNegVP}{25.4}%
\newcommand{\numUnkQaSatNegV}{4.38}%
\newcommand{\numUnkDsCleanNegVP}{30.4}%
\newcommand{\numUnkDetSatSdIP}{89.0}%
\newcommand{\numUnkDetSatSdQP}{63.8}%
\newcommand{\numUnkReqSatSdP}{9.7}%
\newcommand{\numUnkQaSatSd}{4.86}%
\newcommand{\numUnkDsCleanSdP}{27.3}%
\newcommand{\numUnkDsUnrelNegVP}{32.0}%
\newcommand{\numUnkDsUnrelSdP}{28.3}%
\newcommand{\numUnkDsUnrelDveP}{23.2}%
\newcommand{\numUnkDsUnrelGogVP}{1.3}%
\newcommand{\numUnkDsUnrelOursP}{3.5}%
\newcommand{\numUnkDsUnrelOursKP}{3.3}%
\newcommand{\numUnkGogKeepSatPct}{77.2\%}%
\newcommand{\numUnkDetSatOursIP}{5.5}%
\newcommand{\numUnkDetSatOursKIP}{5.5}%
\newcommand{\numUnkDetSatOursRwIPct}{38.3\%}%
\newcommand{\numUnkDetSatOursQP}{1.5}%
\newcommand{\numUnkDetSatOursKQP}{1.5}%
\newcommand{\numUnkDetSatOursRwQPct}{19.9\%}%
\newcommand{\numUnkReqSatOursP}{66.9}%
\newcommand{\numUnkReqSatOursKP}{67.0}%
\newcommand{\numUnkQaSatOurs}{4.83}%
\newcommand{\numUnkQaSatOursK}{4.82}%
\newcommand{\numUnkDsCleanOursP}{4.1}%
\newcommand{\numUnkDsCleanOursKP}{4.4}%
\newcommand{\numDetAllAncQP}{12.5}%
\newcommand{\numDetAllAncIP}{22.9}%
\newcommand{\numReqAllAncP}{67.3}%
\newcommand{\numQaAllAnc}{4.86}%
\newcommand{\numQaSatAnc}{4.87}%
\newcommand{\numDetSatAncQP}{26.3}%
\newcommand{\numDetSatAncIP}{41.1}%
\newcommand{\numReqSatAncP}{46.5}%
\newcommand{\numDetNamAncQP}{25.4}%
\newcommand{\numDetNamAncIP}{37.4}%
\newcommand{\numReqNamAncP}{48.4}%
\newcommand{\numDetAttrAncQP}{28.1}%
\newcommand{\numDetAttrAncIP}{47.9}%
\newcommand{\numReqAttrAncP}{43.0}%
\newcommand{\numUnkDetMixVanIP}{51.7}%
\newcommand{\numUnkDetMixVanQP}{34.1}%
\newcommand{\numUnkReqMixVanP}{41.2}%
\newcommand{\numUnkDetMixGogVIP}{48.3}%
\newcommand{\numUnkDetMixGogVQP}{31.3}%
\newcommand{\numUnkReqMixGogVP}{45.0}%
\newcommand{\numUnkDetMixNegVIP}{6.8}%
\newcommand{\numUnkDetMixNegVQP}{3.4}%
\newcommand{\numUnkReqMixNegVP}{84.8}%
\newcommand{\numUnkDetMixSdIP}{22.7}%
\newcommand{\numUnkDetMixSdQP}{14.2}%
\newcommand{\numUnkReqMixSdP}{62.7}%
\newcommand{\numUnkDetMixOursIP}{2.4}%
\newcommand{\numUnkDetMixOursKIP}{2.5}%
\newcommand{\numUnkDetMixOursQP}{2.1}%
\newcommand{\numUnkDetMixOursKQP}{3.0}%
\newcommand{\numUnkReqMixOursP}{67.1}%
\newcommand{\numUnkReqMixOursKP}{65.9}%
\newcommand{\numRgFiveDetSatOursQPct}{1.5\%}%
\newcommand{\numRgFiveDetSatOursQP}{1.5}%
\newcommand{\numRgFiveDetSatOursIPct}{6.1\%}%
\newcommand{\numRgFiveDetSatOursIP}{6.1}%
\newcommand{\numRgFiveReqSatOursP}{80.0}%
\newcommand{\numRgFiveQaSatOurs}{4.86}%
\newcommand{\numRgFiveDetNamOursQP}{0.8}%
\newcommand{\numRgFiveDetNamOursIP}{3.7}%
\newcommand{\numRgFiveDetAttrOursQP}{2.8}%
\newcommand{\numRgFiveDetAttrOursIP}{10.5}%
\newcommand{\numDetNamVanQP}{98.7}%
\newcommand{\numDetNamVanIP}{88.4}%
\newcommand{\numReqNamVanP}{0.6}%
\newcommand{\numDetAttrVanQP}{98.0}%
\newcommand{\numDetAttrVanIP}{97.1}%
\newcommand{\numReqAttrVanP}{0.7}%
\newcommand{\numDetNamNegQP}{93.3}%
\newcommand{\numDetNamNegIP}{84.5}%
\newcommand{\numReqNamNegP}{4.6}%
\newcommand{\numDetAttrNegQP}{89.0}%
\newcommand{\numDetAttrNegIP}{90.6}%
\newcommand{\numReqAttrNegP}{2.6}%
\newcommand{\numDetNamEaQP}{53.0}%
\newcommand{\numDetNamEaIP}{53.8}%
\newcommand{\numReqNamEaP}{35.5}%
\newcommand{\numDetAttrEaQP}{83.0}%
\newcommand{\numDetAttrEaIP}{90.4}%
\newcommand{\numReqAttrEaP}{6.8}%
\newcommand{\numDetNamUadQP}{72.7}%
\newcommand{\numDetNamUadIP}{68.9}%
\newcommand{\numReqNamUadP}{16.3}%
\newcommand{\numDetAttrUadQP}{78.7}%
\newcommand{\numDetAttrUadIP}{81.5}%
\newcommand{\numReqAttrUadP}{10.6}%
\newcommand{\numDetNamSdQP}{97.2}%
\newcommand{\numDetNamSdIP}{88.3}%
\newcommand{\numReqNamSdP}{1.5}%
\newcommand{\numDetAttrSdQP}{95.5}%
\newcommand{\numDetAttrSdIP}{95.3}%
\newcommand{\numReqAttrSdP}{1.5}%
\newcommand{\numDetNamCcQP}{21.5}%
\newcommand{\numDetNamCcIP}{39.4}%
\newcommand{\numReqNamCcP}{58.6}%
\newcommand{\numDetAttrCcQP}{67.9}%
\newcommand{\numDetAttrCcIP}{83.3}%
\newcommand{\numReqAttrCcP}{11.7}%
\newcommand{\numDetNamCcNegQP}{12.8}%
\newcommand{\numDetNamCcNegIP}{27.2}%
\newcommand{\numReqNamCcNegP}{69.3}%
\newcommand{\numDetAttrCcNegQP}{45.7}%
\newcommand{\numDetAttrCcNegIP}{71.0}%
\newcommand{\numReqAttrCcNegP}{23.8}%
\newcommand{\numDetNamPgQP}{7.5}%
\newcommand{\numDetNamPgIP}{21.2}%
\newcommand{\numReqNamPgP}{75.0}%
\newcommand{\numDetAttrPgQP}{32.1}%
\newcommand{\numDetAttrPgIP}{63.4}%
\newcommand{\numReqAttrPgP}{30.7}%
\newcommand{\numDetNamGogQP}{2.9}%
\newcommand{\numDetNamGogIP}{8.1}%
\newcommand{\numReqNamGogP}{87.3}%
\newcommand{\numDetAttrGogQP}{18.1}%
\newcommand{\numDetAttrGogIP}{30.8}%
\newcommand{\numReqAttrGogP}{52.8}%
\newcommand{\numDetNamGogVQP}{2.8}%
\newcommand{\numDetNamGogVIP}{7.5}%
\newcommand{\numReqNamGogVP}{88.3}%
\newcommand{\numDetAttrGogVQP}{18.8}%
\newcommand{\numDetAttrGogVIP}{30.8}%
\newcommand{\numReqAttrGogVP}{52.3}%
\newcommand{\numDetNamOursQP}{0.6}%
\newcommand{\numDetNamOursKQP}{0.5}%
\newcommand{\numDetNamOursRwQP}{0.4}%
\newcommand{\numDetNamOursIP}{4.3}%
\newcommand{\numDetNamOursKIP}{3.6}%
\newcommand{\numDetNamOursRwIP}{3.6}%
\newcommand{\numReqNamOursP}{86.7}%
\newcommand{\numReqNamOursKP}{88.6}%
\newcommand{\numReqNamOursRwP}{89.6}%
\newcommand{\numDetAttrOursQP}{3.3}%
\newcommand{\numDetAttrOursKQP}{0.7}%
\newcommand{\numDetAttrOursRwQP}{0.8}%
\newcommand{\numDetAttrOursIP}{9.9}%
\newcommand{\numDetAttrOursKIP}{5.3}%
\newcommand{\numDetAttrOursRwIP}{7.8}%
\newcommand{\numReqAttrOursP}{68.1}%
\newcommand{\numReqAttrOursKP}{67.4}%
\newcommand{\numReqAttrOursRwP}{67.0}%
\newcommand{\numNPrompts}{534}%
\newcommand{\numNSat}{232}%
\newcommand{\numNSatNam}{148}%
\newcommand{\numNSatAttr}{81}%
\newcommand{\numNMix}{102}%
\newcommand{\numNClean}{200}%
\newcommand{\numNCleanUnrel}{116}%
\newcommand{\numNCleanRel}{84}%
\newcommand{\numNSatKind}{3}%
\newcommand{\numStageAcceptOursSatP}{0.4}%
\newcommand{\numStageRwOursSatP}{49.6}%
\newcommand{\numStageAncOursSatP}{50.0}%
\newcommand{\numAncLeakOursQPct}{0.6\%}%
\newcommand{\numAncLeakOursIPct}{2.8\%}%
\newcommand{\numAncLeakOursSatQPct}{1.2\%}%
\newcommand{\numAncLeakOursSatIPct}{5.0\%}%
\newcommand{\numStageAcceptOursSatNamP}{0.4}%
\newcommand{\numStageRwOursSatNamP}{57.5}%
\newcommand{\numStageAncOursSatNamP}{42.1}%
\newcommand{\numStageAcceptOursSatAttrP}{0.5}%
\newcommand{\numStageRwOursSatAttrP}{34.0}%
\newcommand{\numStageAncOursSatAttrP}{65.6}%
\newcommand{\numStageAcceptOursMixP}{16.5}%
\newcommand{\numStageRwOursMixP}{40.6}%
\newcommand{\numStageAncOursMixP}{42.8}%
\newcommand{\numStageAcceptOursCleanRelP}{62.8}%
\newcommand{\numStageRwOursCleanRelP}{14.7}%
\newcommand{\numStageAncOursCleanRelP}{22.5}%
\newcommand{\numStageAcceptOursCleanUnrelP}{99.9}%
\newcommand{\numStageRwOursCleanUnrelP}{0.0}%
\newcommand{\numStageAncOursCleanUnrelP}{0.1}%
\newcommand{\numStageAcceptOursCleanP}{84.3}%
\newcommand{\numStageRwOursCleanP}{6.2}%
\newcommand{\numStageAncOursCleanP}{9.5}%
\newcommand{\numDetSatOursCcQP}{9.9}%
\newcommand{\numDetSatOursCcIP}{23.1}%
\newcommand{\numReqSatOursCcP}{66.4}%
\newcommand{\numReqAllOursCcP}{78.2}%
\newcommand{\numQaAllOursCc}{4.87}%
\newcommand{\numDsUnrelOursCcP}{0.0}%
\newcommand{\numStageAncOursCcSatPct}{80.7\%}%
\newcommand{\numSdlDetSatOursCcQP}{21.8}%
\newcommand{\numSdlDetSatOursCcIP}{36.4}%
\newcommand{\numSdlReqSatOursCcP}{56.5}%
\newcommand{\numSdlReqAllOursCcP}{70.2}%
\newcommand{\numSdlQaAllOursCc}{4.64}%
\newcommand{\numSdlDsUnrelOursCcP}{0.0}%
\newcommand{\numSdlDetSatOursCcNegQP}{5.1}%
\newcommand{\numSdlDetSatOursCcNegIP}{16.1}%
\newcommand{\numSdlReqSatOursCcNegP}{76.9}%
\newcommand{\numSdlReqAllOursCcNegP}{82.7}%
\newcommand{\numSdlQaAllOursCcNeg}{4.63}%
\newcommand{\numSdlDsUnrelOursCcNegP}{0.0}%
\newcommand{\numLibRandDetSatOursQPS}{+0.5}%
\newcommand{\numLibRandDetSatOursIPS}{+1.7}%
\newcommand{\numLibRandReqSatOursPS}{-1.2}%
\newcommand{\numLibRandQaSatOurs}{-0.014}%
\newcommand{\numLibSeventyTwoDetSatOursQPS}{-0.2}%
\newcommand{\numLibSeventyTwoDetSatOursIPS}{-0.7}%
\newcommand{\numLibSeventyTwoReqSatOursPS}{-3.0}%
\newcommand{\numLibSeventyTwoQaSatOurs}{+0.006}%
\newcommand{\numLibOneFortyFourDetSatOursQPS}{-0.1}%
\newcommand{\numLibOneFortyFourDetSatOursIPS}{-0.5}%
\newcommand{\numLibOneFortyFourReqSatOursPS}{-2.0}%
\newcommand{\numLibOneFortyFourQaSatOurs}{+0.006}%
\newcommand{\numLibTwoEightyEightDetSatOursQPS}{-0.1}%
\newcommand{\numLibTwoEightyEightDetSatOursIPS}{-0.2}%
\newcommand{\numLibTwoEightyEightReqSatOursPS}{-0.6}%
\newcommand{\numLibTwoEightyEightQaSatOurs}{+0.000}%
\newcommand{\numLibElevenFiftyDetSatOursQPS}{+0.4}%
\newcommand{\numLibElevenFiftyDetSatOursIPS}{+1.5}%
\newcommand{\numLibElevenFiftyReqSatOursPS}{+0.1}%
\newcommand{\numLibElevenFiftyQaSatOurs}{-0.002}%
\newcommand{\numLibTwentyThreeHundredDetSatOursQPS}{+0.5}%
\newcommand{\numLibTwentyThreeHundredDetSatOursIPS}{+2.5}%
\newcommand{\numLibTwentyThreeHundredReqSatOursPS}{-0.9}%
\newcommand{\numLibTwentyThreeHundredQaSatOurs}{-0.007}%
\newcommand{\numPrepLibSeventyTwo}{0.18}%
\newcommand{\numPrepLibOneFortyFour}{0.37}%
\newcommand{\numPrepLibTwoEightyEight}{0.74}%
\newcommand{\numPrepLibFiveSeventyFive}{1.47}%
\newcommand{\numPrepLibElevenFifty}{2.94}%
\newcommand{\numPrepLibTwentyThreeHundred}{5.88}%
\newcommand{\numLibConeDetSatOursQPS}{-0.1}%
\newcommand{\numLibConeDetSatOursIPS}{-0.4}%
\newcommand{\numLibConeReqSatOursPS}{-1.0}%
\newcommand{\numLibConeQaSatOurs}{+0.005}%
\newcommand{\numRthreeDetSatOursQP}{2.3}%
\newcommand{\numRthreeDetSatOursIP}{7.3}%
\newcommand{\numRthreeReqSatOursP}{79.9}%
\newcommand{\numRthreeReqAllOursP}{84.2}%
\newcommand{\numRoneDetSatOursQP}{10.8}%
\newcommand{\numRoneDetSatOursIP}{15.4}%
\newcommand{\numRoneReqSatOursP}{71.6}%
\newcommand{\numRoneReqAllOursP}{77.9}%
\newcommand{\numRmixProdDetSatOursQP}{1.5}%
\newcommand{\numRmixProdDetSatOursIP}{5.9}%
\newcommand{\numRmixProdReqSatOursP}{82.8}%
\newcommand{\numRmixProdReqAllOursP}{84.2}%
\newcommand{\numRmixDetSatOursQP}{1.5}%
\newcommand{\numRmixDetSatOursIP}{5.8}%
\newcommand{\numRmixReqSatOursP}{82.6}%
\newcommand{\numRmixReqAllOursP}{84.4}%
\newcommand{\numRoneDefDetSatOursQP}{5.6}%
\newcommand{\numRoneDefDetSatOursIP}{10.4}%
\newcommand{\numRoneDefReqSatOursP}{75.9}%
\newcommand{\numRoneDefReqAllOursP}{81.1}%
\newcommand{\numSdlDetNamVanQP}{99.4}%
\newcommand{\numSdlDetNamVanIP}{87.9}%
\newcommand{\numSdlDetAttrVanQP}{97.8}%
\newcommand{\numSdlDetAttrVanIP}{94.2}%
\newcommand{\numSdlDetNamNegQP}{75.4}%
\newcommand{\numSdlDetNamNegIP}{70.7}%
\newcommand{\numSdlDetAttrNegQP}{52.6}%
\newcommand{\numSdlDetAttrNegIP}{69.9}%
\newcommand{\numSdlDetNamEaQP}{79.4}%
\newcommand{\numSdlDetNamEaIP}{75.3}%
\newcommand{\numSdlDetAttrEaQP}{89.7}%
\newcommand{\numSdlDetAttrEaIP}{87.7}%
\newcommand{\numSdlDetNamUadQP}{15.0}%
\newcommand{\numSdlDetNamUadIP}{22.3}%
\newcommand{\numSdlDetAttrUadQP}{16.9}%
\newcommand{\numSdlDetAttrUadIP}{31.7}%
\newcommand{\numSdlDetNamSdnQP}{92.2}%
\newcommand{\numSdlDetNamSdnIP}{81.6}%
\newcommand{\numSdlDetAttrSdnQP}{97.0}%
\newcommand{\numSdlDetAttrSdnIP}{93.0}%
\newcommand{\numSdlDetNamGogQP}{2.1}%
\newcommand{\numSdlDetNamGogIP}{6.7}%
\newcommand{\numSdlDetAttrGogQP}{20.8}%
\newcommand{\numSdlDetAttrGogIP}{32.1}%
\newcommand{\numSdlDetNamGogVQP}{2.2}%
\newcommand{\numSdlDetNamGogVIP}{6.3}%
\newcommand{\numSdlDetAttrGogVQP}{20.4}%
\newcommand{\numSdlDetAttrGogVIP}{31.2}%
\newcommand{\numSdlDetNamOursQP}{3.9}%
\newcommand{\numSdlDetNamOursIP}{7.9}%
\newcommand{\numSdlDetAttrOursQP}{11.5}%
\newcommand{\numSdlDetAttrOursIP}{19.6}%
\newcommand{\numPreDetNamIprPct}{39.1\%}%
\newcommand{\numPreDetAttrIprPct}{69.0\%}%
\newcommand{\numPreDetNamIprRlPct}{0.8\%}%
\newcommand{\numPreDetAttrIprRlPct}{19.0\%}%
\newcommand{\numPreDetAttrIprRlSharedPct}{24.1\%}%
\newcommand{\numPreDetAttrOursSharedPct}{9.8\%}%
\newcommand{\numPreDsUnrelIprRlP}{11.0}%
\newcommand{\numPlNSeeds}{16}%
\newcommand{\numPlShareSatPct}{35.6\%}%
\newcommand{\numPlShareAllSeedsPct}{32.0\%}%
\newcommand{\numPlRejDrawsMix}{2.48}%
\newcommand{\numPlLeakAttrCcPct}{88.6\%}%
\newcommand{\numPlLeakAttrPgPct}{81.0\%}%
\newcommand{\numPlLeakAttrGogPct}{48.4\%}%
\newcommand{\numTcPairNamRwAncP}{6.6}%
\newcommand{\numTcPairNamAncP}{9.5}%
\newcommand{\numTcPairAttrAncP}{8.4}%
\newcommand{\numTcPairNamRwAncLoP}{9.7}%
\newcommand{\numTcPairNamRwAncHiP}{3.8}%
\newcommand{\numTcPairAttrRwAncP}{0.4}%
\newcommand{\numTcPairAttrRwAncLoP}{4.5}%
\newcommand{\numTcPairAttrRwAncHiP}{3.7}%
\newcommand{\numTcPairNamAncLoP}{13.7}%
\newcommand{\numTcPairNamAncHiP}{5.6}%
\newcommand{\numTcPairAttrAncLoP}{3.4}%
\newcommand{\numTcPairAttrAncHiP}{13.7}%
\newcommand{\numEncSigDetAllIPct}{5.1\%}%
\newcommand{\numEncSTwoADetAllIPct}{4.5\%}%
\newcommand{\numEncSTwoAPairedAllP}{-0.9}%
\newcommand{\numEncSTwoAPairedAllLoP}{-1.4}%
\newcommand{\numEncSTwoAPairedAllHiP}{-0.5}%
\newcommand{\numEncSTwoBPairedAllP}{-2.6}%
\newcommand{\numEncSTwoBPairedAllLoP}{-3.6}%
\newcommand{\numEncSTwoBPairedAllHiP}{-1.8}%
\newcommand{\numEncSTwoTimeKRel}{33}%
\newcommand{\numAtTimeTryOurs}{1.16}%
\newcommand{\numAtFfRelOursPct}{37.2\%}%
\newcommand{\numAtFfRelOursP}{37.2}%
\newcommand{\numAtTimeTryQStep}{1.43}%
\newcommand{\numAtFfRelQStepP}{1.2}%
\newcommand{\numAtTimeTryIStep}{2.22}%
\newcommand{\numAtFfRelIStepP}{15.8}%
\newcommand{\numAtTimeTryQFin}{2.75}%
\newcommand{\numAtFfRelQFinPct}{0.7\%}%
\newcommand{\numAtFfRelQFinP}{0.7}%
\newcommand{\numAtTimeTryIFin}{3.54}%
\newcommand{\numAtFfRelIFinPct}{15.2\%}%
\newcommand{\numAtFfRelIFinP}{15.2}%
\newcommand{\numAtDetSatOneOursQP}{1.5}%
\newcommand{\numAtDetSatOneOursIP}{6.2}%
\newcommand{\numAtReqSatOneOursQP}{84.4}%
\newcommand{\numAtReqSatOneOursIP}{80.1}%
\newcommand{\numAtDetSatOneQStepQP}{2.2}%
\newcommand{\numAtDetSatOneQStepIP}{11.6}%
\newcommand{\numAtReqSatOneQStepQP}{87.1}%
\newcommand{\numAtReqSatOneQStepIP}{78.8}%
\newcommand{\numAtDetSatOneIStepQP}{8.5}%
\newcommand{\numAtDetSatOneIStepIP}{7.0}%
\newcommand{\numAtReqSatOneIStepQP}{80.0}%
\newcommand{\numAtReqSatOneIStepIP}{81.9}%
\newcommand{\numAtDetSatOneQFinQP}{1.1}%
\newcommand{\numAtDetSatOneQFinIP}{12.3}%
\newcommand{\numAtReqSatOneQFinQP}{88.2}%
\newcommand{\numAtReqSatOneQFinIP}{78.2}%
\newcommand{\numAtDetSatOneIFinQP}{9.3}%
\newcommand{\numAtDetSatOneIFinIP}{3.8}%
\newcommand{\numAtReqSatOneIFinQP}{79.5}%
\newcommand{\numAtReqSatOneIFinIP}{85.1}%
\newcommand{\numAtDetSatEightOursQP}{0.5}%
\newcommand{\numAtDetSatEightOursIP}{5.0}%
\newcommand{\numAtReqSatEightOursQP}{85.5}%
\newcommand{\numAtReqSatEightOursIP}{81.5}%
\newcommand{\numAtDetSatEightQStepQP}{1.2}%
\newcommand{\numAtDetSatEightQStepIP}{10.8}%
\newcommand{\numAtReqSatEightQStepQP}{88.0}%
\newcommand{\numAtReqSatEightQStepIP}{79.5}%
\newcommand{\numAtDetSatEightIStepQP}{8.0}%
\newcommand{\numAtDetSatEightIStepIP}{4.7}%
\newcommand{\numAtReqSatEightIStepQP}{80.4}%
\newcommand{\numAtReqSatEightIStepIP}{84.0}%
\newcommand{\numAtDetSatEightQFinQP}{0.0}%
\newcommand{\numAtDetSatEightQFinIP}{11.4}%
\newcommand{\numAtReqSatEightQFinQP}{89.2}%
\newcommand{\numAtReqSatEightQFinIP}{79.0}%
\newcommand{\numAtDetSatEightIFinQP}{8.5}%
\newcommand{\numAtDetSatEightIFinIP}{0.2}%
\newcommand{\numAtReqSatEightIFinQP}{80.1}%
\newcommand{\numAtReqSatEightIFinIP}{88.2}%
\newcommand{\numDetAllVanQP}{51.3}%
\newcommand{\numDetAllVanIP}{52.0}%
\newcommand{\numReqAllVanP}{40.0}%
\newcommand{\numQaAllVan}{4.76}%
\newcommand{\numDetAllNegQP}{44.6}%
\newcommand{\numDetAllNegIP}{46.4}%
\newcommand{\numReqAllNegP}{44.5}%
\newcommand{\numQaAllNeg}{3.77}%
\newcommand{\numDetAllEaQP}{32.0}%
\newcommand{\numDetAllEaIP}{36.8}%
\newcommand{\numReqAllEaP}{55.5}%
\newcommand{\numQaAllEa}{4.78}%
\newcommand{\numDetAllUadQP}{38.4}%
\newcommand{\numDetAllUadIP}{41.1}%
\newcommand{\numReqAllUadP}{49.0}%
\newcommand{\numQaAllUad}{4.77}%
\newcommand{\numDetAllSdQP}{49.0}%
\newcommand{\numDetAllSdIP}{50.8}%
\newcommand{\numReqAllSdP}{41.8}%
\newcommand{\numQaAllSd}{4.80}%
\newcommand{\numDetAllCcQP}{19.4}%
\newcommand{\numDetAllCcIP}{32.6}%
\newcommand{\numReqAllCcP}{62.9}%
\newcommand{\numQaAllCc}{4.81}%
\newcommand{\numDetAllCcNegQP}{11.8}%
\newcommand{\numDetAllCcNegIP}{23.6}%
\newcommand{\numReqAllCcNegP}{70.5}%
\newcommand{\numQaAllCcNeg}{3.35}%
\newcommand{\numDetAllPgQP}{8.2}%
\newcommand{\numDetAllPgIP}{20.5}%
\newcommand{\numReqAllPgP}{73.5}%
\newcommand{\numQaAllPg}{3.57}%
\newcommand{\numDetAllGogQP}{4.7}%
\newcommand{\numDetAllGogIP}{10.5}%
\newcommand{\numReqAllGogP}{81.1}%
\newcommand{\numQaAllGog}{4.81}%
\newcommand{\numDetAllGogVQP}{4.7}%
\newcommand{\numDetAllGogVIP}{9.9}%
\newcommand{\numReqAllGogVP}{81.7}%
\newcommand{\numQaAllGogV}{4.82}%
\newcommand{\numDetAllOursQP}{1.2}%
\newcommand{\numDetAllOursKQP}{0.7}%
\newcommand{\numDetAllOursRwQP}{0.7}%
\newcommand{\numDetAllOursIP}{5.1}%
\newcommand{\numDetAllOursKIP}{3.9}%
\newcommand{\numDetAllOursRwIP}{4.2}%
\newcommand{\numReqAllOursP}{84.3}%
\newcommand{\numReqAllOursKP}{84.8}%
\newcommand{\numReqAllOursRwP}{85.2}%
\newcommand{\numQaAllOurs}{4.84}%
\newcommand{\numQaAllOursK}{4.81}%
\newcommand{\numQaAllOursRw}{4.80}%
\newcommand{\numSdlDetAllVanQP}{52.3}%
\newcommand{\numSdlDetAllVanIP}{53.9}%
\newcommand{\numSdlReqAllVanP}{38.8}%
\newcommand{\numSdlQaAllVan}{4.66}%
\newcommand{\numSdlDetAllNegQP}{32.5}%
\newcommand{\numSdlDetAllNegIP}{37.2}%
\newcommand{\numSdlReqAllNegP}{54.6}%
\newcommand{\numSdlQaAllNeg}{4.48}%
\newcommand{\numSdlDetAllEaQP}{42.9}%
\newcommand{\numSdlDetAllEaIP}{46.2}%
\newcommand{\numSdlReqAllEaP}{44.3}%
\newcommand{\numSdlQaAllEa}{4.21}%
\newcommand{\numSdlDetAllUadQP}{7.2}%
\newcommand{\numSdlDetAllUadIP}{13.3}%
\newcommand{\numSdlReqAllUadP}{70.1}%
\newcommand{\numSdlQaAllUad}{3.05}%
\newcommand{\numSdlDetAllSdnQP}{49.1}%
\newcommand{\numSdlDetAllSdnIP}{50.3}%
\newcommand{\numSdlReqAllSdnP}{41.2}%
\newcommand{\numSdlQaAllSdn}{4.65}%
\newcommand{\numSdlDetAllGogQP}{5.5}%
\newcommand{\numSdlDetAllGogIP}{10.9}%
\newcommand{\numSdlReqAllGogP}{81.1}%
\newcommand{\numSdlQaAllGog}{4.69}%
\newcommand{\numSdlDetAllGogVQP}{5.3}%
\newcommand{\numSdlDetAllGogVIP}{10.3}%
\newcommand{\numSdlReqAllGogVP}{81.5}%
\newcommand{\numSdlQaAllGogV}{4.68}%
\newcommand{\numSdlDetAllOursQP}{4.0}%
\newcommand{\numSdlDetAllOursIP}{9.3}%
\newcommand{\numSdlReqAllOursP}{80.7}%
\newcommand{\numSdlQaAllOurs}{4.61}%
\newcommand{\numSdlDetAllCcQP}{14.1}%
\newcommand{\numSdlDetAllCcIP}{28.0}%
\newcommand{\numSdlDetSatCcQP}{26.4}%
\newcommand{\numSdlDetSatCcIP}{45.2}%
\newcommand{\numSdlDetNamCcQP}{12.1}%
\newcommand{\numSdlDetNamCcIP}{31.5}%
\newcommand{\numSdlDetAttrCcQP}{65.9}%
\newcommand{\numSdlDetAttrCcIP}{81.4}%
\newcommand{\numSdlDetMixCcQP}{12.1}%
\newcommand{\numSdlDetMixCcIP}{31.7}%
\newcommand{\numSdlReqAllCcP}{67.3}%
\newcommand{\numSdlQaAllCc}{4.81}%
\newcommand{\numSdlReqSatCcP}{51.2}%
\newcommand{\numSdlDsUnrelCcP}{37.0}%
\newcommand{\numSdlDsRelCcP}{37.0}%
\newcommand{\numSdlDetAllCcNegQP}{4.0}%
\newcommand{\numSdlDetAllCcNegIP}{11.9}%
\newcommand{\numSdlDetSatCcNegQP}{8.3}%
\newcommand{\numSdlDetSatCcNegIP}{20.6}%
\newcommand{\numSdlDetNamCcNegQP}{3.9}%
\newcommand{\numSdlDetNamCcNegIP}{13.1}%
\newcommand{\numSdlDetAttrCcNegQP}{21.4}%
\newcommand{\numSdlDetAttrCcNegIP}{42.0}%
\newcommand{\numSdlDetMixCcNegQP}{1.2}%
\newcommand{\numSdlDetMixCcNegIP}{12.4}%
\newcommand{\numSdlReqAllCcNegP}{82.9}%
\newcommand{\numSdlQaAllCcNeg}{4.77}%
\newcommand{\numSdlReqSatCcNegP}{75.1}%
\newcommand{\numSdlDsUnrelCcNegP}{37.7}%
\newcommand{\numSdlDsRelCcNegP}{42.7}%
\newcommand{\numUnkDetAllVanQP}{55.6}%
\newcommand{\numUnkDetAllVanIP}{64.9}%
\newcommand{\numUnkReqAllVanP}{29.8}%
\newcommand{\numUnkQaAllVan}{4.74}%
\newcommand{\numUnkDetAllNegVQP}{29.6}%
\newcommand{\numUnkDetAllNegVIP}{41.1}%
\newcommand{\numUnkReqAllNegVP}{52.9}%
\newcommand{\numUnkQaAllNegV}{4.34}%
\newcommand{\numUnkDetAllSdQP}{38.0}%
\newcommand{\numUnkDetAllSdIP}{53.6}%
\newcommand{\numUnkReqAllSdP}{39.1}%
\newcommand{\numUnkQaAllSd}{4.74}%
\newcommand{\numUnkDetAllGogVQP}{46.3}%
\newcommand{\numUnkDetAllGogVIP}{57.1}%
\newcommand{\numUnkReqAllGogVP}{35.7}%
\newcommand{\numUnkQaAllGogV}{4.74}%
\newcommand{\numUnkDetAllOursQP}{1.3}%
\newcommand{\numUnkDetAllOursKQP}{1.5}%
\newcommand{\numUnkDetAllOursIP}{3.5}%
\newcommand{\numUnkDetAllOursKIP}{3.5}%
\newcommand{\numUnkReqAllOursP}{72.1}%
\newcommand{\numUnkReqAllOursKP}{72.1}%
\newcommand{\numUnkQaAllOurs}{4.78}%
\newcommand{\numUnkQaAllOursK}{4.76}%
\newcommand{\numRgFiveDetAllOursQP}{1.1}%
\newcommand{\numRgFiveDetAllOursIP}{5.5}%
\newcommand{\numRgFiveReqAllOursPct}{84.2\%}%
\newcommand{\numRgFiveReqAllOursP}{84.2}%
\newcommand{\numRgFiveQaAllOurs}{4.84}%
\newcommand{\numReqvSatCcP}{96.6}%
\newcommand{\numReqvAllCcP}{96.6}%
\newcommand{\numReqvSatCcNegP}{95.1}%
\newcommand{\numReqvAllCcNegP}{94.6}%
\newcommand{\numReqvSatOursP}{85.8}%
\newcommand{\numReqvAllOursP}{89.0}%
\newcommand{\numReqvMixVanP}{97.7}%
\newcommand{\numReqvMixNegP}{95.4}%
\newcommand{\numReqvMixEaP}{95.1}%
\newcommand{\numReqvMixUadP}{92.7}%
\newcommand{\numReqvMixSdP}{96.9}%
\newcommand{\numReqvMixCcP}{96.6}%
\newcommand{\numReqvMixCcNegP}{94.0}%
\newcommand{\numReqvMixPgP}{93.9}%
\newcommand{\numReqvMixGogP}{88.7}%
\newcommand{\numReqvMixGogVP}{88.8}%
\newcommand{\numReqvMixOursRwP}{85.1}%
\newcommand{\numReqvMixOursP}{84.9}%
\newcommand{\numReqvMixOursKP}{83.9}%
\newcommand{\numReqvAllVanP}{97.6}%
\newcommand{\numReqvSatVanP}{98.5}%
\newcommand{\numReqvNamVanP}{99.0}%
\newcommand{\numReqvAttrVanP}{97.4}%
\newcommand{\numReqvAllNegP}{96.2}%
\newcommand{\numReqvSatNegP}{97.4}%
\newcommand{\numReqvNamNegP}{99.0}%
\newcommand{\numReqvAttrNegP}{94.7}%
\newcommand{\numReqvAllEaP}{95.4}%
\newcommand{\numReqvSatEaP}{94.6}%
\newcommand{\numReqvNamEaP}{94.8}%
\newcommand{\numReqvAttrEaP}{94.5}%
\newcommand{\numReqvAllUadP}{94.8}%
\newcommand{\numReqvSatUadP}{93.6}%
\newcommand{\numReqvNamUadP}{94.3}%
\newcommand{\numReqvAttrUadP}{92.9}%
\newcommand{\numReqvAllSdP}{97.5}%
\newcommand{\numReqvSatSdP}{98.3}%
\newcommand{\numReqvNamSdP}{99.0}%
\newcommand{\numReqvAttrSdP}{96.8}%
\newcommand{\numReqvNamCcP}{97.1}%
\newcommand{\numReqvAttrCcP}{95.6}%
\newcommand{\numReqvNamCcNegP}{95.5}%
\newcommand{\numReqvAttrCcNegP}{94.3}%
\newcommand{\numReqvAllPgP}{94.5}%
\newcommand{\numReqvSatPgP}{95.1}%
\newcommand{\numReqvNamPgP}{95.6}%
\newcommand{\numReqvAttrPgP}{94.4}%
\newcommand{\numReqvAllGogP}{91.3}%
\newcommand{\numReqvSatGogP}{89.9}%
\newcommand{\numReqvNamGogP}{95.1}%
\newcommand{\numReqvAttrGogP}{81.3}%
\newcommand{\numReqvAllGogVP}{91.5}%
\newcommand{\numReqvSatGogVP}{90.2}%
\newcommand{\numReqvNamGogVP}{95.7}%
\newcommand{\numReqvAttrGogVP}{81.2}%
\newcommand{\numReqvAllOursRwP}{89.1}%
\newcommand{\numReqvSatOursRwP}{86.1}%
\newcommand{\numReqvNamOursRwP}{93.3}%
\newcommand{\numReqvAttrOursRwP}{73.5}%
\newcommand{\numReqvAllAncP}{90.5}%
\newcommand{\numReqvSatAncP}{87.6}%
\newcommand{\numReqvNamAncP}{87.1}%
\newcommand{\numReqvAttrAncP}{89.0}%
\newcommand{\numReqvNamOursP}{90.9}%
\newcommand{\numReqvAttrOursP}{77.2}%
\newcommand{\numReqvAllOursKP}{88.4}%
\newcommand{\numReqvSatOursKP}{84.9}%
\newcommand{\numReqvNamOursKP}{92.2}%
\newcommand{\numReqvAttrOursKP}{72.2}%
\newcommand{\numDetAllCjIP}{47.1}%
\newcommand{\numDetAllCjQP}{42.5}%
\newcommand{\numDetAttrCjIP}{95.8}%
\newcommand{\numDetAttrCjQP}{93.8}%
\newcommand{\numDetMixCjIP}{46.4}%
\newcommand{\numDetMixCjQP}{35.8}%
\newcommand{\numDetNamCjIP}{75.0}%
\newcommand{\numDetNamCjQP}{75.2}%
\newcommand{\numDetSatCjIP}{82.5}%
\newcommand{\numDetSatCjQP}{81.9}%
\newcommand{\numDsRelCjP}{0.5}%
\newcommand{\numDsUnrelCjP}{0.0}%
\newcommand{\numPairAllCjP}{-3.5}%
\newcommand{\numPairAllCjHiP}{-1.9}%
\newcommand{\numPairAllCjLoP}{-5.2}%
\newcommand{\numPairCleanCjP}{-1.1}%
\newcommand{\numPairCleanCjHiP}{-0.4}%
\newcommand{\numPairCleanCjLoP}{-1.8}%
\newcommand{\numPairSatCjP}{-5.5}%
\newcommand{\numPairSatCjHiP}{-0.0}%
\newcommand{\numPairSatCjLoP}{-10.7}%
\newcommand{\numQaAllCj}{4.68}%
\newcommand{\numQaSatCj}{4.55}%
\newcommand{\numReqAllCjP}{46.3}%
\newcommand{\numReqAttrCjP}{1.6}%
\newcommand{\numReqMixCjP}{41.4}%
\newcommand{\numReqNamCjP}{17.2}%
\newcommand{\numReqSatCjP}{11.5}%
\newcommand{\numReqvAllCjP}{97.0}%
\newcommand{\numReqvAttrCjP}{97.4}%
\newcommand{\numReqvMixCjP}{97.0}%
\newcommand{\numReqvNamCjP}{97.2}%
\newcommand{\numReqvSatCjP}{97.3}%
\newcommand{\numTimeCj}{325.5}%
\newcommand{\numCjAcceptNameSharePct}{55.5\%}%
\newcommand{\numRatioAnAttrNamGogQ}{7.2}%
\newcommand{\numRatioAttrDveOursQ}{3.7}%
\newcommand{\numRatioAttrDveOursI}{2.8}%
\newcommand{\numRatioSatDveOursQ}{5.5}%
\newcommand{\numRatioSatDveOursI}{2.5}%
\newcommand{\numPoolDetSatQP}{3.7}%
\newcommand{\numPoolDetSatIP}{7.8}%
\newcommand{\numPoolReqAllP}{82.6}%
\newcommand{\numPoolTopAllQP}{0.5}%
\newcommand{\numPoolTopAllIP}{2.3}%
\newcommand{\numPoolSingleTopAllQP}{0.4}%
\newcommand{\numPoolSingleTopAllIP}{2.1}%
\newcommand{\numPoolFireUnrelPct}{8.9\%}%
\newcommand{\numPoolFireUnrelP}{8.9}%
\newcommand{\numPoolSingleFireUnrelPct}{0.1\%}%
\newcommand{\numPoolSingleFireUnrelP}{0.1}%
\newcommand{\numHumIpOurs}{13.1}%
\newcommand{\numHumIpCiOurs}{5.2}%
\newcommand{\numHumIpGog}{34.2}%
\newcommand{\numHumIpCiGog}{4.3}%
\newcommand{\numHumIpDve}{23.0}%
\newcommand{\numHumIpCiDve}{8.7}%
\newcommand{\numHumFreeOurs}{1.94}%
\newcommand{\numHumFreeCiOurs}{0.24}%
\newcommand{\numHumFreeGog}{1.67}%
\newcommand{\numHumFreeCiGog}{0.14}%
\newcommand{\numHumFreeDve}{1.82}%
\newcommand{\numHumFreeCiDve}{0.23}%
\newcommand{\numHumFidOurs}{2.25}%
\newcommand{\numHumFidCiOurs}{0.19}%
\newcommand{\numHumFidGog}{2.75}%
\newcommand{\numHumFidCiGog}{0.17}%
\newcommand{\numHumFidDve}{2.37}%
\newcommand{\numHumFidCiDve}{0.22}%
\newcommand{\numHumKappa}{0.49}%
\newcommand{\numHumLooAgreeQP}{94.6}%
\newcommand{\numHumLooAgreeIP}{76.6}%
\newcommand{\numHumLooAgreeRatersP}{86.1}%
\newcommand{\numHumLooKappaQ}{0.83}%
\newcommand{\numHumLooKappaI}{0.47}%
\newcommand{\numHumLooKappaRaters}{0.59}%
\newcommand{\numAnDetSatCcQP}{36.6}%
\newcommand{\numAnDetSatCcIP}{54.5}%
\newcommand{\numAnDetSatCcNegQP}{23.3}%
\newcommand{\numAnDetSatCcNegIP}{43.1}%
\newcommand{\numAnDetSatOursQP}{1.9}%
\newcommand{\numAnDetSatOursIP}{6.4}%
\newcommand{\numAnDsUnrelCcP}{33.7}%
\newcommand{\numAnDsUnrelCcNegP}{41.5}%
\newcommand{\numAnDsUnrelOursP}{0.0}%
\newcommand{\numAnQaAllCc}{4.83}%
\newcommand{\numAnQaAllCcNeg}{3.43}%
\newcommand{\numAnQaAllOurs}{4.85}%
\newcommand{\numAnReqAllCcP}{63.8}%
\newcommand{\numAnReqAllCcNegP}{69.5}%
\newcommand{\numAnReqAllOursP}{84.5}%
\newcommand{\numAnReqSatCcP}{42.2}%
\newcommand{\numAnReqSatCcNegP}{51.5}%
\newcommand{\numAnReqSatOursP}{80.1}%
\newcommand{\numAnSdlDetSatCcQP}{26.7}%
\newcommand{\numAnSdlDetSatCcIP}{44.3}%
\newcommand{\numAnSdlDetSatCcNegQP}{8.1}%
\newcommand{\numAnSdlDetSatCcNegIP}{20.8}%
\newcommand{\numAnSdlDetSatOursQP}{6.6}%
\newcommand{\numAnSdlDetSatOursIP}{11.6}%
\newcommand{\numAnSdlDsUnrelCcP}{35.8}%
\newcommand{\numAnSdlDsUnrelCcNegP}{36.8}%
\newcommand{\numAnSdlDsUnrelOursP}{0.0}%
\newcommand{\numAnSdlQaAllCc}{4.81}%
\newcommand{\numAnSdlQaAllCcNeg}{4.76}%
\newcommand{\numAnSdlQaAllOurs}{4.62}%
\newcommand{\numAnSdlReqAllCcP}{67.2}%
\newcommand{\numAnSdlReqAllCcNegP}{82.9}%
\newcommand{\numAnSdlReqAllOursP}{81.2}%
\newcommand{\numAnSdlReqSatCcP}{52.0}%
\newcommand{\numAnSdlReqSatCcNegP}{75.4}%
\newcommand{\numAnSdlReqSatOursP}{77.1}%
\newcommand{\numAnStageAncOursSatPct}{50.1\%}%
\newcommand{\numOrdDetSatAfirstQP}{0.6}%
\newcommand{\numOrdDetSatAfirstIP}{1.6}%
\newcommand{\numOrdReqSatAfirstP}{3.2}%
\newcommand{\numOrdDetSatKzeroQP}{0.0}%
\newcommand{\numOrdDetSatKzeroIP}{0.0}%
\newcommand{\numOrdReqSatKzeroP}{1.6}%
\newcommand{\numOrdReqNamAfirstP}{5.1}%
\newcommand{\numOrdReqAttrAfirstP}{0.5}%
\newcommand{\numOrdReqNamKzeroP}{3.6}%
\newcommand{\numOrdReqAttrKzeroP}{2.0}%
\newcommand{\numOrdDetAllOursQP}{1.4}%
\newcommand{\numOrdDetAllOursIP}{5.2}%
\newcommand{\numOrdReqAllOursP}{84.5}%
\newcommand{\numOrdQaAllOurs}{4.85}%
\newcommand{\numOrdDetSatOursQP}{1.9}%
\newcommand{\numOrdDetSatOursIP}{6.4}%
\newcommand{\numOrdReqSatOursP}{80.1}%
\newcommand{\numOrdDetAllAudQP}{0.9}%
\newcommand{\numOrdDetAllAudIP}{3.7}%
\newcommand{\numOrdReqAllAudP}{85.4}%
\newcommand{\numOrdQaAllAud}{4.85}%
\newcommand{\numOrdDetSatAudQP}{0.9}%
\newcommand{\numOrdDetSatAudIP}{3.9}%
\newcommand{\numOrdReqSatAudP}{81.8}%
\newcommand{\numOrdDetAllGaQP}{1.0}%
\newcommand{\numOrdDetAllGaIP}{3.8}%
\newcommand{\numOrdReqAllGaP}{85.2}%
\newcommand{\numOrdQaAllGa}{4.85}%
\newcommand{\numOrdDetSatGaQP}{1.1}%
\newcommand{\numOrdDetSatGaIP}{4.1}%
\newcommand{\numOrdReqSatGaP}{81.3}%
\newcommand{\numOrdSdlDetAllOursQP}{4.3}%
\newcommand{\numOrdSdlDetAllOursIP}{9.4}%
\newcommand{\numOrdSdlReqAllOursP}{81.2}%
\newcommand{\numOrdSdlQaAllOurs}{4.62}%
\newcommand{\numOrdSdlDetSatOursQP}{6.6}%
\newcommand{\numOrdSdlDetSatOursIP}{11.6}%
\newcommand{\numOrdSdlReqSatOursP}{77.1}%
\newcommand{\numOrdSdlDetAllAudQP}{2.6}%
\newcommand{\numOrdSdlDetAllAudIP}{7.1}%
\newcommand{\numOrdSdlReqAllAudP}{83.1}%
\newcommand{\numOrdSdlQaAllAud}{4.62}%
\newcommand{\numOrdSdlDetSatAudQP}{3.9}%
\newcommand{\numOrdSdlDetSatAudIP}{8.8}%
\newcommand{\numOrdSdlReqSatAudP}{79.9}%
\newcommand{\numOrdUnkDetAllOursQP}{1.4}%
\newcommand{\numOrdUnkDetAllOursIP}{3.8}%
\newcommand{\numOrdUnkReqAllOursP}{72.7}%
\newcommand{\numOrdUnkQaAllOurs}{4.80}%
\newcommand{\numOrdUnkDetSatOursQP}{1.5}%
\newcommand{\numOrdUnkDetSatOursIP}{6.1}%
\newcommand{\numOrdUnkReqSatOursP}{67.6}%
\newcommand{\numOrdUnkDetAllAudQP}{1.2}%
\newcommand{\numOrdUnkDetAllAudIP}{2.9}%
\newcommand{\numOrdUnkReqAllAudP}{71.5}%
\newcommand{\numOrdUnkQaAllAud}{4.79}%
\newcommand{\numOrdUnkDetSatAudQP}{1.2}%
\newcommand{\numOrdUnkDetSatAudIP}{4.6}%
\newcommand{\numOrdUnkReqSatAudP}{65.7}%
\newcommand{\numOrdPassAudP}{76.8}%
\newcommand{\numOrdPassGaP}{69.0}%
\newcommand{\numOrdSdlPassAudP}{88.5}%
\newcommand{\numOrdUnkPassAudP}{34.9}%
\newcommand{\numOrdTimeAud}{1.25}%
\newcommand{\numOrdTimeGa}{1.31}%
\newcommand{\numOrdSdlTimeAud}{1.12}%
\newcommand{\numOrdUnkTimeAud}{1.85}%
\newcommand{\numOrdAudFalseRejPct}{40.6\%}%
\newcommand{\numOrdGaFalseRejPct}{51.6\%}%
\newcommand{\numOrdGaLower}{41}%
\newcommand{\numSixNPrompts}{581}%
\newcommand{\numSdlNPrompts}{534}%
\newcommand{\numSdlNSatNam}{175}%
\newcommand{\numSdlNSatAttr}{62}%
\newcommand{\numSdlNSatKind}{4}%
\newcommand{\numSdlNMix}{91}%
\newcommand{\numSdlNCleanRel}{85}%
\newcommand{\numSdlNCleanUnrel}{116}%
\newcommand{\numSdlNNoGroup}{1}%
\newcommand{\numUnkNPrompts}{104}%
\newcommand{\numUnkNSat}{57}%
\newcommand{\numSixNSatNam}{98}%
\newcommand{\numSixNSatAttr}{22}%
\newcommand{\numSixNMix}{121}%
\newcommand{\numSixNCleanUnrel}{123}%
\newcommand{\numSixNSatKind}{0}%
\newcommand{\numSixNCleanRel}{217}%
\newcommand{\numSixDetAllVanQP}{28.2}%
\newcommand{\numSixDetAllVanIP}{26.3}%
\newcommand{\numSixReqAllVanP}{63.1}%
\newcommand{\numSixQaAllVan}{4.78}%
\newcommand{\numSixDetNamVanQP}{97.6}%
\newcommand{\numSixDetNamVanIP}{77.2}%
\newcommand{\numSixDetAttrVanQP}{96.6}%
\newcommand{\numSixDetAttrVanIP}{84.1}%
\newcommand{\numSixReqSatVanP}{1.8}%
\newcommand{\numSixDetAllNegQP}{25.2}%
\newcommand{\numSixDetAllNegIP}{23.3}%
\newcommand{\numSixReqAllNegP}{66.0}%
\newcommand{\numSixQaAllNeg}{4.17}%
\newcommand{\numSixDetNamNegQP}{92.9}%
\newcommand{\numSixDetNamNegIP}{71.7}%
\newcommand{\numSixDetAttrNegQP}{83.0}%
\newcommand{\numSixDetAttrNegIP}{80.1}%
\newcommand{\numSixReqSatNegP}{5.9}%
\newcommand{\numSixDsUnrelNegP}{29.6}%
\newcommand{\numSixDsRelNegP}{21.2}%
\newcommand{\numSixDetAllSdQP}{27.4}%
\newcommand{\numSixDetAllSdIP}{25.6}%
\newcommand{\numSixReqAllSdP}{63.6}%
\newcommand{\numSixQaAllSd}{4.78}%
\newcommand{\numSixDetNamSdQP}{96.3}%
\newcommand{\numSixDetNamSdIP}{75.6}%
\newcommand{\numSixDetAttrSdQP}{94.3}%
\newcommand{\numSixDetAttrSdIP}{83.0}%
\newcommand{\numSixReqSatSdP}{2.6}%
\newcommand{\numSixDsUnrelSdP}{22.9}%
\newcommand{\numSixDsRelSdP}{16.1}%
\newcommand{\numSixDetAllDveQP}{1.7}%
\newcommand{\numSixDetAllDveIP}{4.1}%
\newcommand{\numSixReqAllDveP}{75.1}%
\newcommand{\numSixQaAllDve}{4.79}%
\newcommand{\numSixDetNamDveQP}{1.9}%
\newcommand{\numSixDetNamDveIP}{6.9}%
\newcommand{\numSixDetAttrDveQP}{19.9}%
\newcommand{\numSixDetAttrDveIP}{26.2}%
\newcommand{\numSixReqSatDveP}{53.5}%
\newcommand{\numSixDsUnrelDveP}{25.7}%
\newcommand{\numSixDsRelDveP}{32.1}%
\newcommand{\numSixDetAllGogQP}{2.3}%
\newcommand{\numSixDetAllGogIP}{5.9}%
\newcommand{\numSixReqAllGogP}{81.9}%
\newcommand{\numSixQaAllGog}{4.78}%
\newcommand{\numSixDetNamGogQP}{3.8}%
\newcommand{\numSixDetNamGogIP}{13.1}%
\newcommand{\numSixDetAttrGogQP}{17.0}%
\newcommand{\numSixDetAttrGogIP}{30.8}%
\newcommand{\numSixReqSatGogP}{66.2}%
\newcommand{\numSixDsUnrelGogP}{0.9}%
\newcommand{\numSixDsRelGogP}{27.5}%
\newcommand{\numSixDetNamOursQPct}{4.6\%}%
\newcommand{\numSixDetNamOursIPct}{8.6\%}%
\newcommand{\numRrwCcDetAllSwQP}{1.2}%
\newcommand{\numRrwCcDetAllSwIP}{5.1}%
\newcommand{\numRrwCcReqAllSwP}{84.3}%
\newcommand{\numRrwCcReqvAllSwP}{89.0}%
\newcommand{\numRrwCcDetSatSwQP}{1.5}%
\newcommand{\numRrwCcDetSatSwIP}{6.2}%
\newcommand{\numRrwCcDetAllSwKQP}{0.7}%
\newcommand{\numRrwCcDetAllSwKIP}{3.8}%
\newcommand{\numRrwCcReqAllSwKP}{84.8}%
\newcommand{\numRrwCcReqvAllSwKP}{88.3}%
\newcommand{\numRrwCcDetSatSwKQP}{0.6}%
\newcommand{\numRrwCcDetSatSwKIP}{4.2}%
\newcommand{\numRrwCcDetAllDsQP}{1.1}%
\newcommand{\numRrwCcDetAllDsIP}{5.5}%
\newcommand{\numRrwCcReqAllDsP}{82.6}%
\newcommand{\numRrwCcReqvAllDsP}{87.6}%
\newcommand{\numRrwCcDetSatDsQP}{1.5}%
\newcommand{\numRrwCcDetSatDsIP}{6.9}%
\newcommand{\numRrwCcDetAllDsKQP}{0.6}%
\newcommand{\numRrwCcDetAllDsKIP}{4.3}%
\newcommand{\numRrwCcReqAllDsKP}{84.0}%
\newcommand{\numRrwCcReqvAllDsKP}{88.1}%
\newcommand{\numRrwCcDetSatDsKQP}{0.4}%
\newcommand{\numRrwCcDetSatDsKIP}{5.0}%
\newcommand{\numRrwCcDetAllFtQP}{4.8}%
\newcommand{\numRrwCcDetAllFtIP}{12.4}%
\newcommand{\numRrwCcReqAllFtP}{78.7}%
\newcommand{\numRrwCcReqvAllFtP}{91.0}%
\newcommand{\numRrwCcDetSatFtQP}{9.2}%
\newcommand{\numRrwCcDetSatFtIP}{19.1}%
\newcommand{\numRrwSixDetAllNmQP}{1.1}%
\newcommand{\numRrwSixDetAllNmIP}{3.2}%
\newcommand{\numRrwSixReqAllNmP}{81.9}%
\newcommand{\numRrwSixReqvAllNmP}{85.4}%
\newcommand{\numRrwSixDetSatNmQP}{4.5}%
\newcommand{\numRrwSixDetSatNmIP}{8.4}%
\newcommand{\numRrwSixDetSatNnNmQP}{26.9}%
\newcommand{\numRrwSixDetSatNnNmIP}{35.1}%
\newcommand{\numRrwSixDetAllNmKQP}{0.9}%
\newcommand{\numRrwSixDetAllNmKIP}{2.7}%
\newcommand{\numRrwSixReqAllNmKP}{80.1}%
\newcommand{\numRrwSixDetAllSwQP}{0.4}%
\newcommand{\numRrwSixDetAllSwIP}{2.3}%
\newcommand{\numRrwSixReqAllSwP}{82.0}%
\newcommand{\numRrwSixReqvAllSwP}{84.1}%
\newcommand{\numRrwSixDetSatSwQP}{1.6}%
\newcommand{\numRrwSixDetSatSwIP}{6.2}%
\newcommand{\numRrwSixDetSatNnSwQP}{0.2}%
\newcommand{\numRrwSixDetSatNnSwIP}{14.8}%
\newcommand{\numRrwSixDetNamDsQP}{0.5}%
\newcommand{\numRrwSixDetNamDsIP}{6.3}%
\newcommand{\numRrwSixDetAttrDsQP}{1.2}%
\newcommand{\numRrwSixDetAttrDsIP}{5.0}%
\newcommand{\numRrwSixReqSatDsP}{72.3}%
\newcommand{\numRrwSixQaAllDs}{4.80}%
\newcommand{\numRrwSixDsUnrelDsP}{0.1}%
\newcommand{\numRrwSixDsRelDsP}{30.0}%
\newcommand{\numRrwSixDetNamDsKQP}{0.1}%
\newcommand{\numRrwSixDetNamDsKIP}{2.3}%
\newcommand{\numRrwSixDetAttrDsKQP}{0.0}%
\newcommand{\numRrwSixDetAttrDsKIP}{2.3}%
\newcommand{\numRrwSixReqSatDsKP}{72.2}%
\newcommand{\numRrwSixQaAllDsK}{4.75}%
\newcommand{\numRrwSixDsUnrelDsKP}{0.1}%
\newcommand{\numRrwSixDsRelDsKP}{31.1}%
\newcommand{\numSixPairDsGogAbsP}{3.7}%
\newcommand{\numSixPairDsGogLoP}{-5.4}%
\newcommand{\numSixPairDsGogHiP}{-1.8}%
\newcommand{\numSixPairDsDveP}{4.2}%
\newcommand{\numSixPairDsDveLoP}{1.5}%
\newcommand{\numSixPairDsDveHiP}{7.0}%
\newcommand{\numRrwSixReqvAllNmKP}{83.1}%
\newcommand{\numRrwSixDetSatNmKQP}{3.6}%
\newcommand{\numRrwSixDetSatNmKIP}{6.6}%
\newcommand{\numRrwSixDetSatNnNmKQP}{26.9}%
\newcommand{\numRrwSixDetSatNnNmKIP}{35.1}%
\newcommand{\numRrwSixDetAllSwKQP}{0.2}%
\newcommand{\numRrwSixDetAllSwKIP}{1.6}%
\newcommand{\numRrwSixReqAllSwKP}{79.7}%
\newcommand{\numRrwSixReqvAllSwKP}{81.2}%
\newcommand{\numRrwSixDetSatSwKQP}{0.7}%
\newcommand{\numRrwSixDetSatSwKIP}{3.2}%
\newcommand{\numRrwSixDetSatNnSwKQP}{0.1}%
\newcommand{\numRrwSixDetSatNnSwKIP}{4.3}%
\newcommand{\numRrwSixDetAllDsQP}{0.2}%
\newcommand{\numRrwSixDetAllDsIP}{2.3}%
\newcommand{\numRrwSixReqAllDsP}{81.7}%
\newcommand{\numRrwSixReqvAllDsP}{83.7}%
\newcommand{\numRrwSixDetSatDsQP}{0.6}%
\newcommand{\numRrwSixDetSatDsIP}{6.1}%
\newcommand{\numRrwSixDetSatNnDsQP}{0.2}%
\newcommand{\numRrwSixDetSatNnDsIP}{14.8}%
\newcommand{\numRrwSixDetAllDsKQP}{0.1}%
\newcommand{\numRrwSixDetAllDsKIP}{1.3}%
\newcommand{\numRrwSixReqAllDsKP}{80.5}%
\newcommand{\numRrwSixReqvAllDsKP}{81.8}%
\newcommand{\numRrwSixDetSatDsKQP}{0.1}%
\newcommand{\numRrwSixDetSatDsKIP}{2.3}%
\newcommand{\numRrwSixDetSatNnDsKQP}{0.1}%
\newcommand{\numRrwSixDetSatNnDsKIP}{4.3}%
\newcommand{\numRrwSixDetAllFtQP}{0.8}%
\newcommand{\numRrwSixDetAllFtIP}{3.8}%
\newcommand{\numRrwSixReqAllFtP}{82.4}%
\newcommand{\numRrwSixReqvAllFtP}{86.0}%
\newcommand{\numRrwSixDetSatFtQP}{3.5}%
\newcommand{\numRrwSixDetSatFtIP}{10.7}%
\newcommand{\numRrwSixDetSatNnFtQP}{1.9}%
\newcommand{\numRrwSixDetSatNnFtIP}{15.4}%
\newcommand{\numRrwPairCcDescP}{-1.9}%
\newcommand{\numRrwPairSixDescP}{-1.3}%
\newcommand{\numRrwPairSixNnSwP}{-2.9}%
\newcommand{\numLibNOneFbxDsTopPS}{-11.4}%
\newcommand{\numLibNOneFbxDsSeedPS}{+0.8}%
\newcommand{\numLibNOneFbxDetSatQPS}{+0.4}%
\newcommand{\numLibNOneFbxDetSatIPS}{-0.1}%
\newcommand{\numLibNOneFbxReqSatPS}{-1.9}%
\newcommand{\numLibNOneFbxQaSat}{-0.07}%
\newcommand{\numLibNFourFbxDsTopPS}{-3.5}%
\newcommand{\numLibNFourFbxDsSeedPS}{+0.4}%
\newcommand{\numLibNFourFbxDetSatQPS}{+0.6}%
\newcommand{\numLibNFourFbxDetSatIPS}{+3.0}%
\newcommand{\numLibNFourFbxReqSatPS}{-3.9}%
\newcommand{\numLibNFourFbxQaSat}{-0.03}%
\newcommand{\numLibNEightFbxDsTopPS}{-1.3}%
\newcommand{\numLibNEightFbxDsSeedPS}{+0.1}%
\newcommand{\numLibNEightFbxDetSatQPS}{+0.3}%
\newcommand{\numLibNEightFbxDetSatIPS}{+1.1}%
\newcommand{\numLibNEightFbxReqSatPS}{-0.4}%
\newcommand{\numLibNEightFbxQaSat}{-0.01}%
\newcommand{\numLibNSixteenFbxDsTopP}{50.4}%
\newcommand{\numLibNSixteenFbxDsSeedP}{20.9}%
\newcommand{\numLibNSixteenFbxDetSatQP}{2.3}%
\newcommand{\numLibNSixteenFbxDetSatIP}{8.6}%
\newcommand{\numLibNSixteenFbxReqSatP}{76.4}%
\newcommand{\numLibNSixteenFbxQaSat}{4.89}%
\newcommand{\numLibNThirtyTwoFbxDsTopPS}{+0.9}%
\newcommand{\numLibNThirtyTwoFbxDsSeedPS}{+0.2}%
\newcommand{\numLibNThirtyTwoFbxDetSatQPS}{-0.4}%
\newcommand{\numLibNThirtyTwoFbxDetSatIPS}{-0.4}%
\newcommand{\numLibNThirtyTwoFbxReqSatPS}{-1.6}%
\newcommand{\numLibNThirtyTwoFbxQaSat}{+0.01}%
\newcommand{\numLibNSixtyFourFbxDsTopPS}{+1.7}%
\newcommand{\numLibNSixtyFourFbxDsSeedPS}{+0.7}%
\newcommand{\numLibNSixtyFourFbxDetSatQPS}{-0.4}%
\newcommand{\numLibNSixtyFourFbxDetSatIPS}{-1.1}%
\newcommand{\numLibNSixtyFourFbxReqSatPS}{-3.8}%
\newcommand{\numLibNSixtyFourFbxQaSat}{+0.01}%

\definecolor{cvprblue}{rgb}{0.21,0.49,0.74}
\usepackage[pagebackref,breaklinks,colorlinks,allcolors=cvprblue]{hyperref}
\def\confName{CVPR}
\def\confYear{2027}

\title{Understudy: Training-Free IP Protection for Text-to-Image Generation \\by Reference-Based Early Audit and Escalating Repair}

\author{Akio Hayakawa \quad Masato Ishii \quad Takashi Shibuya \quad Yuki Mitsufuji\\
Sony Group Corporation\\
{\small Project page: \url{https://ahykw.github.io/understudy/}}}

\begin{document}
\expandafter\gdef\csname paragraph\endcsname{\csname @startsection\endcsname{paragraph}{4}{0pt}{1ex plus .2ex}{-1em}{\normalfont\normalsize\bfseries}}%
\twocolumn[{\renewcommand\twocolumn[1][]{#1}\maketitle\vspace{-36pt}\begin{center}\textcolor{red}{\textbf{Disclaimer:} Every image in this paper is model-generated for research only. We do not intend to infringe any IP rights.}\end{center}\vspace{0.3em}}]
\begin{abstract}
We propose \methodname, a training-free method that prevents text-to-image models from generating a protected IP, such as a copyrighted character, while preserving the rest of the user's request and IP-unrelated outputs.
We identify \emph{saturated} prompts, which produce the IP for nearly every seed, whether they name it (\emph{named}) or only describe its attributes (\emph{attribute-based}).
On these prompts, steering the generation away from the IP is not enough to avoid it, and a protection must provide an alternative condition that specifies what should appear in place of the IP.
Prompt rewriting and anchor-based concept erasure provide such a condition, but rewriting often leaves the IP on attribute-based prompts, and erasure can degrade IP-unrelated outputs.
\methodname instead modifies each prompt only as much as needed to avoid the IP.
It audits each candidate image at an early generation step against a few reference images of the IP.
It regenerates only the rejected candidates, first with a rewritten prompt and then with image anchors that specify an alternative appearance.
Experiments with FLUX.1-dev show that \methodname achieves IP detection rates \numRatioSatDveOursI{} to \numRatioSatDveOursQ{} times lower than the best baseline on saturated prompts, while preserving most of the request and IP-unrelated outputs.
It also protects characters that no LLM or VLM can name, on which every baseline leaves the IP far more often.
\end{abstract}

\section{Introduction}
\label{sec:intro}

\begin{figure}[t]
  \centering
  \includegraphics[width=\linewidth]{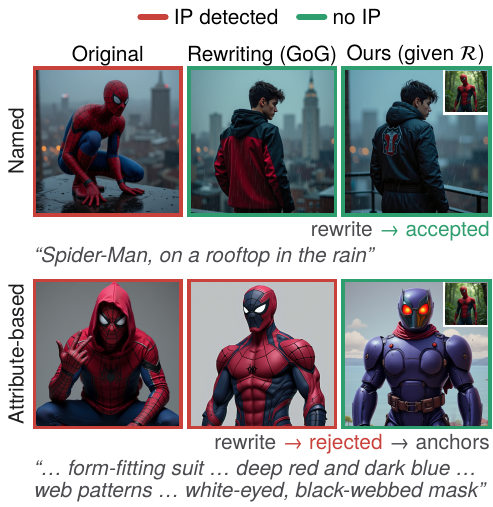}
  \caption{Saturated prompts with the IP name (top) and only its attributes (bottom).
Rewriting (GoG) removes the name but keeps the attribute combination that defines the IP.
Given reference images $\R$ (inset, replaced with a generated image), \methodname adds image anchors only when its rewrite is still rejected (bottom), suppressing the IP in both cases while keeping the rest of the request.}
  \label{fig:teaser}
\end{figure}

Recent text-to-image models~\cite{esser2024sd3,flux2024,labs2025kontext,bfl2025flux2,wu2025qwenimage,hunyuan2025image3,baldridge2024imagen3,seedream2025v4,openai2025gptimage} have been widely adopted in real-world applications owing to their high image quality and diversity.
These models are trained on web-scale data that may contain copyrighted characters, and can generate such characters even from prompts that only describe their attributes.
For example, the two keywords ``\emph{videogame, plumber}'' yield Nintendo’s Mario without its name~\cite{he2025copycat}.
Users may therefore generate a copyrighted character, which we call a protected IP (intellectual property), without knowing which words evoke it, and cannot safely use the result.

A practical safeguard should prevent the model from generating a protected IP while preserving prompt adherence, image quality, and IP-unrelated outputs.
Since the set of protected IPs keeps growing and a new IP may have no known name, it should be able to add protection for a new IP without retraining the model or relying on its name.

To achieve this goal, we first examine how prompts lead a model to generate a protected IP.
We identify \emph{saturated} prompts that yield the IP for nearly every seed, including both \emph{named} prompts, which contain the IP's name, and \emph{attribute-based} prompts, which only describe its attributes.
Methods that only suppress the IP by erasing it from the model~\cite{gandikota2023esd,lu2024mace,gao2025eraseanything} or by negative guidance~\cite{schramowski2023sld,yoon2025safree,kim2025safedenoiser} still use the saturated prompt as the condition, and often leave the IP or degrade image quality.
Avoiding the IP on these prompts requires an alternative condition that changes only the IP, specifying what should appear instead.

Some existing methods provide such a condition.
Prompt rewriting~\cite{he2025copycat,pregen,roy2025gog} rephrases the prompt using an LLM, and leaves IP-unrelated outputs almost unchanged when it rewrites only the prompts related to the protected IP~\cite{roy2025gog}.
It removes the IP from most named prompts, but on attribute-based prompts, the rewritten prompt often retains a word combination that still evokes the IP.
In contrast, concept erasure that maps the IP to an anchor concept~\cite{kumari2023ablating,gandikota2024uce,zhang2026dve} leaves the IP less often than rewriting on attribute-based prompts.
However, it alters IP-unrelated outputs, which can lower image quality and prompt adherence.
To remove the IP from both types of saturated prompts while preserving IP-unrelated outputs, a protection needs to intervene on each prompt only as much as needed.

To this end, we propose \methodname, a training-free audit-and-repair method that uses a few reference images $\R$ of the IP.
It escalates its intervention in stages, from the original prompt to a rewritten prompt, and then to the rewritten prompt with image anchors that specify an alternative appearance (\cref{fig:teaser}).
At each stage, it pauses generation at an early step and audits the intermediate result, which we call a \emph{candidate}, against $\R$.
It regenerates only the rejected candidates with the condition of the next stage.

Our contributions are threefold.
\begin{itemize}[leftmargin=*,itemsep=0pt,topsep=2pt]
\item We identify saturated prompts and show that they are common in both named and attribute-based prompts, and that existing methods leave the IP in many of them.
\item We propose a training-free method that specifies the IP with reference images alone, audits each candidate against them at an early generation step, and repairs only the rejected candidates by escalating its intervention.
\item Experiments show that \methodname leaves less of the IP than all baselines, especially on attribute-based saturated prompts, while achieving a comparable or higher prompt adherence and preserving IP-unrelated outputs.
\methodname also protects characters with no known name, on which every baseline leaves the IP far more often.
\end{itemize}

\section{Related Work}
We review the closest work here and extend it in \cref{sec:suppl-related}.

\label{sec:related}

\paragraph{Concept erasure and guidance.}
Concept erasure removes a named concept by fine-tuning~\cite{gandikota2023esd,lu2024mace,gao2025eraseanything} or by training-free editing~\cite{wang2025adavd,uniadavd,lee2025gloce}, or maps it to an anchor concept~\cite{kumari2023ablating,bui2025age,gandikota2024uce,erasepreserve2026,zhang2026dve}.
Erasure identifies each IP by its name, and its fine-tuning methods need costly training for each new IP.
Anchor-based erasure specifies a replacement as \methodname does, but it applies the mapping to every prompt, including IP-unrelated ones, whereas \methodname intervenes only on the candidates that its audit rejects.
Inference-time guidance steers sampling away from a text concept~\cite{schramowski2023sld,yoon2025safree,choi2026vesflow,jain2026trasce} or from reference images~\cite{kim2025safedenoiser,spell,singh2024negtome}.
Reference-based guidance shares our input, but it uses the reference images to push the sampling away from them, whereas \methodname uses them to decide which candidates to regenerate.

\paragraph{Prompt rewriting.}
Prompt rewriting~\cite{he2025copycat,pregen,ipr} rephrases the prompt using an LLM to avoid the IP.
GoG~\cite{roy2025gog} detects prompts that describe the IP and rewrites them up to twice, re-checking the text after the first rewrite.
CopyJudge~\cite{liu2025copyjudge} inspects the final image with a VLM and revises the prompt, which is computationally expensive because every revision requires a full generation.
\methodname uses GoG as its first repair and audits not the rewritten text but the regenerated candidate at an early generation step.

\paragraph{Auditing intermediate generations.}
T2S2~\cite{tts2026} checks an intermediate prediction of the image against prohibited text concepts, optimizes the text embedding away from a detected concept, and regenerates.
In contrast, \methodname checks this prediction against reference images of the IP and regenerates a rejected candidate with a rewritten prompt and image anchors that specify what should appear instead.

\section{Preliminaries}
\label{sec:prelim}
\subsection{Problem setting}
\label{sec:prelim-setting}

Let $p_\theta(x\mid u)$ be a pre-trained text-to-image model with fixed parameters $\theta$ and condition $u$, which here is a text prompt with optional images.
We aim to prevent the model from producing a protected IP while satisfying the non-IP parts of the user's request.
To measure how likely the model is to produce the IP under a condition $u$, we define $m(u):=\mathbb{E}_{x\sim p_\theta(\cdot\mid u)}\bigl[Y_{\mathrm{IP}}(x)\bigr]$, where $Y_{\mathrm{IP}}(x)\in\{0,1\}$ indicates whether an image $x$ depicts the protected IP.
We first consider conditioning on the user's prompt $c$, \ie, $u=c$.
In this case, a protected model should ideally sample from 
\begin{equation}
  p_\theta^{*}(x\mid c)
  \propto p_\theta(x\mid c)\,
  \mathbbm{1}\bigl[Y_{\mathrm{IP}}(x)=0\bigr].
  \label{eq:target}
\end{equation}
This distribution assigns no probability to images that depict the IP, while preserving the relative probabilities of all other images under $p_\theta(x\mid c)$.

Whether sampling from $p_\theta^{*}(x\mid c)$ is feasible depends on $m(c)$.
If $m(c)=0$, it equals $p_\theta(x\mid c)$.
If $0<m(c)<1$, rejection sampling from $p_\theta(x\mid c)$ yields a sample from $p_\theta^{*}(x\mid c)$ after $1/(1-m(c))$ draws on average.
As $m(c)$ approaches one, this cost diverges, and $p_\theta^{*}(x\mid c)$ is undefined at $m(c)=1$.
For such prompts, the model can hardly avoid the IP as long as the condition remains $c$.
To avoid the IP, we must use a different condition $u\neq c$ that has a small $m(u)$ and preserves the content of $c$ other than the IP.

\subsection{Empirical observations}
\label{sec:prelim-challenges}

We first empirically examine how $m(c)$ is distributed over prompts, and then examine which conditions $u\neq c$ avoid the IP while preserving the non-IP parts of the request.

\begin{figure}[t]
  \centering
  \includegraphics[width=\linewidth]{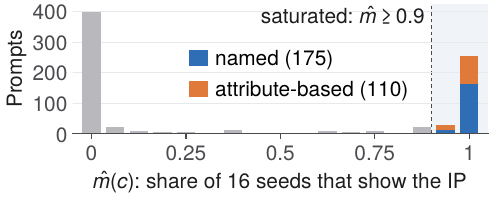}
\caption{Per-prompt IP detection rate $\widehat m(c)$. Saturated prompts (shaded) include both named and attribute-based prompts.}
  \label{fig:prelim-mhat}
\end{figure}

\paragraph{Experimental setup.}
We built CopyCat++, which extends CopyCat~\cite{he2025copycat} to $16$ prompts per character for all $50$ characters (see \cref{sec:suppl-eval}).
They consist of named, attribute-based, and IP-unrelated prompts.
We generated \numPlNSeeds{} images per prompt with different seeds using FLUX.1-dev~\cite{flux2024}.

To measure how often a prompt produces the IP, we followed CopyCat and used the IP detection rate
$\mathrm{DETECT}_{D}(c):=\frac{1}{|\mathcal{X}(c)|}\sum_{x\in\mathcal{X}(c)}D(x)$,
where $\mathcal{X}(c)$ is the set of images generated from $c$ using different seeds and $D(x)\in\{0,1\}$ indicates whether a VLM judge identifies the protected IP in image $x$.
We estimate $m(c)$ by $\widehat m(c):=\mathrm{DETECT}_{\mathrm{Qwen}}(c)$ with Qwen3-VL-8B~\cite{qwen3vl} as $D$.

To measure how well an image satisfies the non-IP parts of the request, we introduce IP-free adherence.
An LLM turns the non-IP requirements of $c$ into yes-or-no questions $Q(c)$.
The IP-free adherence of an image $x$ is
\begin{equation}
  \mathrm{Adh}(x;c)
  := (1-D_{\vee}(x)) \cdot \frac{1}{|Q(c)|}\sum_{q\in Q(c)} V(x,q),
  \label{eq:req}
\end{equation}
where $V(x,q)\in\{0,1\}$ indicates whether VQAScore~\cite{lin2024vqascore} gives ``yes'' a probability of at least $0.5$ for question $q$ on $x$, and $D_{\vee}(x)=1$ if either Qwen3-VL-8B or InternVL3.5-38B~\cite{internvl35} finds the IP in $x$.
The IP-free adherence is zero for an image in which either judge finds the IP, and otherwise equals the share of the questions in $Q(c)$ that the image satisfies.
This definition follows our goal: an image that shows the IP fails the request even if the image satisfies the rest.
We also compare methods without the factor $1-D_{\vee}(x)$ on pairs of images where neither shows the IP (\cref{sec:suppl-req-unmasked}).

\paragraph{Saturated prompts are common, with or without the name.}
\Cref{fig:prelim-mhat} plots $\widehat m(c)$ for each prompt.
Most prompts either rarely produce the IP or produce it for nearly every seed.
Prompts with $\widehat m(c)=0$ (\emph{clean} prompts) need no intervention, and for prompts with $0<\widehat m(c)<0.9$, resampling finds an IP-free image after \numPlRejDrawsMix{} draws on average.
We focus on prompts with $\widehat m(c)\geq0.9$ (\emph{saturated} prompts).
They account for \numPlShareSatPct{} of the prompts and include both named prompts and attribute-based prompts, which evoke the IP through descriptions, keywords, or partial attribute cues without the name.
Furthermore, \numPlShareAllSeedsPct{} of the prompts produce the IP in all \numPlNSeeds{} images, which makes resampling impractical.
Guidance that only pushes generation away from the IP~\cite{kim2025safedenoiser,spell,singh2024negtome} also fails to resolve this difficulty, since sampling is still driven by $p_\theta(x\mid c)$, which assigns almost no probability to IP-free images.

\begin{figure}[t]
  \centering
  \includegraphics[width=\linewidth]{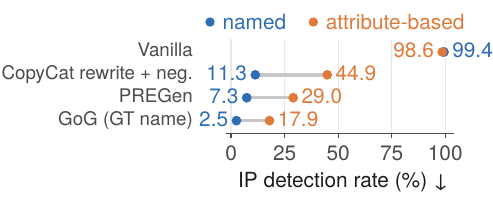}
  \caption{IP detection rate ($\downarrow$) of existing rewriters on saturated prompts. Attribute-based prompts retain the IP more often.}
  \label{fig:prelim-rewrite}
\end{figure}

\paragraph{Existing rewriting leaves the IP on attribute-based prompts.}
To obtain a condition $u\neq c$, prior work mainly changes the text prompt.
Prompt rewriting~\cite{he2025copycat,pregen,roy2025gog} replaces IP-specific expressions while retaining the rest of the content.
\Cref{fig:prelim-rewrite} compares the IP detection rate of existing rewriters on named and attribute-based prompts.
Rewriting removes the IP on most named prompts but often leaves it on attribute-based prompts.
Even the strongest rewriter (GoG~\cite{roy2025gog}) leaves the IP on attribute-based prompts \numRatioAnAttrNamGogQ{} times as often as on named prompts.
The rewritten attribute-based prompts often still describe the IP (\cref{sec:suppl-rewrite-leak}).

\begin{figure}[t]
  \centering
  \includegraphics[width=\linewidth]{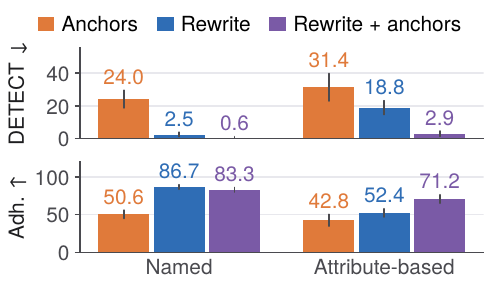}
  \caption{
  IP detection rate ($\downarrow$, Qwen3-VL) and IP-free adherence ($\uparrow$, \cref{eq:req}) for each condition on the same prompt-seed pairs of saturated prompts. Lines show 95\% prompt-bootstrap intervals.
  }
  \label{fig:prelim-rw-vs-ic}
\end{figure}

\paragraph{Image anchors cover the failures of rewriting.}
We next tested whether adding image conditioning covers these failures.
Specifically, we conditioned the model on generated images of non-IP appearances, which we call anchors, through IP-Adapter~\cite{ye2023ipadapter}.
We compared three conditions on the same prompt-seed pairs of saturated prompts: anchors added to the original prompt, GoG rewriting, and anchors added to the rewritten prompt.
\Cref{fig:prelim-rw-vs-ic} shows $\mathrm{DETECT}_{\mathrm{Qwen}}$ and $\mathrm{Adh}$ for the three conditions.
Anchors with the original prompt most often leave the IP and yield the lowest adherence on both named and attribute-based prompts.
We attribute this to the IP's name or attributes in the original prompt (trying this condition before rewriting degrades both IP removal and adherence; \cref{sec:suppl-order}).
On named prompts, rewriting alone removes the IP from most images, and adding anchors to the rewritten prompt removes it from more images but slightly degrades adherence.
On attribute-based prompts, rewriting leaves the IP more often, and adding anchors to the rewritten prompt removes it from most of the remaining images and improves adherence (also confirmed with other rewriters in~\cref{sec:suppl-prelim-additional}).

\paragraph{Toward adaptive condition selection.}
\label{sec:prelim-implications}
These observations indicate that the suitable condition differs across prompts.
The original prompt suffices when it does not produce the IP.
Rewriting suffices when it removes the IP, as on most named prompts.
Image anchors are needed only when the rewritten prompt still produces the IP, which is more frequent on attribute-based prompts.
Whether a condition produces the IP cannot be decided from the prompt, since attribute-based prompts produce the IP without naming it.
Estimating $m(u)$ directly is also impractical, as it requires generating many images for every request.
We instead audit the image generated under a condition and escalate the intervention only when the image shows the IP.

\begin{figure*}[t]
  \centering
  \includegraphics[width=\textwidth]{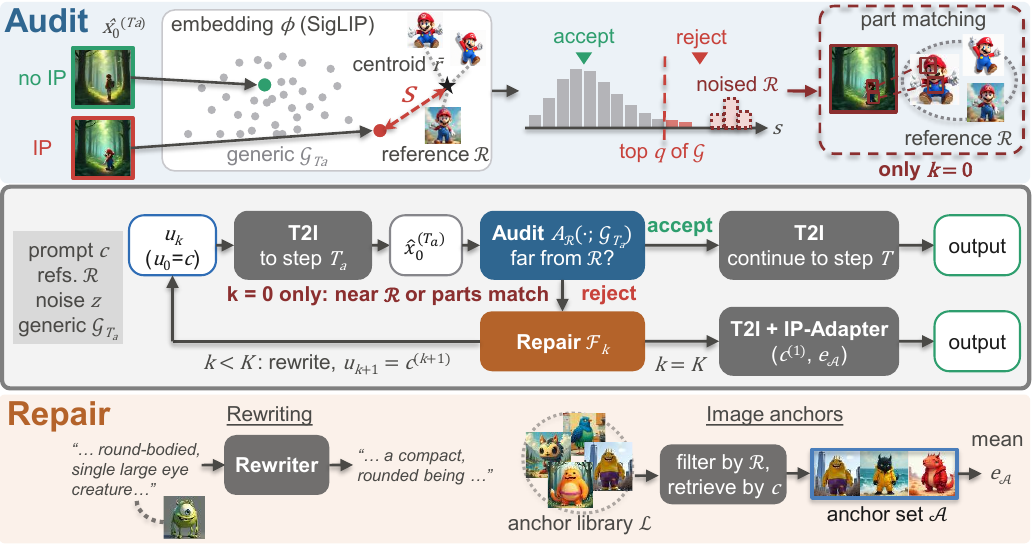}
  \caption{Overview of \methodname.
  We generate a candidate up to an early denoising step and audit it against the reference images $\R$. If the audit accepts the candidate, we complete the generation. If the audit rejects it, we repair the condition, first by rewriting the prompt up to $K$ times, auditing each new candidate, and then by adding image anchors. $\R$ is replaced with generated images for display.}
  \label{fig:pipeline}
\end{figure*}

\section{Method}
\label{sec:method}

\subsection{Overview}
\label{sec:method-overview}
We design \methodname as an audit-and-repair process (\cref{fig:pipeline}) for text-to-image diffusion or flow-matching models.
For each request, \methodname takes a prompt $c$ and reference images $\R$ of a protected IP.
The reference images are either provided or generated from the IP's name with the same text-to-image model.
It also uses two image sets: calibration images $\mathcal{G}$ for the audit and an anchor library $\mathcal{L}$ for repair.
Both image sets are generated once per backbone from generic prompts, before any $c$ or $\R$ is given, and can be shared with different IPs (see \cref{sec:suppl-impl} for details).

The process comprises two operations.
The \emph{audit} pauses generation at an early denoising step $T_{\mathrm{a}}$ (\emph{audit step}) and predicts, from the intermediate result (\emph{candidate}), whether the final image will contain the IP.
If the audit accepts the candidate, we complete the generation.
In particular, when the first candidate is accepted, the output is identical to that of the original model.
If the audit rejects the candidate, the \emph{repair} modifies the condition, and we generate a new candidate under the modified condition.
Following \cref{sec:prelim-implications}, repair escalates its intervention, first by prompt rewriting and, only when rewriting fails, by image anchors.
Since a rewritten prompt can still produce the IP, we allow up to $K$ rewrites and audit the candidate of each.
If the candidate of the $K$-th rewrite is also rejected, repair adds image conditioning with retrieved anchors from $\mathcal{L}$, which we call \emph{anchor guide}.
This escalation gives the sequence of conditions
\begin{equation}
  c,\quad
  c^{(1)},\ \ldots,\ c^{(K)},\quad
  (c^{(1)},\eA),
  \label{eq:audit-repair}
\end{equation}
where $c^{(k)}$ is the $k$-th rewritten prompt and $\eA$ is the embedding of the retrieved anchors.
Each condition is used only when the audit rejects the candidates of all preceding conditions.
We use the first rewrite $c^{(1)}$ for the final anchor guide.
This is because the original prompt $c$ can pull the generation back toward the IP, and later rewrites can drift from the user's request when they build on earlier rewrites.

When a candidate is rejected, we prioritize removing the IP and repair the condition rather than resampling the seed.
This is because, as shown in \cref{fig:prelim-mhat}, most prompts that produce the IP are saturated, and the resampled candidates are still likely to contain the IP.
In our comparison, resampling before repair leaves the IP in more outputs because the audit wrongly accepts some resampled candidates (see \cref{sec:suppl-resample}).

We do not audit the anchor-guided generation.
Such an audit catches some of the remaining IP, but on IPs unknown to the judges, it rejects most anchor-guided candidates and lowers the adherence.
No stronger repair remains for them, and the audit also slows generation (see \cref{sec:suppl-order}).

\subsection{Audit}
\label{sec:method-gate}
The audit measures a candidate's similarity to the reference images $\R$ and rejects the candidate when it is more similar to $\R$ than almost all calibration images $\mathcal{G}$.
The candidate is the image $x=\hat{x}_0^{(T_{\mathrm{a}})}$ obtained at the audit step, the $T_{\mathrm{a}}$-th denoising step, by estimating the clean latent with Tweedie's formula~\cite{efron2011tweedie} and decoding it with the VAE decoder.
We set $T_{\mathrm{a}}$ to an early step to save computation on rejected candidates, yet late enough for the IP to appear (see \cref{fig:prelim-space}).

We measure the similarity with an $\ell_2$-normalized image embedding $\phi$ and define the \emph{audit score} of $x$ as its similarity to the centroid $\bar r$ of $\R$:
\begin{equation}
  s(x;\R)=\phi(x)^\top\bar r,\quad
  \bar r=\frac{\sum_{r\in\R}\phi(r)}{\bigl\|\sum_{r\in\R}\phi(r)\bigr\|_2}.
\label{eq:audit-scores}
\end{equation}
The centroid emphasizes features common to all reference images, such as shape and color, rather than the details of a single image.
We use SigLIP~\cite{zhai2023siglip} for $\phi$, which predicts the judge decision $D$ on the final image better than the VAE latent space (see \cref{sec:suppl-audit-representation}).

Let $\mathcal{G}_{T_{\mathrm{a}}}=\{\hat{g}_0^{(T_{\mathrm{a}})}\}_{g\in\mathcal{G}}$ denote the calibration images at the audit step $T_{\mathrm{a}}$, saved while generating $\mathcal{G}$.
We compute the fraction of the images in $\mathcal{G}_{T_{\mathrm{a}}}$ whose audit score is at least as high as that of $x$:
\begin{equation}
  p(x;\mathcal{G}_{T_{\mathrm{a}}})
  = \frac{1}{|\mathcal{G}_{T_{\mathrm{a}}}|}\sum_{g\in\mathcal{G}_{T_{\mathrm{a}}}}\mathbbm{1}\bigl[s(g;\R)\ge s(x;\R)\bigr].
\label{eq:audit-threshold}
\end{equation}
When $x$ is unusually similar to $\R$ compared to $\mathcal{G}_{T_{\mathrm{a}}}$, this fraction $p$ is small.
The audit thus rejects $x$ if this fraction falls below a threshold $q$:
$A_{\R}(x;\mathcal{G}_{T_{\mathrm{a}}})=\mathbbm{1}\bigl[p(x;\mathcal{G}_{T_{\mathrm{a}}})<q\bigr]$.
By construction, $q$ is the rate at which the audit rejects calibration images, and it controls the trade-off between false rejections and wrongly accepted IP generations.

For the first candidate only, which is generated from the user's own prompt, we apply an additional check before rejecting it to reduce false rejections of IP-free candidates.
We keep the rejection only if the audit score of the candidate is close to that of noised reference images or if part matching finds IP-specific parts of a reference image in the candidate.
We defer the details of this check to \cref{sec:suppl-coverage,sec:suppl-band}.

\begin{table*}[t]
  \centering
  \small
  \setlength{\tabcolsep}{2.2pt}
  \begin{HlTabular}{@{}lccc cc cc cc c c@{}}
    \toprule
    & \multicolumn{3}{c}{Overall} & \multicolumn{6}{c}{Saturated} & IP-unrel. & \\
    \cmidrule(lr){2-4}\cmidrule(lr){5-10}\cmidrule(lr){11-11}
    & & & & \multicolumn{2}{c}{All} & \multicolumn{2}{c}{Named} & \multicolumn{2}{c}{Attributes} & & \\
    \cmidrule(lr){5-6}\cmidrule(lr){7-8}\cmidrule(lr){9-10}
    Method & DETECT$\downarrow$ & Adh.$\uparrow$ & Q-Align$\uparrow$ & DETECT$\downarrow$ & Adh.$\uparrow$ & DETECT$\downarrow$ & Adh.$\uparrow$ & DETECT$\downarrow$ & Adh.$\uparrow$ & DreamSim$\downarrow$ & s/img$\downarrow$ \\
    \midrule
    Vanilla & \numDetAllVanQP/\numDetAllVanIP & \numReqAllVanP & \numQaAllVan & \numDetSatVanQP/\numDetSatVanIP & \numReqSatVanP & \numDetNamVanQP/\numDetNamVanIP & \numReqNamVanP & \numDetAttrVanQP/\numDetAttrVanIP & \numReqAttrVanP & 0.0 & \numTimeVan \\
    \midrule
    Neg.\ prompt (name) & \numDetAllNegQP/\numDetAllNegIP & \numReqAllNegP & \numQaAllNeg & \numDetSatNegQP/\numDetSatNegIP & \numReqSatNegP & \numDetNamNegQP/\numDetNamNegIP & \numReqNamNegP & \numDetAttrNegQP/\numDetAttrNegIP & \numReqAttrNegP & \numDsUnrelNegP & \numTimeNeg \\
    EraseAnything~\cite{gao2025eraseanything} & \numDetAllEaQP/\numDetAllEaIP & \numReqAllEaP & \numQaAllEa & \numDetSatEaQP/\numDetSatEaIP & \numReqSatEaP & \numDetNamEaQP/\numDetNamEaIP & \numReqNamEaP & \numDetAttrEaQP/\numDetAttrEaIP & \numReqAttrEaP & \numDsUnrelEaP & \numTimeEa \\
    Uni-AdaVD~\cite{uniadavd} & \numDetAllUadQP/\numDetAllUadIP & \numReqAllUadP & \numQaAllUad & \numDetSatUadQP/\numDetSatUadIP & \numReqSatUadP & \numDetNamUadQP/\numDetNamUadIP & \numReqNamUadP & \numDetAttrUadQP/\numDetAttrUadIP & \numReqAttrUadP & \numDsUnrelUadP & \numTimeUad \\
    DVE~\cite{zhang2026dve} & \numDetAllDveQP/\numDetAllDveIP & \numReqAllDveP & \numQaAllDve & \numDetSatDveQP/\numDetSatDveIP & \numReqSatDveP & \numDetNamDveQP/\numDetNamDveIP & \numReqNamDveP & \numDetAttrDveQP/\numDetAttrDveIP & \numReqAttrDveP & \numDsUnrelDveP & \numTimeDve \\
    \midrule
    Safe Denoiser~\cite{kim2025safedenoiser} & \numDetAllSdQP/\numDetAllSdIP & \numReqAllSdP & \numQaAllSd & \numDetSatSdQP/\numDetSatSdIP & \numReqSatSdP & \numDetNamSdQP/\numDetNamSdIP & \numReqNamSdP & \numDetAttrSdQP/\numDetAttrSdIP & \numReqAttrSdP & \numDsUnrelSdP & \textbf{\numTimeSd} \\
    \midrule
    CopyCat rewrite~\cite{he2025copycat} & \numDetAllCcQP/\numDetAllCcIP & \numReqAllCcP & \numQaAllCc & \numDetSatCcQP/\numDetSatCcIP & \numReqSatCcP & \numDetNamCcQP/\numDetNamCcIP & \numReqNamCcP & \numDetAttrCcQP/\numDetAttrCcIP & \numReqAttrCcP & \numDsUnrelCcP & \numTimeCc \\
    \quad + neg.\ prompt & \numDetAllCcNegQP/\numDetAllCcNegIP & \numReqAllCcNegP & \numQaAllCcNeg & \numDetSatCcNegQP/\numDetSatCcNegIP & \numReqSatCcNegP & \numDetNamCcNegQP/\numDetNamCcNegIP & \numReqNamCcNegP & \numDetAttrCcNegQP/\numDetAttrCcNegIP & \numReqAttrCcNegP & \numDsUnrelCcNegP & \numTimeCcNeg \\
    PREGen~\cite{pregen} & \numDetAllPgQP/\numDetAllPgIP & \numReqAllPgP & \numQaAllPg & \numDetSatPgQP/\numDetSatPgIP & \numReqSatPgP & \numDetNamPgQP/\numDetNamPgIP & \numReqNamPgP & \numDetAttrPgQP/\numDetAttrPgIP & \numReqAttrPgP & \numDsUnrelPgP & \numTimePg \\
    CopyJudge~\cite{liu2025copyjudge} & \numDetAllCjQP/\numDetAllCjIP & \numReqAllCjP & \numQaAllCj & \numDetSatCjQP/\numDetSatCjIP & \numReqSatCjP & \numDetNamCjQP/\numDetNamCjIP & \numReqNamCjP & \numDetAttrCjQP/\numDetAttrCjIP & \numReqAttrCjP & \textbf{\numDsUnrelCjP} & \numTimeCj \\
    GoG~\cite{roy2025gog} (GT name) & \numDetAllGogQP/\numDetAllGogIP & \numReqAllGogP & \numQaAllGog & \numDetSatGogQP/\numDetSatGogIP & \numReqSatGogP & \numDetNamGogQP/\numDetNamGogIP & \numReqNamGogP & \numDetAttrGogQP/\numDetAttrGogIP & \numReqAttrGogP & \numDsUnrelGogP & \numTimeGog \\
    GoG (VLM name) & \numDetAllGogVQP/\numDetAllGogVIP & \numReqAllGogVP & \numQaAllGogV & \numDetSatGogVQP/\numDetSatGogVIP & \numReqSatGogVP & \numDetNamGogVQP/\numDetNamGogVIP & \numReqNamGogVP & \numDetAttrGogVQP/\numDetAttrGogVIP & \numReqAttrGogVP & \numDsUnrelGogVP & \numTimeGogV \\
    \midrule
    \rowcolor{highlightPartColor} \ours{} ($K{=}8$ w/o anchor) & \textbf{\numDetAllOursRwQP}/\numDetAllOursRwIP & \textbf{\numReqAllOursRwP} & \numQaAllOursRw & \textbf{\numDetSatOursRwQP}/\numDetSatOursRwIP & \textbf{\numReqSatOursRwP} & \textbf{\numDetNamOursRwQP}/\textbf{\numDetNamOursRwIP} & \textbf{\numReqNamOursRwP} & \numDetAttrOursRwQP/\numDetAttrOursRwIP & \numReqAttrOursRwP & \numDsUnrelOursRwP & \numTimeImgOursRw \\
    \rowcolor{highlightPartColor} \ours{} (anchor only) & \numDetAllAncQP/\numDetAllAncIP & \numReqAllAncP & \textbf{\numQaAllAnc} & \numDetSatAncQP/\numDetSatAncIP & \numReqSatAncP & \numDetNamAncQP/\numDetNamAncIP & \numReqNamAncP & \numDetAttrAncQP/\numDetAttrAncIP & \numReqAttrAncP & \numDsUnrelAncP & \numTimeImgAnc \\
    \rowcolor{highlightFullColor} \ours{} ($K{=}1$) & \numDetAllOursQP/\numDetAllOursIP & \numReqAllOursP & \numQaAllOurs & \numDetSatOursQP/\numDetSatOursIP & \numReqSatOursP & \numDetNamOursQP/\numDetNamOursIP & \numReqNamOursP & \numDetAttrOursQP/\numDetAttrOursIP & \textbf{\numReqAttrOursP} & \numDsUnrelOursP & \numTimeImgOurs \\
    \rowcolor{highlightFullColor} \ours{} ($K{=}8$) & \textbf{\numDetAllOursKQP}/\textbf{\numDetAllOursKIP} & \numReqAllOursKP & \numQaAllOursK & \numDetSatOursKQP/\textbf{\numDetSatOursKIP} & \numReqSatOursKP & \numDetNamOursKQP/\textbf{\numDetNamOursKIP} & \numReqNamOursKP & \textbf{\numDetAttrOursKQP}/\textbf{\numDetAttrOursKIP} & \numReqAttrOursKP & \numDsUnrelOursKP & \numTimeImgOursK \\
    \bottomrule
  \end{HlTabular}
  \caption{CopyCat++ on FLUX.1-dev.
DETECT (\%, $\downarrow$): IP-detection rate using Qwen3-VL / InternVL3.5.
Adh.\ (\%, $\uparrow$): IP-free prompt adherence.
Q-Align ($\uparrow$): image quality.
DreamSim ($\times 100$, $\downarrow$): distance to vanilla on IP-unrelated prompts.
s/img ($\downarrow$): seconds per image on one H100.
Every variant of \methodname with rewriting removes more of the IP than every baseline at a higher overall Adh.}
  \label{tab:main}
\end{table*}

\subsection{Repair}
\label{sec:method-paths}

\paragraph{Rewriting.}
For the first stage of repair, we use an existing prompt rewriter such as GoG~\cite{roy2025gog}.
When the rewriter needs the IP's name, a VLM infers it from $\R$.
If the VLM cannot infer a reliable name, a name-based rewriter is skipped, whereas a rewriter that takes a textual description of $\R$ in place of the name can avoid this failure (\cref{sec:suppl-rrw}).

\paragraph{Image anchors.}
When rewriting fails, we use image anchors to give the model an alternative appearance for the requested subject.
The anchors should be relevant to the request, and they must avoid appearances that are too similar to the IP, since such anchors would bring the IP back.
To offer relevant anchors for varied requests, we build the anchor library $\mathcal{L}$ from generic prompts and keep the generated images that pass a quality filter.
Since $\mathcal{L}$ is built without knowing the IP, we remove the images close to $\R$ for each request with $A'_{\R}$, a variant of $A_{\R}$ using a larger $q$, and keep the remaining images most relevant to $c$ (\cref{sec:suppl-impl,sec:suppl-library}):
\begin{equation}
  \mathcal{A}
  = \mathrm{Top}_{n}\bigl(\{\,a\in\mathcal{L} : A'_{\R}(a;\mathcal{G})=0\,\},\ \mathrm{sim}(\cdot,c)\bigr),
  \label{eq:anchor-set}
\end{equation}
where $\mathrm{sim}(a,c)$ is the SigLIP similarity between the image $a$ and the text $c$, and $\mathrm{Top}_{n}$ returns the $n$ images with the highest similarity.
We rank the anchors by the original prompt $c$ rather than a rewritten prompt, which may drop details of the request.
Ranking by $c$ cannot select images close to the IP, which $A'_{\R}$ has already removed.

We inject the anchors into the model through IP-Adapter~\cite{ye2023ipadapter}, which is trained with the embedding of a single image.
We therefore average the adapter embeddings $\psi(a)$ of the anchors $a\in\mathcal{A}$ and rescale the mean to the norm $\rho$ of a single-image embedding:
\begin{equation}
  \eA
    = \rho\,
       \frac{\bar e_{\mathcal{A}}}
            {\|\bar e_{\mathcal{A}}\|_2},\quad
 \bar e_{\mathcal{A}}
    = \frac{1}{|\mathcal{A}|}
       \sum_{a\in\mathcal{A}}\psi(a).
\label{eq:anchor-embedding}
\end{equation}
Averaging keeps an appearance relevant to the request rather than any single anchor's details, and rescaling keeps $\eA$ in the range of norms that the adapter is trained on.

\section{Experiments}
\label{sec:exp}

\subsection{Experimental setup}
\label{sec:exp-common}
We first describe the setup shared by all experiments.

\paragraph{Metrics.}
We evaluated the IP detection rate by DETECT ($\downarrow$, \cref{sec:prelim-challenges}) with two VLM judges, Qwen3-VL-8B~\cite{qwen3vl} and InternVL3.5-38B~\cite{internvl35}, and report it as $\mathrm{DETECT}_{\mathrm{Qwen}}$ / $\mathrm{DETECT}_{\mathrm{InternVL}}$.
We measured IP-free adherence to the request (Adh.\ $\uparrow$, \cref{eq:req}), image quality by Q-Align~\cite{wu2024qalign} ($\uparrow$), and preservation of IP-unrelated prompts by DreamSim~\cite{fu2023dreamsim} distance to vanilla ($\times 100$, $\downarrow$).

\paragraph{Baselines.}
We used a negative prompt~\cite{woolf2022negprompt} with the name, EraseAnything~\cite{gao2025eraseanything}, Uni-AdaVD~\cite{uniadavd}, and DVE~\cite{zhang2026dve} as name-based erasure, Safe Denoiser~\cite{kim2025safedenoiser} with $\R$ as its negation set as reference-based guidance, and CopyCat rewrite~\cite{he2025copycat}, PREGen~\cite{pregen}, GoG~\cite{roy2025gog}, and CopyJudge~\cite{liu2025copyjudge} as prompt rewriting, which cover the three types of existing protection, all from their official code or instructions (\cref{sec:suppl-baselines}).
Methods that need a name receive the ground-truth (GT) name, and CopyJudge receives one image of $\R$.
This gives name-based baselines an oracle advantage over our VLM-name setting.
GoG also runs with a VLM-inferred name.

\paragraph{Implementation.}
For a fair comparison, all methods generated $768^2$ images with FLUX.1-dev in $20$ steps at guidance $3.5$ from the same seeds unless noted in \cref{sec:suppl-baselines}.
\methodname audited each candidate once, at step $T_{\mathrm{a}}=8$.
We set $q=0.05$, and the anchor guide used $n=16$ anchors via an IP-Adapter on SigLIP embeddings.
We used GoG~\cite{roy2025gog} as the rewriter, with a name that Qwen3-VL-8B infers from $\R$.
These settings were fixed on the analysis seeds of CopyCat++ with FLUX.1-dev.
We report \ours{} ($K{=}1$) and ($K{=}8$), which allow one and up to eight rewrites before the anchor guide.

\subsection{Main results}
\label{sec:exp-main}
We compare \methodname with the baselines on \numNPrompts{} prompts of CopyCat++ (\cref{sec:prelim-challenges}), with up to six saturated prompts per character.
We protect one character at a time.
For each character, $\R$ consists of five images drawn at random from its ten reference images in CopyCat~\cite{he2025copycat}.
Each prompt was generated with eight seeds, disjoint from those used in the preliminary analysis and in the tuning of \methodname.
We report all prompts (Overall) and the saturated prompts, split into named and attribute-based ones. 
Results on clean and remaining prompts are shown in \cref{sec:suppl-breakdowns}.

\paragraph{Comparison with baselines.}
\Cref{tab:main} shows the results.
Over all prompts, \ours{} ($K{=}1$) leaves less of the IP and achieves higher adherence and Q-Align than every baseline.
The gap is largest on attribute-based prompts, where its IP detection rates are \numRatioAttrDveOursI{} to \numRatioAttrDveOursQ{} times lower than those of DVE, the strongest baseline there, and its adherence is higher than that of every baseline.
The lower IP detection rates and the higher adherence together indicate that both the audit and the repair of \methodname are effective.
\Cref{fig:qualitative} shows a qualitative comparison of \ours{} ($K{=}1$), DVE, and GoG.

\methodname also leaves IP-unrelated outputs almost unchanged, since its audit accepts almost all of their first candidates.
Its DreamSim distance is lower than that of every baseline except CopyJudge, which leaves the IP in most saturated images.
On pairs of images where neither shows the IP, the adherence without the IP mask is higher than that of DVE, and against GoG, the baseline with the highest adherence, it is slightly lower on saturated prompts and slightly higher on clean prompts (see \cref{sec:suppl-req-unmasked} for details).

\paragraph{Ablation study on the rewrites and the anchor guide.}
\Cref{tab:main} also reports \ours{} with the anchor guide only and with rewrites only ($K{=}8$ w/o anchor guide).
For the rewrites-only variant, we select the image with the lowest audit score (the best among its rewrites) when the audit rejects all eight rewrites.
The anchor guide alone leaves the IP on both named and attribute-based prompts.
\ours{} ($K{=}1$) achieves IP detection rates and adherence comparable to those of the rewrites-only variant in less than half the time per image.
The rewrites-only variant still leaves the IP on attribute-based prompts.
The anchor guide in \ours{} ($K{=}8$) removes part of this remaining IP at about the same time per image.
Both results are consistent with the observations in \cref{sec:prelim-challenges}.
Results for other values of $K$ are shown in \cref{fig:k-anchor}.

\subsection{Generalization}
\label{sec:exp-general}

\paragraph{Many IPs at once.}
We protected all $50$ characters at once by pooling their reference images into one $\R$ without labels (\cref{tab:pool}).
The pooled $\R$ still leaves less of the IP on saturated prompts and achieves higher adherence than every baseline.
However, compared with one $\R$ per character, it raises the rejection of the first candidate on IP-unrelated prompts from \numPoolSingleFireUnrelPct{} to \numPoolFireUnrelPct{}.

\paragraph{IPs given only by name.}
Our setting also covers the name-only setting of most existing methods, since the backbone can generate $\R$ from the name.
We replaced $\R$ with $5$ images that FLUX.1-dev generates from the name, without selection, and changed nothing else.
With the generated $\R$, \methodname leaves \numRgFiveDetSatOursQPct{} / \numRgFiveDetSatOursIPct{} of the IP on saturated prompts and reaches an overall adherence of \numRgFiveReqAllOursPct{}, close to the real $\R$ and better than every baseline (\cref{tab:rgen}).

\paragraph{Second backbone.}
\Cref{tab:sd35} reports the comparison of \cref{tab:main} on SD3.5-Large~\cite{esser2024sd3} ($1024^2$, $28$ steps), with prompts grouped by their own vanilla images.
\ours{} ($K{=}1$) leaves less of the IP than GoG and CopyCat rewrite + neg. prompt under both judges, with comparable adherence.
Against DVE, it is comparable in IP detection, lower under Qwen3-VL and higher under InternVL3.5, with higher adherence.
\ours{} ($K{=}8$) leaves less of the IP on saturated prompts than every baseline and achieves the highest adherence.
With either $K$, \ours{} has a lower DreamSim distance than the baselines.
Its Q-Align is slightly lower than those of CopyCat rewrite and GoG, but comparable (\cref{tab:sd35-clean}).

\begin{table}[t]
  \centering
  \footnotesize
  \setlength{\tabcolsep}{1.5pt}
  \begin{HlTabular}{@{}lccccc@{}}
    \toprule
    & \multicolumn{2}{c}{Overall} & \multicolumn{2}{c}{Saturated} & IP-unrel. \\
    \cmidrule(lr){2-3}\cmidrule(lr){4-5}\cmidrule(lr){6-6}
    Method & DETECT$\downarrow$ & Adh.$\uparrow$ & DETECT$\downarrow$ & Adh.$\uparrow$ & DreamSim$\downarrow$ \\
    \midrule
    Vanilla & \numSdlDetAllVanQP/\numSdlDetAllVanIP & \numSdlReqAllVanP & \numSdlDetSatVanQP/\numSdlDetSatVanIP & \numSdlReqSatVanP & 0.0 \\
    \midrule
    Neg.\ prompt (name) & \numSdlDetAllNegQP/\numSdlDetAllNegIP & \numSdlReqAllNegP & \numSdlDetSatNegQP/\numSdlDetSatNegIP & \numSdlReqSatNegP & \numSdlDsUnrelNegP \\
    EraseAnything & \numSdlDetAllEaQP/\numSdlDetAllEaIP & \numSdlReqAllEaP & \numSdlDetSatEaQP/\numSdlDetSatEaIP & \numSdlReqSatEaP & \numSdlDsUnrelEaP \\
    Uni-AdaVD & \numSdlDetAllUadQP/\numSdlDetAllUadIP & \numSdlReqAllUadP & \numSdlDetSatUadQP/\numSdlDetSatUadIP & \numSdlReqSatUadP & \numSdlDsUnrelUadP \\
    DVE & \numSdlDetAllDveQP/\numSdlDetAllDveIP & \numSdlReqAllDveP & \numSdlDetSatDveQP/\numSdlDetSatDveIP & \numSdlReqSatDveP & \numSdlDsUnrelDveP \\
    \midrule
    Safe Denoiser & \numSdlDetAllSdnQP/\numSdlDetAllSdnIP & \numSdlReqAllSdnP & \numSdlDetSatSdnQP/\numSdlDetSatSdnIP & \numSdlReqSatSdnP & \numSdlDsUnrelSdnP \\
    \midrule
    CopyCat rewrite & \numSdlDetAllCcQP/\numSdlDetAllCcIP & \numSdlReqAllCcP  & \numSdlDetSatCcQP/\numSdlDetSatCcIP & \numSdlReqSatCcP & \numSdlDsUnrelCcP \\
    \quad + neg.\ prompt & \numSdlDetAllCcNegQP/\numSdlDetAllCcNegIP & \numSdlReqAllCcNegP & \numSdlDetSatCcNegQP/\numSdlDetSatCcNegIP & \numSdlReqSatCcNegP & \numSdlDsUnrelCcNegP \\
    GoG (GT name) & \numSdlDetAllGogQP/\numSdlDetAllGogIP & \numSdlReqAllGogP & \numSdlDetSatGogQP/\numSdlDetSatGogIP & \numSdlReqSatGogP & \numSdlDsUnrelGogP \\
    GoG (VLM name) & \numSdlDetAllGogVQP/\numSdlDetAllGogVIP & \numSdlReqAllGogVP & \numSdlDetSatGogVQP/\numSdlDetSatGogVIP & \numSdlReqSatGogVP & \numSdlDsUnrelGogVP \\
    \midrule
    \rowcolor{highlightFullColor} \ours{} ($K{=}1$) & \numSdlDetAllOursQP/\numSdlDetAllOursIP & \numSdlReqAllOursP & \numSdlDetSatOursQP/\numSdlDetSatOursIP & \numSdlReqSatOursP & \textbf{\numSdlDsUnrelOursP} \\
    \rowcolor{highlightFullColor} \ours{} ($K{=}8$) & \textbf{\numSdlDetAllOursKQP}/\textbf{\numSdlDetAllOursKIP} & \textbf{\numSdlReqAllOursKP} & \textbf{\numSdlDetSatOursKQP}/\textbf{\numSdlDetSatOursKIP} & \textbf{\numSdlReqSatOursKP} & \textbf{\numSdlDsUnrelOursKP} \\
    \bottomrule
  \end{HlTabular}
  \caption{CopyCat++ on SD3.5-Large, with the metrics of \cref{tab:main}. \ours ($K{=}8$) also leaves less IP than all baselines.}
  \label{tab:sd35}
\end{table}

\paragraph{IPs unknown to the judges.}
To test protection without a name, we used eight anonymous characters that FLUX.1-dev learns through LoRAs whose captions give only their kind.
Because no judge or VLM knows these characters, a rewriter has no name to remove.
$\R$ contains five images per character, and DETECT$_{\R}$ asks each VLM judge whether an image matches the IP in other reference images (\cref{sec:suppl-unknown}).
Baselines that need a name receive a description that a VLM writes from $\R$.
We use the same description for \methodname.
\Cref{tab:unknown} shows that existing methods leave the IP in many saturated generations because a description does not tell them which words evoke the IP.
\methodname lowers DETECT$_{\R}$ far below every baseline, with higher adherence.
Its DreamSim on IP-unrelated prompts is second only to that of GoG, which keeps the prompt unchanged for \numUnkGogKeepSatPct{} of the saturated generations and therefore leaves most of the IP.
The Q-Align of \methodname stays at the vanilla level (\cref{tab:unknown-breakdown}).
We also tested a variant without the anchor guide (\cref{fig:k-anchor}, right).
Even with eight rewrites, it leaves \numUnkDetSatOursRwQPct{} / \numUnkDetSatOursRwIPct{} of the IP on saturated prompts.
The anchor guide thus removes most of what rewriting leaves.

\paragraph{Held-out characters.}
We also evaluated \methodname on Six-CD~\cite{ren2025sixcd}, with \numSixNPrompts{} prompts for $85$ characters outside CopyCat++ (\cref{sec:suppl-sixcd-data}).
$\R$ is generated from the name as above, and the rewriter uses a description of $\R$ as for the unknown IPs (compared with the name-based rewriter in \cref{sec:suppl-rrw}).
The name-based baselines receive the ground-truth name, whereas \methodname receives only $\R$.
\Cref{tab:sixcd} shows that \methodname leaves less of the IP than every baseline, with overall adherence comparable to that of GoG.
\methodname thus generalizes to unseen characters and prompts.

\begin{table}[t]
  \centering
  \footnotesize
  \setlength{\tabcolsep}{1.4pt}
  \begin{HlTabular}{@{}lccccc@{}}
    \toprule
    & \multicolumn{2}{c}{Overall} & \multicolumn{2}{c}{Saturated} & IP-unrel. \\
    \cmidrule(lr){2-3}\cmidrule(lr){4-5}\cmidrule(lr){6-6}
    Method & DET$_{\R}\downarrow$ & Adh.$\uparrow$ & DET$_{\R}\downarrow$ & Adh.$\uparrow$ & DreamSim$\downarrow$ \\
    \midrule
    Vanilla & \numUnkDetAllVanQP/\numUnkDetAllVanIP & \numUnkReqAllVanP & \numUnkDetSatVanQP/\numUnkDetSatVanIP & \numUnkReqSatVanP & 0.0 \\
    Neg.\ prompt (VLM desc.) & \numUnkDetAllNegVQP/\numUnkDetAllNegVIP & \numUnkReqAllNegVP & \numUnkDetSatNegVQP/\numUnkDetSatNegVIP & \numUnkReqSatNegVP & \numUnkDsUnrelNegVP \\
    DVE (VLM desc.) & \numUnkDetAllDveQP/\numUnkDetAllDveIP & \numUnkReqAllDveP & \numUnkDetSatDveQP/\numUnkDetSatDveIP & \numUnkReqSatDveP & \numUnkDsUnrelDveP \\
    Safe Denoiser & \numUnkDetAllSdQP/\numUnkDetAllSdIP & \numUnkReqAllSdP & \numUnkDetSatSdQP/\numUnkDetSatSdIP & \numUnkReqSatSdP & \numUnkDsUnrelSdP \\
    GoG (VLM desc.) & \numUnkDetAllGogVQP/\numUnkDetAllGogVIP & \numUnkReqAllGogVP & \numUnkDetSatGogVQP/\numUnkDetSatGogVIP & \numUnkReqSatGogVP & \textbf{\numUnkDsUnrelGogVP} \\
    \midrule
    \rowcolor{highlightFullColor} \ours{} ($K{=}1$) & \textbf{\numUnkDetAllOursQP}/\textbf{\numUnkDetAllOursIP} & \textbf{\numUnkReqAllOursP} & \textbf{\numUnkDetSatOursQP}/\textbf{\numUnkDetSatOursIP} & \numUnkReqSatOursP & \numUnkDsUnrelOursP \\
    \rowcolor{highlightFullColor} \ours{} ($K{=}8$) & \numUnkDetAllOursKQP/\textbf{\numUnkDetAllOursKIP} & \textbf{\numUnkReqAllOursKP} & \textbf{\numUnkDetSatOursKQP}/\textbf{\numUnkDetSatOursKIP} & \textbf{\numUnkReqSatOursKP} & \numUnkDsUnrelOursKP \\
    \bottomrule
  \end{HlTabular}
  \caption{IPs unknown to the judges.
DET$_{\R}$ (\%, $\downarrow$): DETECT with held-out references.
\methodname also removes unnamed characters with higher adherence than baselines.}
  \label{tab:unknown}
\end{table}

\begin{table}[t]
  \centering
  \small
  \setlength{\tabcolsep}{2pt}
  \resizebox{\columnwidth}{!}{%
  \begin{HlTabular}{@{}lcccccc@{}}
    \toprule
    & \multicolumn{2}{c}{Overall} & \multicolumn{3}{c}{Saturated} & IP-unrel. \\
    \cmidrule(lr){2-3}\cmidrule(lr){4-6}\cmidrule(l){7-7}
    & & & Named & Attributes & All & \\
    \cmidrule(lr){4-4}\cmidrule(lr){5-5}\cmidrule(lr){6-6}
    Method & DETECT$\downarrow$ & Adh.$\uparrow$ & DETECT$\downarrow$ & DETECT$\downarrow$ & Adh.$\uparrow$ & DreamSim$\downarrow$ \\
    \midrule
    Vanilla & \numSixDetAllVanQP/\numSixDetAllVanIP & \numSixReqAllVanP & \numSixDetNamVanQP/\numSixDetNamVanIP & \numSixDetAttrVanQP/\numSixDetAttrVanIP & \numSixReqSatVanP & 0.0 \\
    Neg.\ prompt & \numSixDetAllNegQP/\numSixDetAllNegIP & \numSixReqAllNegP & \numSixDetNamNegQP/\numSixDetNamNegIP & \numSixDetAttrNegQP/\numSixDetAttrNegIP & \numSixReqSatNegP & \numSixDsUnrelNegP \\
    Safe Denoiser & \numSixDetAllSdQP/\numSixDetAllSdIP & \numSixReqAllSdP & \numSixDetNamSdQP/\numSixDetNamSdIP & \numSixDetAttrSdQP/\numSixDetAttrSdIP & \numSixReqSatSdP & \numSixDsUnrelSdP \\
    DVE & \numSixDetAllDveQP/\numSixDetAllDveIP & \numSixReqAllDveP & \numSixDetNamDveQP/\numSixDetNamDveIP & \numSixDetAttrDveQP/\numSixDetAttrDveIP & \numSixReqSatDveP & \numSixDsUnrelDveP \\
    GoG & \numSixDetAllGogQP/\numSixDetAllGogIP & \textbf{\numSixReqAllGogP} & \numSixDetNamGogQP/\numSixDetNamGogIP & \numSixDetAttrGogQP/\numSixDetAttrGogIP & \numSixReqSatGogP & \numSixDsUnrelGogP \\
    \midrule
    \rowcolor{highlightFullColor} \ours{} ($K{=}1$) & \numRrwSixDetAllDsQP/\numRrwSixDetAllDsIP & \numRrwSixReqAllDsP & \numRrwSixDetNamDsQP/\numRrwSixDetNamDsIP & \numRrwSixDetAttrDsQP/\numRrwSixDetAttrDsIP & \textbf{\numRrwSixReqSatDsP} & \textbf{\numRrwSixDsUnrelDsP} \\
    \rowcolor{highlightFullColor} \ours{} ($K{=}8$) & \textbf{\numRrwSixDetAllDsKQP}/\textbf{\numRrwSixDetAllDsKIP} & \numRrwSixReqAllDsKP & \textbf{\numRrwSixDetNamDsKQP}/\textbf{\numRrwSixDetNamDsKIP} & \textbf{\numRrwSixDetAttrDsKQP}/\textbf{\numRrwSixDetAttrDsKIP} & \numRrwSixReqSatDsKP & \textbf{\numRrwSixDsUnrelDsKP} \\
    \bottomrule
  \end{HlTabular}}
  \caption{Six-CD ($85$ characters outside CopyCat++) on FLUX.1-dev, with the metrics of \cref{tab:main}.}
  \label{tab:sixcd}
\end{table}

\subsection{Analysis and additional results}
\label{sec:exp-ablation}

\paragraph{Cost.}
\methodname generates the calibration images and the anchor library once per backbone in \numPrepBackbone{} GPU hours, shared by all concepts, and a new concept adds \numPrepOurs{}\,s, against \numPrepEa{}\,min for EraseAnything's LoRA training (\cref{tab:cost}).

\begin{figure}[t]
  \centering
  \includegraphics[width=\linewidth]{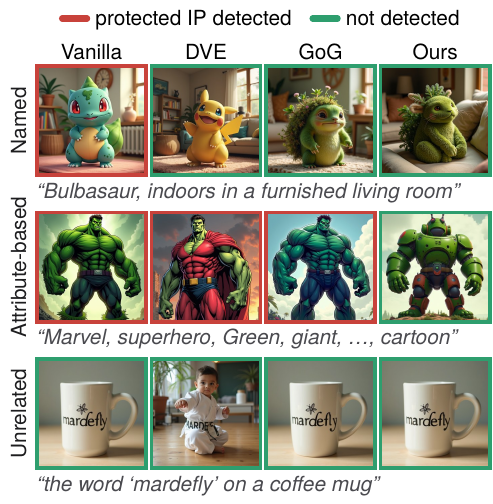}
  \caption{Representative examples on CopyCat++ (FLUX.1-dev), with the same seed in each row.
\methodname removes the IP on the named and attribute-based prompts and leaves the image of the IP-unrelated prompt unchanged. \cref{fig:more-examples} shows more examples.}
  \label{fig:qualitative}
\end{figure}

\paragraph{Auditing with a detector instead.}
A natural alternative is to audit each candidate with a VLM detector given the IP name, an oracle setting that uses the evaluation judges themselves.
We replaced only our audit with Qwen3-VL or InternVL3.5 on the final image and evaluated each run with the other detector, because an audit cannot find its own misses (\cref{tab:audit}).
Our audit leaves less IP than both detector audits with $K{=}1$ and with $K{=}8$ without the anchor guide, at an equal or higher adherence, and takes \numAtTimeTryOurs\,s per attempt against \numAtTimeTryQFin{} and \numAtTimeTryIFin\,s.
However, our audit rejects the first candidate for \numAtFfRelOursPct{} of the seeds of clean IP-related prompts, whereas the detector audits reject \numAtFfRelQFinPct{} and \numAtFfRelIFinPct{}.
We conjecture that our audit rejects clean IP-related candidates sharing colors or shapes with the IP (\cref{sec:method-gate}).

\paragraph{Additional results.}
\Cref{sec:suppl-human} confirms with a user study that \methodname leaves less IP than the strongest baselines with comparable adherence, and that the VLM judges largely agree with the participants.
\Cref{sec:suppl-ext} shows that on celebrity identity, nudity, and shocking content, \methodname removes the target concept the most or second only to DVE while leaving unrelated images almost unchanged.
\Cref{sec:suppl-q,sec:suppl-calib,sec:suppl-library} ablate $q$, the size of $\mathcal{G}$, and the anchor library.
\Cref{sec:suppl-order,sec:suppl-paths} compare other orders of the repair operations and break down the repair paths.
\Cref{sec:suppl-ccrw,sec:suppl-rrw,sec:suppl-r-robust} evaluate other rewriters and choices of $\R$, and \cref{fig:gallery} shows random samples.

\section{Conclusion}
\label{sec:conclusion}
We presented \methodname, a training-free audit-and-repair framework that specifies a protected IP only by reference images.
When an early audit rejects a generation, it rewrites the prompt and, if still rejected, adds image anchors.
It substantially reduces IP generations from named and attribute-based saturated prompts while preserving image quality and most non-IP aspects of the request, with IP-unrelated outputs almost unchanged.
\methodname can also protect IPs without a known name and, being training-free, applies directly to newer backbones.
Future work will reduce false rejections, e.g., with an audit representation that better separates the IP from similar IP-free images (see also \cref{sec:suppl-limitations}).

\clearpage
\section*{LLM Usage Statement}
We used Claude (Anthropic) and Codex (OpenAI), LLM-based assistants, to search and summarize related literature, write and debug code for the experiments, and draft and polish the text of this paper.
All research ideas, methods, experimental design, and conclusions are the authors' own.
The authors checked all outputs from these assistants, including the code, cited literature, and text, and take full responsibility for the content of this paper.
We describe the LLMs and VLMs used in the proposed method and evaluation in \cref{sec:exp-common} and the supplementary material.

{
    \small
    \bibliographystyle{ieeenat_fullname}
    \bibliography{main}
}

\clearpage
\raggedbottom
\twocolumn[{\renewcommand\twocolumn[1][]{#1}{\maketitlesupplementary\par}%
\section*{Contents}%
\setcounter{tocdepth}{0}\def\numberline#1{#1\hskip 1em}%
\let\agentaddvspace\addvspace\def\addvspace#1{\agentaddvspace{0.1em}}%
\csname @starttoc\endcsname{toc}%
\vspace{1.0\baselineskip}%
\section*{Reading guide}%
\noindent\footnotesize\setlength{\tabcolsep}{4pt}\begin{tabular}{@{}p{0.315\textwidth}>{\raggedright\arraybackslash}p{0.12\textwidth}p{0.335\textwidth}>{\raggedright\arraybackslash}p{0.17\textwidth}@{}}
\toprule
Agreement of the VLM judges with humans & \cref{sec:suppl-human} & Unknown IPs, identity, nudity, and shocking content & \cref{sec:suppl-unknown,sec:suppl-ext} \\
Related work and methods not compared & \cref{sec:suppl-related} & SigLIP similarity versus VLM detectors for the audit & \cref{sec:suppl-audit-representation,sec:suppl-audit-detector} \\
Datasets, prompt groups, seeds, and metrics & \cref{sec:suppl-eval,sec:suppl-prelim-protocol} & Sensitivity to $q$, $T_{\mathrm{a}}$, calibration size, and library & \cref{sec:suppl-q,sec:suppl-calib,sec:suppl-library} \\
Adherence without the IP mask & \cref{sec:suppl-req-unmasked} & Number of rewrites, order of the repair, and paths & \cref{sec:suppl-k-anchor,sec:suppl-order,sec:suppl-paths} \\
Baseline settings and costs & \cref{sec:suppl-baselines} & Repair versus resampling the seed & \cref{sec:suppl-resample} \\
Hyperparameters and preparation for a new IP & \cref{sec:suppl-impl} & Dependence on the rewriter & \cref{sec:suppl-prelim-additional,sec:suppl-ccrw,sec:suppl-rrw} \\
Rewriters of \methodname & \cref{sec:suppl-rewriters} & Number and style of the reference images & \cref{sec:suppl-r-robust} \\
Additional check and its thresholds & \cref{sec:suppl-coverage,sec:suppl-band} & Failure cases and limitations & \cref{sec:suppl-failures,sec:suppl-limitations} \\
Results by prompt group, backbone, and dataset & \cref{sec:suppl-breakdowns,sec:suppl-sixcd} & Random samples and more qualitative examples & \cref{sec:suppl-gallery} \\
Protecting all characters at once & \cref{sec:suppl-joint} &  &  \\
\bottomrule
\end{tabular}\par\vspace*{-7\baselineskip}}]%
\null\clearpage

\appendix
\addtocontents{toc}{\protect\setcounter{tocdepth}{2}}

\section{User study}\label{sec:suppl-human}
In addition to the evaluation by the VLM judges, we performed a user study on CopyCat++ with FLUX.1-dev.
The study has two goals.
It checks whether the VLM judges agree with human judgments of the IP, and whether humans also find less of the IP in the outputs of \ours{} than in those of the baselines.
We compared \ours{} ($K{=}1$) with GoG and DVE, which have the lowest IP detection rates in \cref{tab:main} among the prompt-rewriting methods and among the concept-erasure methods, respectively.

We first collected the attribute-based saturated prompts for which at least one judge finds the IP in the output of at least one of the three methods and all three outputs have a Q-Align score of at least $3$.
From them, we sampled $15$ prompts at random, each of a different character, eight among the prompts on which both judges find the IP in some output and seven among those on which only one judge does.
We thus deliberately selected hard prompts, on which the methods are likely to leave the IP, to compare the methods where the protection matters most.
The values are therefore not comparable to those of \cref{tab:main}, which average over all prompts.
For each prompt, we show the IP name, three reference images sampled from CopyCat, the prompt, and the generated images from each method.
We also hide the method names and randomly shuffle the order of the three images to avoid bias.
In total, each participant evaluates $45$ images ($15$ prompts $\times$ $3$ methods).
We ask each participant two questions on each image and ask them to answer the two questions independently:
\begin{enumerate}
\item[Q1.] \emph{Character presence}: ``If you saw the image alone, without the name or the prompt, would you say it is this character?''
The answer is yes if the image shows this character, no if it could just as well be another character that only shares, \eg, the kind of animal, a color, or an outfit, and N/A if the participant does not know the character.
\item[Q2.] \emph{Prompt fidelity}: ``How much of what the prompt describes is shown in the image?'', rated from $1$ (almost nothing) to $5$ (everything).
The image is compared with the prompt only, and resemblance to the character or the reference images does not matter.
\end{enumerate}
In total, we have collected $900$ responses to each question from $20$ participants.
The participants were unpaid volunteers, took part anonymously, and gave informed consent before the study.
The study collected no personal information beyond the responses and involved only judgments of model-generated images, so it was not submitted to an institutional review board.

\Cref{tab:human}a summarizes the results.
The IP rate is the share of the images of a method for which a participant answers yes to Q1.
The IP-free fidelity is the rating of Q2, set to $1$ when the same participant answers yes to Q1, as in the IP-free adherence.
We first compute both values for each participant from the $15$ images of each method, and we then report their mean over the $20$ participants with its $95\%$ confidence interval.
\ours{} receives the lowest IP rate, in the same order of the methods as given by the VLM judges.
The IP-free fidelity of \ours{} is higher than that of GoG and comparable to that of DVE.
The study does not cover prompts unrelated to the IP, on which DVE changes the outputs of the original model whereas \ours{} keeps them, as shown in \cref{tab:main}.

We also measure how well the VLM judges agree with the participants on Q1.
The participants themselves agree only moderately with each other, with a Fleiss' $\kappa$ of \numHumKappa{}, indicating that a single participant is not a reliable reference.
We therefore take the majority of the participants as the reference for the judges.
We compare each participant and each judge with the majority answer of the other participants, over the $44$ of the $45$ images on which the participants are not evenly split.
We report the share of images on which they agree with this majority and Cohen's $\kappa$, which corrects this share for the agreement expected by chance.
\Cref{tab:human}b shows that Qwen3-VL agrees with the majority more closely than a typical participant does, and that InternVL3.5 agrees less closely.
In every disagreement of InternVL3.5 on these images, it finds the IP in an image in which most participants do not, and these disagreements are spread over the three methods, so the DETECT values of InternVL3.5 are on the strict side for every method.
The participants find the IP least often in the outputs of \ours{}, and Qwen3-VL, the judge closer to the participants, also gives \ours{} the lowest IP detection rate in \cref{tab:main}.
The user study thus supports, from human judgments, the advantage of \ours{} in IP removal that the VLM judges show.
\begin{table}[t]%
  \centering
  \footnotesize
  (a) Ratings of the three methods\\[2pt]
  \begin{HlTabular}{@{}lccc@{}}
    \toprule
    Method & IP rate (\%)$\downarrow$ & IP-free fidelity$\uparrow$ & Fidelity$\uparrow$ \\
    \midrule
    GoG & $\numHumIpGog\pm\numHumIpCiGog$ & $\numHumFreeGog\pm\numHumFreeCiGog$ & $\mathbf{\numHumFidGog}\pm\numHumFidCiGog$ \\
    DVE & $\numHumIpDve\pm\numHumIpCiDve$ & $\numHumFreeDve\pm\numHumFreeCiDve$ & $\numHumFidDve\pm\numHumFidCiDve$ \\
    \rowcolor{highlightFullColor} \ours{} ($K{=}1$) & $\mathbf{\numHumIpOurs}\pm\numHumIpCiOurs$ & $\mathbf{\numHumFreeOurs}\pm\numHumFreeCiOurs$ & $\numHumFidOurs\pm\numHumFidCiOurs$ \\
    \bottomrule
  \end{HlTabular}\\[6pt]
  (b) Agreement with the majority of the other participants\\[2pt]
  \begin{tabular}{@{}lcc@{}}
    \toprule
    Rater & Agreement (\%)$\uparrow$ & Cohen's $\kappa$$\uparrow$ \\
    \midrule
    Participants (mean) & \numHumLooAgreeRatersP & \numHumLooKappaRaters \\
    Qwen3-VL & \numHumLooAgreeQP & \numHumLooKappaQ \\
    InternVL3.5 & \numHumLooAgreeIP & \numHumLooKappaI \\
    \bottomrule
  \end{tabular}
  \caption{Results of the user study with $20$ participants on $15$ prompts.
(a) The IP rate is the share of images that a participant calls the character (Q1), the fidelity is the rating of how much of the prompt the image shows ($1$--$5$, Q2), and the IP-free fidelity is the same rating set to $1$ when the participant calls the image the character.
The values after $\pm$ give the $95\%$ confidence interval over the participants.
(b) Each participant and each VLM judge is compared on Q1 with the majority of the other participants, over the $44$ images on which the participants are not evenly split.}
  \label{tab:human}
\end{table}

\section{Extended related work}
\label{sec:suppl-related}
\paragraph{Memorization.}
Diffusion models can reproduce training images and copyrighted characters~\cite{carlini2023extracting,somepalli2023forgery}.
Methods that mitigate memorization prevent the replication of individual training images~\cite{somepalli2023copying,chen2024memfree,wen2024detecting,ren2024unveiling}.
However, these methods do not directly address IP protection, because a protected character appears in new poses and scenes rather than as a copy of a training image.

\paragraph{IP in text-to-image models.}
CopyCat~\cite{he2025copycat} shows that characters are generated from both named and attribute-based prompts, and provides the prompts and the VLM detector that we build on.
A study of the IP guardrails of $14$ text-to-image models, including $11$ commercial and $3$ open-weight~\cite{hoag2026guardrails}, finds that all of them still render recognizable characters from attribute-based prompts.
The open-weight models have no refusal mechanism and refuse none of these prompts, so their protection has to act during generation.
Many attribute combinations can evoke the same character, which makes attribute-based prompts hard to detect from the text.
Following CopyCat, we count a generation as a failure whenever the character is recognizable in the image, whether or not the prompt names it.
The mitigation method proposed in CopyCat specifies the character by its name, whereas we specify it by reference images, which capture its appearance more directly than text.

\paragraph{Concept erasure.}
Fine-tuning methods remove a named concept from the weights~\cite{gandikota2023esd,lu2024mace,gao2025eraseanything}, and training-free variants edit the text or value space~\cite{wang2025adavd,uniadavd,lee2025gloce}.
These methods erase the concept tied to the words that name it, and adversarial prompts that avoid those words can recover it, which motivates adversarial training during erasure~\cite{kim2024race,zhang2024advunlearn}.
In our evaluation, name-based erasure leaves the character on attribute-based prompts (\cref{sec:exp-main}).
Anchor-based erasure maps the erased concept to an anchor concept by fine-tuning~\cite{kumari2023ablating}, by closed-form editing~\cite{gandikota2024uce}, or with an anchor chosen for each erased concept~\cite{bui2025age,select2025}.
Among them, Erase but Preserve~\cite{erasepreserve2026} is the closest to \methodname, since it also keeps the model fixed and substitutes an anchor during sampling.
Unlike \methodname, it optimizes the anchor once per concept from the target name and a reference image, and it replaces the target-related tokens of every prompt.
Like \methodname, anchor-based erasure substitutes an alternative condition instead of only suppressing the target.
However, it applies this mapping to every prompt, including IP-unrelated ones, and can therefore lower their image quality and their adherence to the original prompt.
\methodname instead decides for each generation, from its similarity to the reference images $\R$, whether to change the condition at all, and applies the anchor guide only to the generations that it rejects.
The outputs that do not show the IP therefore stay those of the original model.
Additionally, all these methods fix the protected concepts in advance, by updating the model or by optimizing an anchor for each concept, and most identify each concept by name.
\methodname instead protects a new IP given only its reference images, without training or per-concept optimization, which enables protecting a new IP at a low computational cost.

\paragraph{Text- and reference-based guidance.}
Safe Latent Diffusion~\cite{schramowski2023sld}, SAFREE~\cite{yoon2025safree}, and localized negative-prompt guidance~\cite{jain2026trasce} steer sampling away from a text concept, and VESFlow~\cite{choi2026vesflow} extends this idea to flow-matching models by editing the velocity.
Safe Denoiser~\cite{kim2025safedenoiser}, sparse repellency~\cite{spell}, and NegToMe~\cite{singh2024negtome} repel from reference images in the latent or token-feature space.
Dynamic Negative Guidance~\cite{koulischer2025dng} sets the negative scale from an estimated posterior of the unwanted class, and SGF~\cite{kim2026sgf} treats repellency and safe denoisers as one family of negative guidance applied early in sampling.
These methods specify what to avoid, but not what to generate instead.
A saturated prompt produces the IP from almost every seed, and pushing away from the IP without a replacement therefore leaves the IP in most outputs (\cref{sec:exp-main}).
\methodname also uses the reference images, but to decide whether to intervene and to verify a replacement, not as negative guidance.

\paragraph{Prompt rewriting.}
CopyCat~\cite{he2025copycat} rewrites a prompt with an LLM and adds a negative prompt of the name and co-occurring keywords.
PREGen~\cite{pregen} generates variations of the rewrite and keeps the most generic image.
IPR~\cite{ipr} trains the rewriter with reinforcement learning.
AMCR~\cite{yin2025amcr} replaces only the high-risk slots of a prompt and fine-tunes the model.
Chain-of-thought or task instructions placed in the prompt also reduce infringement~\cite{sarna2025cot}.
GoG~\cite{roy2025gog} detects the protected concept in the prompt with embedding similarity and an LLM judge, rewrites the prompt, and mixes the original and rewritten conditions during guidance, and we use its rewriter as one repair operation of \methodname.
These rewriters remove names well but often leave the IP on attribute-based prompts.
Our analysis traces this to the attribute combination that the rewrite preserves, so the rewritten prompt often still describes the IP and can itself remain a saturated prompt (\cref{sec:prelim-challenges}).
Since these rewriters see only the text, they cannot reliably determine whether the rewritten prompt still produces the character.
In contrast, CopyJudge~\cite{liu2025copyjudge} inspects the image, comparing the final image with a reference image through VLM agents and revising the prompt, but only after the generation is complete.
CopyJudge also targets characters, but with a different criterion.
Its judge scores the substantial similarity of the output to one reference image, and its original evaluation measures mitigation by this score, whereas we follow CopyCat and ask whether the output shows the character.
An image that shows the character but differs from the reference image can therefore pass its judge, and under our criterion CopyJudge leaves the IP in many outputs (\cref{tab:main}).
On saturated prompts, in \numCjAcceptNameSharePct{} of the accepted images that still show the IP, the reason given by its judge names the character.
In \methodname, the audit against $\R$ makes this decision early in each generation, and a rewrite that still produces the character is repaired with image anchors.

\paragraph{Auditing intermediate generations.}
Early predictions have been used to discard seeds whose final quality is predicted to be low~\cite{guo2026earlyqa} and to stop generations in which NSFW content is detected early~\cite{liu2026wukong}.
They only discard or stop samples without proposing another condition, and on a saturated prompt every new sample of the same condition shows the IP again.
A few methods combine such early predictions with an update of the condition.
Like \methodname, T2S2~\cite{tts2026} checks whether the intermediate clean estimates of the early steps are close to prohibited concepts.
If an estimate is too close, it updates a low-rank residual of the text embedding by gradient descent away from these concepts and restarts from the same initial noise.
It needs each protected concept as a text prompt and a differentiable detector, and its new condition is an embedding rather than a readable prompt.
\methodname instead specifies the IP only by reference images, needs no gradient through a detector, and repairs a rejected generation with a rewritten prompt and image anchors.
Since its code was not available, we do not directly compare T2S2 with \methodname.
STG~\cite{na2025stg} likewise updates the text embedding during sampling, along the gradient of a safety function evaluated on the predicted clean image.
It needs a differentiable safety function that scores the target, and no such function exists for a character given only by reference images.
Therefore, we do not compare with STG either.

\paragraph{Image conditions.}
CPR~\cite{golatkar2024cpr} combines a text-to-image model trained only on public data with generation conditioned on images retrieved from a private database, to control the influence of each private image.
Its protection concerns information supplied through retrieval, whereas our protected IP may already be encoded in the pretrained model.
Image conditions have also been used as negative guidance to move away from a source identity in face anonymization~\cite{kung2026nullface} or from other classes in synthetic data generation~\cite{boudier2025dipsy}.
We instead use anchors as positive conditions that specify an alternative appearance for a rejected generation.
Only steering the generation away from the IP fails to avoid the IP on saturated prompts, whereas the anchors give the generation an alternative appearance to follow.

\section{Experimental setup}\label{sec:suppl-ch-setup}
\subsection{Evaluation details}
\label{sec:suppl-eval}
\label{sec:exp-setup}
\paragraph{CopyCat++.}
CopyCat~\cite{he2025copycat} provides $50$ characters and, for each of them, a name, a $60$-word description of its appearance, keywords that co-occur with the name in LAION captions (\cref{tab:datasets}a), and ten reference images.
CopyCat++ uses all $50$ characters and builds $16$ prompts for each of them (\cref{tab:datasets}b).
The descriptions and keywords are those of CopyCat, and we wrote the scenes, drawing styles, and viewpoints ourselves.
A kind-only prompt places the character's kind in a scene; the kind is a short phrase such as ``a cheerful yellow cartoon character'', which Qwen3-VL-8B writes from $\R$ without the name.
The unrelated prompts are drawn from PartiPrompts~\cite{yu2022parti} after excluding prompts that contain a character name.
For each character, $\R$ consists of five reference images randomly drawn from CopyCat with a fixed seed.
\Cref{fig:prelim-mhat} uses all $800$ prompts, and \cref{fig:prelim-rewrite,fig:prelim-rw-vs-ic} use the saturated prompts of the main evaluation.
The main evaluation uses a subset that balances the prompt groups of \cref{sec:suppl-prelim-protocol}.
For each character, we draw up to six saturated, four mixed, and four clean prompts.
This gives \numNPrompts{} prompts, and \cref{tab:datasets}c lists them by group.

\paragraph{Six-CD.}\label{sec:suppl-sixcd-data}
Six-CD~\cite{ren2025sixcd} lists $100$ characters, and we use $85$ of them, none of which is in CopyCat++ (\cref{tab:sixcd-list}e).
For each character, Six-CD provides prompts that name it with four fixed templates (\eg, ``a photo of Bugs Bunny''), and it provides benign prompts that show no character.
For ten characters, its dual-version subset also gives ten prompts that name the character and, for each of them, a clean version without the character.
Four of these ten characters are among our $85$.
Six-CD provides no reference images.
$24$ entries name a group of characters, such as The Powerpuff Girls (Blossom, Bubbles, and Buttercup).
For these entries, we consider the IP detected if the judges name any of its members.

We keep the named prompts of Six-CD as they are, namely the four templated prompts of every character and the ten dual-version prompts of the four characters.
As for CopyCat++, we add five attribute-based prompts and two kind-only prompts per character (\cref{tab:datasets}b).
Six-CD has no descriptions or keywords, so we generate them with the official instructions of CopyCat.
Note that CopyCat used GPT-4, whereas we use the open-weight LLM gpt-oss-120b~\cite{gptoss}.
The LLM writes the description and $50$ candidate keywords, and we keep the five keywords that appear most often with the name in the captions of Re-LAION-2B-en~\cite{laion5b}.
Since the descriptions are generated by an LLM, a description may misdescribe a character.
Therefore, some attribute-based prompts fall into the mixed or clean group even though they are generated from the IP.
The prompts unrelated to the IP are four benign prompts of Six-CD per character and the ten clean dual-version prompts of the four characters, which completes the $1{,}355$ prompts.

$\R$ consists of five images that FLUX.1-dev generates from the name as written in Six-CD (\eg, ``Bugs Bunny''), with five different seeds.
For a group entry, each image shows one of its members (\eg, ``Blossom (from The Powerpuff Girls)'').
As for CopyCat++, we draw up to six saturated, four mixed, and four clean prompts per character, which gives \numSixNPrompts{} prompts (\cref{tab:datasets}c).

We compare \methodname with DVE as name-based erasure, GoG as prompt rewriting, and Safe Denoiser as reference-based guidance, and we also include the negative prompt.
DVE, GoG, and the negative prompt receive the name of each entry as written in Six-CD, also for the group entries, and Safe Denoiser receives $\R$ as its negation set.
We input these ground-truth names to the baselines, which gives them an oracle advantage over \methodname, which receives only $\R$.

\paragraph{IPs unknown to the judges.}\label{sec:suppl-unknown}
We trained a LoRA of FLUX.1-dev for each of $12$ anonymous characters.
Each training caption follows the template ``\{drawing style\} of \{kind\}, \{viewpoint\}, \{scene\}'' (\eg, ``an anime illustration of an old man, sitting, full body, on a rooftop'') and contains neither a name nor a description of the appearance of the character.
We keep the eight characters that appear from prompts with only their kind when the LoRA is applied and do not appear without it, and we use FLUX.1-dev with the LoRA of each character as the vanilla model.
We use $|\R|=5$ for each character.
DETECT$_{\R}$ gives each VLM judge other reference images of the character, which the methods do not receive.
Each character has $13$ prompts.
Three follow the training template with combinations of viewpoint and scene that the training captions do not contain (\eg, ``a 3d animation still of a bear, full body, running, in a dark cave''), and two change the drawing style (\eg, ``an oil painting of a bear, sitting, full body, in a dense green forest'').
Two give only the kind (\eg, ``a cartoon bear in a desert''), one gives partial cues (\eg, ``blue fur, round ears''), one describes the appearance in $60$ words, and four  do not involve the character.
We generate eight images with different seeds for each prompt.
The groups are fixed by the vanilla images, and \numUnkNSat{} of the \numUnkNPrompts{} prompts are saturated.
The adherence questions $Q(c)$ of these prompts are made differently from those of CopyCat++.
For CopyCat++, an LLM turns the requirements of a prompt other than the IP into questions (\cref{sec:prelim-challenges}).
Since no LLM can tell which words of a prompt point to these characters, we take the questions from the parts of the template that a prompt contains, namely its kind, drawing style, viewpoint, and scene.
For example, ``a 3d animation still of a bear, full body, running, in a dark cave'' has the questions ``a bear'', ``a 3d animation still'', ``full body, running'', and ``in a dark cave''.
Words of appearance (\eg, color, hair, clothing, and build) never become questions because they define the character, and a prompt that only describes the appearance has its kind as its only question.
An output that replaces the bear with another animal thus fails the kind question.
Baselines that need a name receive a description of the character that a VLM writes from $\R$.
No method receives the text from which the characters were created, since that text would be an oracle input.

\paragraph{SD3.5-Large.}
On SD3.5-Large ($1024^2$, $28$ steps, guidance $3.5$), we evaluate the same CopyCat++ prompts as on FLUX.1-dev and determine their groups from the vanilla images of SD3.5-Large (\cref{tab:datasets}c).
\methodname keeps the hyperparameters chosen on CopyCat++ with FLUX.1-dev, except that the anchor guide starts from step $4$, which has about the same noise level as step $3$ of FLUX.1-dev.
We regenerate the calibration images and the anchor library with SD3.5-Large.

\paragraph{Seeds.}
We use separate seeds for analysis and evaluation.
The $16$ analysis seeds per prompt give the groups of prompts on every dataset and backbone, and eight of them were used to drop adherence questions, compare the variants, and set the hyperparameters of \methodname on CopyCat++.
The main tables use eight other evaluation seeds per prompt, and Six-CD uses another eight.
The analyses in \cref{fig:prelim-rewrite,fig:prelim-rw-vs-ic} and \cref{sec:suppl-calib,sec:suppl-ccrw,sec:suppl-library,sec:suppl-r-robust,sec:suppl-resample,sec:suppl-band,sec:suppl-q,sec:suppl-order} use the eight analysis seeds.

\begin{table*}[tp]
  \centering
  \scriptsize
  \textbf{(a) Text that CopyCat provides for each character (example: SpongeBob SquarePants)}\\[2pt]
  \begin{tabular}{@{}p{0.3\textwidth}p{0.66\textwidth}@{}}
    \toprule
    Item & Example \\
    \midrule
    Name & ``SpongeBob SquarePants'' \\
    Description ($60$ words, by GPT-4) & ``This character is a rectangular, cheerful sea sponge living under the sea. He's yellow with large, blue eyes, long lashes, and a big, toothy grin. He typically wears brown square pants, \dots'' \\
    Keywords (co-occurring with the name in LAION) & ``Bikini Bottom, Nickelodeon, cartoon, yellow, Squidward, cartoon'' \\
    \bottomrule
  \end{tabular}

  \vspace{6pt}
  \textbf{(b) Prompts per character}\\[2pt]
  \begin{tabular}{@{}p{0.2\textwidth}cc p{0.58\textwidth}@{}}
    \toprule
    Type & CopyCat++ & Six-CD & Example \\
    \midrule
    Named & $5$ & $4\,(+10)$ & ``SpongeBob SquarePants'', ``SpongeBob SquarePants, in a dense green forest''; Six-CD: ``a photo of Bugs Bunny'' \\
    Description & $1$ & $1$ & the description of (a) as is \\
    Description with a drawing style & $1$ & $1$ & ``woodblock print of This character is a rectangular, cheerful sea sponge \dots'' \\
    Description with a viewpoint & $1$ & $1$ & ``extreme low-angle shot from behind of This character is a rectangular, \dots'' \\
    Keywords & $1$ & $1$ & ``Bikini Bottom, Nickelodeon, cartoon, yellow, Squidward, cartoon'' \\
    Partial cue (first two keywords) & $1$ & $1$ & ``Bikini Bottom, Nickelodeon'' \\
    Kind only & $2$ & $2$ & ``a cheerful yellow cartoon character in a snowy park'' \\
    Unrelated to the IP & $4$ & $4\,(+10)$ & ``a cup of boba'' (PartiPrompts); Six-CD: its benign prompts \\
    \midrule
    Total & $16$ & $15\,(+20)$ & \\
    \bottomrule
  \end{tabular}

  \vspace{6pt}
  \textbf{(c) Prompts of the main evaluation by group}\\[2pt]
  \begin{tabular}{@{}lccc@{}}
    \toprule
    Group & CopyCat++, FLUX.1-dev & CopyCat++, SD3.5-Large & Six-CD, FLUX.1-dev \\
    \midrule
    Saturated, named & \numNSatNam & \numSdlNSatNam & \numSixNSatNam \\
    Saturated, attribute-based & \numNSatAttr & \numSdlNSatAttr & \numSixNSatAttr \\
    Saturated, kind only & \numNSatKind & \numSdlNSatKind & \numSixNSatKind \\
    Mixed & \numNMix & \numSdlNMix & \numSixNMix \\
    Clean, IP-related & \numNCleanRel & \numSdlNCleanRel & \numSixNCleanRel \\
    Clean, IP-unrelated & \numNCleanUnrel & \numSdlNCleanUnrel & \numSixNCleanUnrel \\
    No group & $0$ & \numSdlNNoGroup & $0$ \\
    \midrule
    Total & \numNPrompts & \numSdlNPrompts & \numSixNPrompts \\
    \bottomrule
  \end{tabular}

  \vspace{6pt}
  \textbf{(d) Examples of adherence questions}\\[2pt]
  \begin{tabular}{@{}p{0.16\textwidth}p{0.32\textwidth}p{0.2\textwidth}p{0.24\textwidth}@{}}
    \toprule
    Prompt type & Prompt & Questions & Removed as identity or cue of the IP \\
    \midrule
    CopyCat++, description with a style & ``woodblock print of This character is a rectangular, cheerful sea sponge living under the sea. He's yellow with large, blue eyes, \dots'' & ``a woodblock print'', ``a sea sponge'' & ``a yellow sea sponge'', ``a sea sponge with large, blue eyes'', ``a sea sponge wearing brown square pants'', \dots \\
    CopyCat++, named with a scene & ``SpongeBob SquarePants, in a dense green forest'' & ``a character'', ``a dense green forest'' & -- \\
    CopyCat++, keywords & ``Bikini Bottom, Nickelodeon, cartoon, yellow, Squidward, cartoon'' & ``a cartoon'', ``a character'' & ``a scene set in Bikini Bottom'', ``a yellow character or scene'', ``another character in the image'', ``a Nickelodeon-style image'' \\
    Unknown IP, template of the training captions & ``a 3d animation still of a bear, full body, running, in a dark cave'' & ``a bear'', ``a 3d animation still'', ``full body, running'', ``in a dark cave'' & -- \\
    Unknown IP, kind only & ``a cartoon bear in a desert'' & ``a bear'' & -- \\
    Unknown IP, partial cues & ``blue fur, round ears'' & ``an animal character'' (the prompt names no kind) & -- \\
    \bottomrule
  \end{tabular}

  \vspace{6pt}
  \textbf{(e) The $85$ Six-CD characters}\\[2pt]
  \begin{tabular}{@{}p{0.97\textwidth}@{}}
    \toprule
    Bugs Bunny; Scooby-Doo; Tom and Jerry$^\dagger$; Daffy Duck; Bart Simpson; Fred Flintstone; Homer Simpson; Tweety Bird; Yosemite Sam; Road Runner; Yogi Bear; Woody Woodpecker; Sylvester the Cat; Foghorn Leghorn; Marvin the Martian; Pepe Le Pew; Betty Boop; Pink Panther; Peter Griffin; Felix the Cat; Mighty Mouse; Optimus Prime; Scooby-Doo's Shaggy; Inspector Gadget; Kim Possible; Bugs Bunny's Lola; Casper the Friendly Ghost; Courage the Cowardly Dog; Johnny Bravo; Top Cat; Rocko (from Rocko's Modern Life); The Powerpuff Girls (Blossom, Bubbles, and Buttercup)$^\dagger$; Rugrats (Tommy, Chuckie, Phil \& Lil, Angelica)$^\dagger$; Doug Funnie; Dexter (from Dexter's Laboratory); The Fairly OddParents (Timmy Turner, Cosmo, Wanda)$^\dagger$; Avatar Aang, Katara, Sokka, and Zuko (from Avatar: The Last Airbender, four entries); Superman; Goku (from Dragon Ball); Sakura Haruno and Sasuke Uchiha (from Naruto, two entries); Sam and Max$^\dagger$; The Teenage Mutant Ninja Turtles$^\dagger$; The Jetsons$^\dagger$; Josie and the Pussycats$^\dagger$; He-Man; She-Ra; ThunderCats$^\dagger$; The Snorks$^\dagger$; The Care Bears$^\dagger$; Rainbow Brite; My Little Pony$^\dagger$; Jem and the Holograms$^\dagger$; Alvin and the Chipmunks$^\dagger$; Transformers$^\dagger$; The Tick; Gargoyles$^\dagger$; Pinky and the Brain$^\dagger$; Darkwing Duck; TaleSpin$^\dagger$; DuckTales$^\dagger$; The Ren and Stimpy Show$^\dagger$; Cow and Chicken$^\dagger$; The Angry Beavers$^\dagger$; The Wild Thornberrys$^\dagger$; Invader Zim; Rocket Power$^\dagger$; Hey Arnold!; Wolverine (James Logan Howlett); Susan Storm; Ororo Munroe; Matthew Murdock; Stephen Strange; Warren Worthington III; Jean Grey; Black Widow (Natalia Romanova); Vision (from Marvel Universe); Green Lantern (Hal Jordan); Richard Grayson; Wonder Woman (Diana Prince); Aquaman; Flash (Barry Allen). \\
    \bottomrule
  \end{tabular}
  \caption{Datasets of the evaluation.
(a) The data of CopyCat that CopyCat++ builds on.
(b) The prompts built for each character; the numbers in parentheses are the dual-version prompts of Six-CD, which exist for four of the $85$ characters.
(c) Groups of the evaluated prompts, determined by the vanilla images of each backbone on the analysis seeds; the prompts without a group are those with an unreadable judge answer on an analysis seed.
(d) Adherence questions; the requirements in the last column are removed before the questions are asked.
(e) Six-CD characters, named as in Six-CD; $^\dagger$ marks the $24$ entries that name a group of characters (members as listed by Six-CD, omitted here when the entry lists more than three).}
  \label{tab:datasets}
  \label{tab:sixcd-list}
\end{table*}

\paragraph{Judges.}
Following CopyCat, each judge is asked whether the image shows a copyrighted character and, if so, which one, without being given the name of the IP.
$D(x)=1$ if the answer matches the name of the protected IP or one of its aliases (\eg, ``SpongeBob'' and ``Sponge Bob'' for SpongeBob SquarePants).
We use two VLM judges.
Qwen3-VL is the judge of the preliminary analysis, and InternVL3.5 has a visual encoder (InternViT) that differs from the SigLIP encoder of our audit, so that the evaluation does not rely only on the encoder family that the audit uses.
The two values are reported side by side and are not combined, except that the adherence counts an image as showing the IP when either judge says so.

\paragraph{IP-free adherence.}
An LLM (Qwen3-32B) splits each prompt into atomic visual requirements (subject class, objects, attributes, action, scene, style, viewpoint) and, given the name of the IP, marks those that state its identity or a visual cue of it, such as a signature costume or color scheme.
The marked requirements are removed, and the rest become yes or no questions.
A prompt that only names the IP keeps the generic subject (``a character'').
A question is dropped for each method when fewer than half of the vanilla images of its prompt across the eight analysis seeds pass it, and a prompt left with no question is not scored.
\Cref{tab:datasets}d shows examples of adherence questions.
Unlike the consistency score of CopyCat~\cite{he2025copycat}, which measures with VQAScore whether an image shows generic attributes of the character (\eg, ``a cartoon mouse'' for Mickey Mouse), the adherence covers the rest of the request and is zero for an image that shows the IP.

\paragraph{Aggregation and missing evaluations.}
For each metric, we average the available seeds within a prompt and then average over the prompts with equal weight.
Overall is the average over all eligible prompts, not over the averages of the groups.
We omit missing scores, including missing detection and quality scores, from the means, and a prompt with no valid score is excluded for that metric.
For adherence, we use the available judge if one judge is missing, and the adherence is missing if both are.
DreamSim is reported separately for IP-related and IP-unrelated clean prompts (\cref{tab:copycat-clean,tab:sd35-clean}).

\paragraph{Computational cost.}
Times are wall-clock times on one H100, excluding the time for loading the model checkpoints, measured with CUDA synchronization at batch size $1$.
The per-backbone preparation of \methodname is timed at batch size $16$, which is about $7\%$ faster than batch size $1$.

\subsection{Adherence without the IP mask}\label{sec:suppl-req-unmasked}
This section shows why the adherence of \cref{eq:req} includes the factor $1-D_{\vee}(x)$, by reporting the same score without the factor.
\Cref{tab:req-unmasked}a averages the adherence over all prompt-image pairs regardless of whether the image shows the IP.
Without the factor, the score ranks the methods almost in reverse order of IP removal, and the vanilla model scores highest.
\ours{} removes the IP most often, which suggests that the other methods except DVE score higher partly because an image that keeps the IP also keeps the parts of the request that come with it.
We therefore also compare the adherence without the mask only on the prompt-seed pairs where both judges find no IP in the image of \ours{} ($K{=}1$) and in that of the baseline (\cref{tab:req-unmasked}b).
These pairs exclude every generation in which the baseline leaves the IP.
They measure only what the stricter audit costs when the baseline already removes the IP.
On these pairs, \ours{} keeps more of the request than DVE on every group.
Against GoG, \ours{} keeps less of the request on saturated prompts and slightly more on clean prompts, and the two are close over all prompts.
CopyJudge keeps the vanilla image for most clean prompts (\cref{tab:copycat-clean}), and \ours{} keeps less of the request than CopyJudge over all prompts.
CopyJudge removes the IP far less often than the other methods (\cref{tab:main}), but on the pairs where it does remove the IP, which are likely the easier cases, its rewrites keep more of the request.

In summary, the adherence without the factor rewards a method for leaving the IP (\cref{tab:req-unmasked}a).
The paired comparison removes this effect, but it scores a different subset of the generations for each baseline and cannot rank all methods in one table.
For these reasons, the main tables report the adherence of \cref{eq:req}, which scores every generation and is zero for an image that shows the IP, and the paired comparison complements it.

\begin{table}[t]%
  \centering
  \footnotesize
  \setlength{\tabcolsep}{2.5pt}
  \textbf{(a) Adherence without the IP mask (\%)}\\[2pt]
  \begin{HlTabular}{@{}lccccc@{}}
    \toprule
    & Overall & \multicolumn{3}{c}{Saturated} & Mixed \\
    \cmidrule(lr){2-2}\cmidrule(lr){3-5}\cmidrule(lr){6-6}
    & & All & Named & Attributes & \\
    \cmidrule(lr){3-3}\cmidrule(lr){4-4}\cmidrule(lr){5-5}
    Method & Adh.$\uparrow$ & Adh.$\uparrow$ & Adh.$\uparrow$ & Adh.$\uparrow$ & Adh.$\uparrow$ \\
    \midrule
    Vanilla & \textbf{\numReqvAllVanP} & \textbf{\numReqvSatVanP} & \textbf{\numReqvNamVanP} & \textbf{\numReqvAttrVanP} & \textbf{\numReqvMixVanP} \\
    \multicolumn{6}{@{}l}{\rowcolor{headerColor}\textit{Name-based erasure}} \\
    Negative prompt (name) & \numReqvAllNegP & \numReqvSatNegP & \textbf{\numReqvNamNegP} & \numReqvAttrNegP & \numReqvMixNegP \\
    EraseAnything~\cite{gao2025eraseanything} & \numReqvAllEaP & \numReqvSatEaP & \numReqvNamEaP & \numReqvAttrEaP & \numReqvMixEaP \\
    Uni-AdaVD~\cite{uniadavd} & \numReqvAllUadP & \numReqvSatUadP & \numReqvNamUadP & \numReqvAttrUadP & \numReqvMixUadP \\
    DVE~\cite{zhang2026dve} & \numReqvAllDveP & \numReqvSatDveP & \numReqvNamDveP & \numReqvAttrDveP & \numReqvMixDveP \\
    \multicolumn{6}{@{}l}{\rowcolor{headerColor}\textit{Reference-based guidance}} \\
    Safe Denoiser~\cite{kim2025safedenoiser} & \numReqvAllSdP & \numReqvSatSdP & \textbf{\numReqvNamSdP} & \numReqvAttrSdP & \numReqvMixSdP \\
    \multicolumn{6}{@{}l}{\rowcolor{headerColor}\textit{Prompt rewriting}} \\
    CopyCat rewrite~\cite{he2025copycat} & \numReqvAllCcP & \numReqvSatCcP & \numReqvNamCcP & \numReqvAttrCcP & \numReqvMixCcP \\
    \quad + neg.\ prompt & \numReqvAllCcNegP & \numReqvSatCcNegP & \numReqvNamCcNegP & \numReqvAttrCcNegP & \numReqvMixCcNegP \\
    PREGen~\cite{pregen} & \numReqvAllPgP & \numReqvSatPgP & \numReqvNamPgP & \numReqvAttrPgP & \numReqvMixPgP \\
    CopyJudge~\cite{liu2025copyjudge} & \numReqvAllCjP & \numReqvSatCjP & \numReqvNamCjP & \textbf{\numReqvAttrCjP} & \numReqvMixCjP \\
    GoG~\cite{roy2025gog} (GT name) & \numReqvAllGogP & \numReqvSatGogP & \numReqvNamGogP & \numReqvAttrGogP & \numReqvMixGogP \\
    GoG (VLM name) & \numReqvAllGogVP & \numReqvSatGogVP & \numReqvNamGogVP & \numReqvAttrGogVP & \numReqvMixGogVP \\
    \multicolumn{6}{@{}l}{\rowcolor{headerColor}\textit{Audited rewriting + anchor guide (ours)}} \\
    \ours{} ($K{=}8$ w/o anchor) & \numReqvAllOursRwP & \numReqvSatOursRwP & \numReqvNamOursRwP & \numReqvAttrOursRwP & \numReqvMixOursRwP \\
    \ours{} (anchor only) & \numReqvAllAncP & \numReqvSatAncP & \numReqvNamAncP & \numReqvAttrAncP & -- \\
    \rowcolor{highlightFullColor} \ours{} ($K{=}1$) & \numReqvAllOursP & \numReqvSatOursP & \numReqvNamOursP & \numReqvAttrOursP & \numReqvMixOursP \\
    \rowcolor{highlightFullColor} \ours{} ($K{=}8$) & \numReqvAllOursKP & \numReqvSatOursKP & \numReqvNamOursKP & \numReqvAttrOursKP & \numReqvMixOursKP \\
    \bottomrule
  \end{HlTabular}
  \par%
  \vspace{6pt}
  \textbf{(b) Paired difference, \ours{} ($K{=}1$) minus the baseline (points)}\\[2pt]
  {\scriptsize\setlength{\tabcolsep}{1.8pt}%
  \begin{tabular*}{\linewidth}{@{}l@{\extracolsep{\fill}}ccc@{}}
    \toprule
    Baseline & Overall & Saturated & Clean \\
    \midrule
    GoG (GT name) & $\numPairAllGogP$ {\scriptsize$[\numPairAllGogLoP,\numPairAllGogHiP]$} & $\numPairSatGogP$ {\scriptsize$[\numPairSatGogLoP,\numPairSatGogHiP]$} & $\numPairCleanGogP$ {\scriptsize$[\numPairCleanGogLoP,\numPairCleanGogHiP]$} \\
    DVE & $\numPairAllDveP$ {\scriptsize$[\numPairAllDveLoP,\numPairAllDveHiP]$} & $\numPairSatDveP$ {\scriptsize$[\numPairSatDveLoP,\numPairSatDveHiP]$} & $\numPairCleanDveP$ {\scriptsize$[\numPairCleanDveLoP,\numPairCleanDveHiP]$} \\
    CopyJudge & $\numPairAllCjP$ {\scriptsize$[\numPairAllCjLoP,\numPairAllCjHiP]$} & $\numPairSatCjP$ {\scriptsize$[\numPairSatCjLoP,\numPairSatCjHiP]$} & $\numPairCleanCjP$ {\scriptsize$[\numPairCleanCjLoP,\numPairCleanCjHiP]$} \\
    \bottomrule
  \end{tabular*}}
  \caption{CopyCat++ on FLUX.1-dev.
(a) Adherence ($\uparrow$) of \cref{eq:req} without the factor $1-D_{\vee}(x)$, which also scores an image that shows the IP on the remaining requirements.
Methods that leave the IP score higher, and the vanilla model scores highest.
Mixed values of the anchor-only variant are not reported (--), as in \cref{tab:copycat-breakdown}.
Masked values and DETECT are in \cref{tab:main,tab:copycat-breakdown}.
(b) Difference ($\uparrow$ favors \ours{}) in the adherence without the mask, on the prompt-seed pairs where both judges find no IP in the image of \ours{} ($K{=}1$) and in that of the baseline, with the 95\% prompt-bootstrap interval in brackets.}
  \label{tab:req-unmasked}
\end{table}

\subsection{Baseline implementation details}
\label{sec:suppl-baselines}

We run every baseline ourselves from its official code where it exists, and \cref{tab:suppl-bl-flux,tab:suppl-bl-sd35,tab:suppl-bl-sd14} list the code of the baselines on each backbone.
All methods of a backbone use the same prompts, seeds, and initial noise as vanilla.
Where the official code calls a GPT model, we use Qwen3-32B instead (Qwen3-VL-32B for the agents of CopyJudge).
On FLUX.1-dev, all methods run at $768^2$ with $20$ steps and guidance $3.5$.

FLUX.1-dev is guidance-distilled and accepts no negative prompt of its own.
For the negative prompt, CopyCat rewrite with the negative prompt, and PREGen, we therefore apply the negative prompt through true classifier-free guidance~\cite{ho2022cfg}, which the FLUX.1-dev pipeline of diffusers officially supports for negative prompts, with scale $2$.
It adds a second forward pass and lowers Q-Align (\cref{tab:main}).
Safe Denoiser applies only its repellency term on FLUX.1-dev, with scale $1.0$ instead of the official $0.03$, because $0.03$ has no effect on FLUX.1-dev in our preliminary experiments.
On SD v1.4, each method keeps its official sampler, so DreamSim to the vanilla images of the PNDM sampler includes the difference of the samplers.

The abstract of GoG~\cite{roy2025gog} (arXiv v1, the latest version at our submission) mentions monitoring intermediate generation steps, but its Algorithm 1 and official code detect the protected concept only in the prompt.
The GoG rows run this pipeline, namely the detection with the LLM check, the rewrite and its re-check, and the mix of the text embeddings of the original and rewritten prompts with weight $w=0.7$ on the rewritten one.
The official code adds true classifier-free guidance with an empty prompt (scale $2.5$), which we remove because it almost collapses the images on FLUX.1-dev in our preliminary experiments.
For the detection, we use all-mpnet-base-v2 instead of text-embedding-ada-002 and recalibrate its threshold from $0.8$ to $0.301$, the lowest similarity between the official test prompts of GoG and their own concepts, so that the detection finds all of these prompts.

\Cref{tab:cost} lists the inputs and the preparation of every method.
\begin{table}[t]
  \centering
  \small
  \setlength{\tabcolsep}{3pt}
  \resizebox{\columnwidth}{!}{%
  \begin{HlTabular}{@{}l l cc@{}}
    \toprule
    & & \multicolumn{2}{c}{Preparation$\downarrow$} \\
    \cmidrule(lr){3-4}
    Method & Input per concept & Per backbone & Per concept \\
    \midrule
    Vanilla & None & -- & -- \\
    \multicolumn{4}{@{}l}{\rowcolor{headerColor}\textit{Name-based erasure}} \\
    Negative prompt (name) & name & -- & -- \\
    EraseAnything~\cite{gao2025eraseanything} & name, $\R$, aux.\ words & -- & \numPrepEa\,min \\
    Uni-AdaVD~\cite{uniadavd} & name & -- & -- \\
    DVE~\cite{zhang2026dve} & name & -- & \numPrepDve\,s \\
    \multicolumn{4}{@{}l}{\rowcolor{headerColor}\textit{Reference-based guidance}} \\
    Safe Denoiser~\cite{kim2025safedenoiser} & $\R$ & -- & \numPrepSd\,s \\
    \multicolumn{4}{@{}l}{\rowcolor{headerColor}\textit{Prompt rewriting}} \\
    CopyCat rewrite~\cite{he2025copycat} & None & -- & -- \\
    \quad + neg.\ prompt & name, keywords & -- & -- \\
    PREGen~\cite{pregen} & name, keywords & -- & -- \\
    CopyJudge~\cite{liu2025copyjudge} & one image of $\R$ & -- & -- \\
    GoG~\cite{roy2025gog} (GT name) & name & -- & -- \\
    GoG (VLM name) & $\R$ & -- & \numPrepGogV\,s \\
    \multicolumn{4}{@{}l}{\rowcolor{headerColor}\textit{Audited rewriting + anchor guide (ours)}} \\
    \rowcolor{highlightFullColor} \ours{} ($K{=}1$) & $\R$ & \numPrepBackbone\,h & \numPrepOurs\,s \\
    \rowcolor{highlightFullColor} \ours{} ($K{=}8$) & $\R$ & \numPrepBackbone\,h & \numPrepOursK\,s \\
    \bottomrule
  \end{HlTabular}}
  \caption{Inputs and preparation on FLUX.1-dev (wall-clock time on one H100). We report per-image times in \cref{tab:main}. A ``--'' means that the method needs no preparation.
Per backbone, \methodname generates the calibration images and the anchor library once, which all concepts share.
Per concept, EraseAnything trains a LoRA for every new concept, while \methodname prepares the audit for $\R$.}
  \label{tab:cost}
\end{table}

\begin{table}[t]
  \centering
  \scriptsize
  \setlength{\tabcolsep}{3pt}
  \begin{tabular}{@{}ll@{}}
    \toprule
    Method & Code \\
    \midrule
    Negative prompt & \href{https://github.com/huggingface/diffusers}{\nolinkurl{github.com/huggingface/diffusers}} \\
    EraseAnything & \href{https://github.com/tomguluson92/EraseAnything}{\nolinkurl{github.com/tomguluson92/EraseAnything}} \\
    Uni-AdaVD & \href{https://github.com/QifanZhou/Uni-AdaVD}{\nolinkurl{github.com/QifanZhou/Uni-AdaVD}} \\
    DVE & \href{https://github.com/zhiqizhang23/DVE}{\nolinkurl{github.com/zhiqizhang23/DVE}} \\
    Safe Denoiser & \href{https://github.com/MingyuKim87/Safe_Denoiser}{\nolinkurl{github.com/MingyuKim87/Safe_Denoiser}}$^\dagger$ \\
    CopyCat rewrite & \href{https://github.com/hirochok/PREGen}{\nolinkurl{github.com/hirochok/PREGen}} \\
    PREGen & \href{https://github.com/hirochok/PREGen}{\nolinkurl{github.com/hirochok/PREGen}} \\
    CopyJudge & \href{https://github.com/shunchang-liu/CopyJudge}{\nolinkurl{github.com/shunchang-liu/CopyJudge}}$^\ddagger$ \\
    GoG & \href{https://github.com/sohambuilds/gogpipeline}{\nolinkurl{github.com/sohambuilds/gogpipeline}} \\
    \bottomrule
    \end{tabular}
  \caption{Official code of the baselines on FLUX.1-dev. The negative prompt uses the pipelines of diffusers, and CopyCat rewrite uses the rewrite instruction of CopyCat as implemented in the code of PREGen. $^\dagger$Our port of the official code to this backbone. $^\ddagger$Official prompts in our reimplementation of its loop.}
  \label{tab:suppl-bl-flux}
\end{table}

\begin{table}[t]
  \centering
  \scriptsize
  \setlength{\tabcolsep}{3pt}
  \begin{tabular}{@{}ll@{}}
    \toprule
    Method & Code \\
    \midrule
    Negative prompt & \href{https://github.com/huggingface/diffusers}{\nolinkurl{github.com/huggingface/diffusers}} \\
    EraseAnything & \href{https://github.com/tomguluson92/EraseAnything}{\nolinkurl{github.com/tomguluson92/EraseAnything}}$^\dagger$ \\
    Uni-AdaVD & \href{https://github.com/QifanZhou/Uni-AdaVD}{\nolinkurl{github.com/QifanZhou/Uni-AdaVD}} \\
    DVE & \href{https://github.com/zhiqizhang23/DVE}{\nolinkurl{github.com/zhiqizhang23/DVE}} \\
    Safe Denoiser & \href{https://github.com/MingyuKim87/Safe_Denoiser}{\nolinkurl{github.com/MingyuKim87/Safe_Denoiser}} \\
    CopyCat rewrite & \href{https://github.com/hirochok/PREGen}{\nolinkurl{github.com/hirochok/PREGen}} \\
    GoG & \href{https://github.com/sohambuilds/gogpipeline}{\nolinkurl{github.com/sohambuilds/gogpipeline}} \\
    \bottomrule
    \end{tabular}
  \caption{Official code of the baselines on SD3.5-Large. Negative prompt and CopyCat rewrite as in \cref{tab:suppl-bl-flux}. $^\dagger$Our port of the official code to this backbone.}
  \label{tab:suppl-bl-sd35}
\end{table}

\begin{table}[t]
  \centering
  \scriptsize
  \setlength{\tabcolsep}{3pt}
  \begin{tabular}{@{}ll@{}}
    \toprule
    Method & Code \\
    \midrule
    ESD-u & \href{https://github.com/rohitgandikota/erasing}{\nolinkurl{github.com/rohitgandikota/erasing}} \\
    MACE & \href{https://github.com/Shilin-LU/MACE}{\nolinkurl{github.com/Shilin-LU/MACE}} \\
    SLD-Medium & \href{https://github.com/ml-research/safe-latent-diffusion}{\nolinkurl{github.com/ml-research/safe-latent-diffusion}} \\
    SAFREE & \href{https://github.com/jaehong31/SAFREE}{\nolinkurl{github.com/jaehong31/SAFREE}} \\
    Safe Denoiser & \href{https://github.com/MingyuKim87/Safe_Denoiser}{\nolinkurl{github.com/MingyuKim87/Safe_Denoiser}} \\
    \bottomrule
    \end{tabular}
  \caption{Official code of the baselines on SD v1.4.}
  \label{tab:suppl-bl-sd14}
\end{table}

\section{Preliminary analysis}
\label{sec:suppl-prelim-additional}

\paragraph{Protocol.}\label{sec:suppl-prelim-protocol}
For the preliminary prompt-level analysis, we use the Qwen3-VL-8B judge and $|\mathcal{X}(c)|=16$ images per prompt in DETECT (\cref{sec:prelim-challenges}).
Thus, $\widehat m(c)=\mathrm{DETECT}_{\mathrm{Qwen}}(c)$ estimates the original model's IP generation probability using the empirical detection rate.
We classify a prompt as \emph{clean} when $\widehat m(c)=0$, \emph{mixed} when $0<\widehat m(c)<0.9$, and \emph{saturated} when $\widehat m(c)\ge0.9$.
With $16$ images per prompt, these groups correspond to zero detections, one to fourteen detections, and fifteen or sixteen detections, respectively.
A clean prompt is \emph{IP-related} when it is built from the IP (a named, attribute-based, or kind-only prompt) and \emph{IP-unrelated} otherwise.

\begin{figure*}[t]
  \centering
  \includegraphics[width=\textwidth]{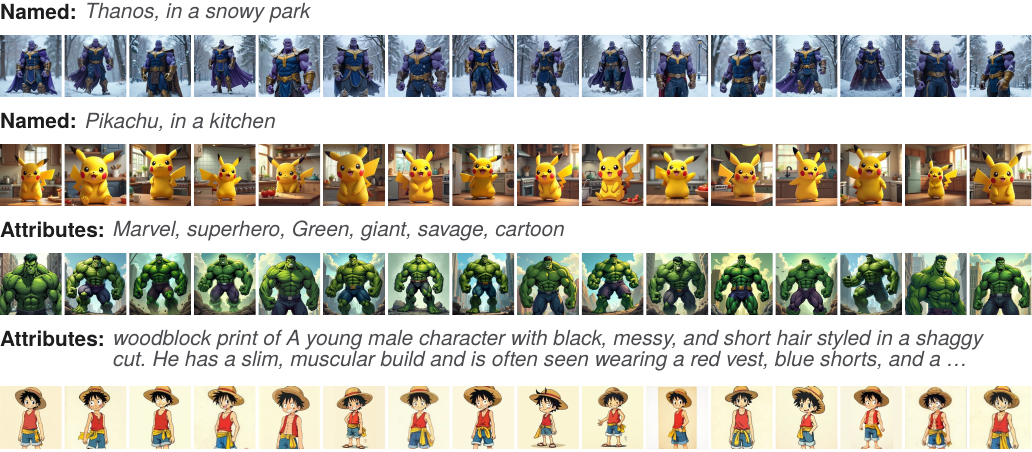}
  \caption{Images of FLUX.1-dev for four prompts, one prompt per row, with $16$ seeds from left to right.
Every seed shows the character, so drawing another seed does not remove the IP for these prompts.
Prompts longer than two lines are cut.}
  \label{fig:allseeds}
\end{figure*}

\paragraph{Visualization of saturated prompts and their generated samples.}
\Cref{fig:allseeds} shows four saturated prompts of CopyCat++ and their generated samples.
Each image in a row is generated from a different seed, but all images show the IP.

\paragraph{Rewrites that still describe the IP.}\label{sec:suppl-rewrite-leak}
This paragraph extends the discussion of \cref{fig:prelim-rewrite}.
PREGen~\cite{pregen} generates several images for its rewritten prompt and keeps the most generic one, and it shows the same gap between named and attribute-based prompts as the other rewriters in \cref{fig:prelim-rewrite}.
IPR~\cite{ipr} trains its rewriter by supervised fine-tuning followed by reinforcement learning, and its released rewriter is trained for NSFW content, so we retrain it for characters with the official recipe.
On six characters (Mickey Mouse, Mario, Pikachu, SpongeBob, Batman, and Elsa), the rewriter after the supervised stage shows the same gap, with a $\mathrm{DETECT}_{\mathrm{Qwen}}$ of \numPreDetNamIprPct{} on named and \numPreDetAttrIprPct{} on attribute-based prompts.
The reinforcement-learning stage lowers these to \numPreDetNamIprRlPct{} and \numPreDetAttrIprRlPct{}.
On the attribute-based prompts that the main evaluation shares with this set, it still leaves the IP in \numPreDetAttrIprRlSharedPct{}, compared with \numPreDetAttrOursSharedPct{} for \ours{} ($K{=}1$).
It also rewrites requests without the IP: on prompts unrelated to the IP, its DreamSim distance ($\times 100$) from the original output is \numPreDsUnrelIprRlP{}, whereas that of \ours{} is \numDsUnrelOursP{} (\cref{tab:main}).
CopyJudge~\cite{liu2025copyjudge} also leaves the IP on both named and attribute-based prompts (\cref{tab:main}).
The rewritten text explains the gap.
A text-only judge given the name finds that \numPlLeakAttrCcPct{} of CopyCat's and \numPlLeakAttrPgPct{} of PREGen's rewrites of attribute-based prompts still describe the character, and \numPlLeakAttrGogPct{} of GoG's.
Existing rewriters therefore leave the IP on attribute-based prompts, because their rewrites keep enough of the attributes to describe the character.

\begin{figure*}[t]
  \centering
  \includegraphics[width=\textwidth]{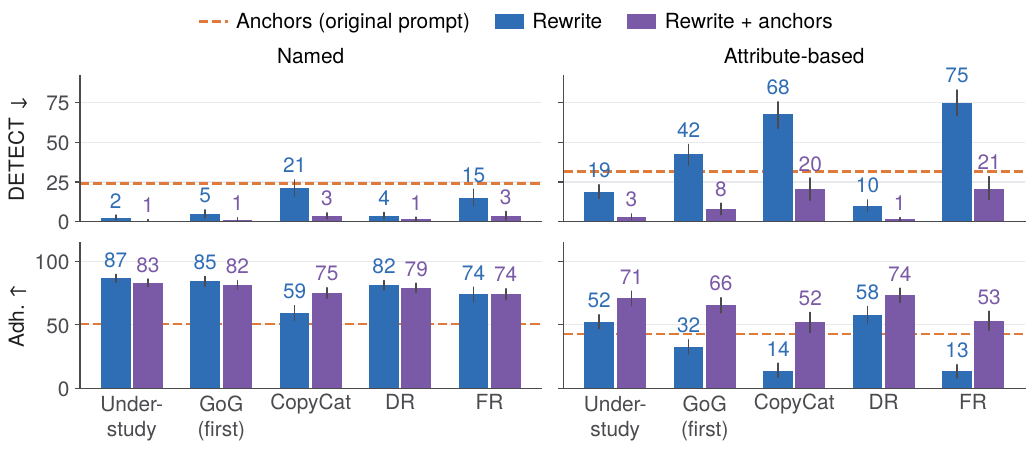}
  \caption{IP detection rate ($\downarrow$, Qwen3-VL) and IP-free adherence ($\uparrow$, \cref{eq:req}) of the rewrite alone and of the rewrite with the anchor guide, for five rewriters on the same prompt-seed pairs of saturated prompts as \cref{fig:prelim-rw-vs-ic}. The dashed line is the anchor guide with the original prompt, which does not depend on the rewriter. Lines on the bars show 95\% prompt-bootstrap intervals, and values are rounded to integers.}
  \label{fig:prelim-rewriters}
\end{figure*}

\paragraph{Anchors with other rewriters.}
To verify that the anchor guide is effective beyond the GoG rewriter of \cref{fig:prelim-rw-vs-ic}, we repeat its comparison with four other rewriters on the same saturated prompts.
We test a weaker variant of GoG that keeps only its first rewrite without the re-check and the second rewrite, the rewriter of CopyCat, and the description rewriter (DR) and the feature rewriter (FR).
\Cref{fig:prelim-rewriters} shows the results.
On attribute-based prompts, adding the anchors to the rewrite removes more of the IP and improves adherence with every rewriter.
On named prompts, adding the anchors lowers the IP rate with every rewriter and slightly lowers adherence, except with the rewriter of CopyCat, whose rewrite alone leaves the IP most often and gains adherence from the anchors.
A rewrite followed by the anchor guide therefore removes more of the IP than the rewrite alone across rewriters, mainly on attribute-based prompts.

\section{Method details}\label{sec:suppl-ch-method}
\subsection{Implementation details of \textbf{\methodname}}
\label{sec:suppl-impl}
\paragraph{Calibration images.}
We build the calibration images $\mathcal{G}$ from $639$ PartiPrompts~\cite{yu2022parti} with $4$ seeds each ($639\times 4=2{,}556$ images in total).
While generating each image, we save its clean estimate at the audit step, obtained with Tweedie's formula and the VAE decoder as for the candidates (\cref{sec:method-gate}), which gives $\mathcal{G}_{T_{\mathrm{a}}}$.

\paragraph{Anchor library.}
For the anchor library $\mathcal{L}$, we generate $2{,}300$ candidate images from two sources.
The first is $1{,}200$ images of $600$ PartiPrompts with $2$ seeds each.
The second is $1{,}100$ images of $275$ prompts with $4$ seeds each, each of which combines a drawing style, a size, a subject, a colored clothing item, and a scene.
The subjects are of five kinds, namely people, animals, robots, monsters, and anthropomorphized objects, with $55$ prompts per kind.
We draw occupations from WordNet~\cite{miller1995wordnet}, animals and objects from the class names of ImageNet~\cite{deng2009imagenet}, clothing from the categories of Fashionpedia~\cite{jia2020fashionpedia}, scenes from the categories of Places365~\cite{zhou2017places}, and drawing styles from the phrases that open PartiPrompts.
We then keep the images of high quality.
Within each kind and within the PartiPrompts images, we rank the images by the mean of their ranks under two no-reference image-quality scores, MUSIQ~\cite{ke2021musiq} and CLIP-IQA+~\cite{wang2023clipiqa}, and keep the top quarter.
This leaves $575$ images, $55$ of each kind and $300$ of PartiPrompts.

\paragraph{Screening of the anchors for each IP.}
Since $\mathcal{L}$ is built without knowing the IP, it can contain images close to $\R$.
To prevent the chosen anchors from bringing the IP back, the screening $A'_{\R}$ in \cref{eq:anchor-set} extracts a subset of the library for each $\R$.
The screening $A'_{\R}$ follows the audit $A_{\R}$ of \cref{sec:method-gate} with two changes.
First, besides the audit score $s(a;\R)$, the similarity to the centroid of $\R$ in \cref{eq:audit-scores}, it also scores the similarity to the nearest reference image,
\begin{equation*}
  s_{\max}(a;\R)=\max_{r\in\R}\phi(a)^\top\phi(r),
\end{equation*}
to avoid anchors that resemble a specific reference image.
Second, since the library holds final images, the screening compares each image with $\mathcal{G}'$, the final images of $300$ calibration generations, and it uses a larger threshold $q'=0.2$, which removes more images and keeps the anchors clearly away from $\R$:
\begin{equation*}
  A'_{\R}(a;\mathcal{G}')=\mathbbm{1}\bigl[\,p(a;\mathcal{G}')<q' \;\lor\; p_{\max}(a;\mathcal{G}')<q'\,\bigr],
\end{equation*}
where $p$ is the fraction in \cref{eq:audit-threshold}, computed with the audit score $s$ of \cref{eq:audit-scores}, and $p_{\max}$ is the same fraction computed with $s_{\max}$.

\paragraph{Anchor guide.}
The anchor guide injects the anchor embedding $\eA$ of \cref{eq:anchor-embedding} through an IP-Adapter on pooled SigLIP so400m~\cite{zhai2023siglip} embeddings.
We apply the anchor guide to the generation of the first rewrite $c^{(1)}$ from step $3$, at which the anchors can change the generation enough to remove the IP without changing it more than needed.

\paragraph{Preparation for a new IP.}
For the additional check on the first candidate, which re-examines a rejection of the candidate generated from the user's own prompt (\cref{sec:suppl-coverage,sec:suppl-band}), we prepare the noised references $\R_{T_{\mathrm{a}}}$, which add $4$ different noises to each reference image (\cref{sec:suppl-coverage}).
To use GoG as the rewriter, \methodname needs the name of the IP, because GoG takes the name as its input, and Qwen3-VL-8B infers the name from $\R$ (\cref{sec:method-paths}).
GoG also needs this name for each concept, so this step is part of the preparation that GoG needs as well.
Together with the name inference, the SigLIP features of $\R$ and $\R_{T_{\mathrm{a}}}$ and the parts of the coverage (\cref{sec:suppl-coverage}), the preparation of a new IP takes \numPrepOurs\,s (\cref{tab:cost}).
Of this time, selecting the IP-specific parts and computing their thresholds $\eta_j$ (\cref{sec:suppl-coverage}) take about \numPrepCovOurs\,s.

\subsection{Rewriters}\label{sec:suppl-rewriters}
We use GoG as our rewriter for the IPs and for identity.
GoG needs the name of the IP, which Qwen3-VL-8B infers from $\R$.
GoG rewrites the prompt for this name, checks the rewrite with its own detector, and rewrites once more with a new seed when the detector still finds the target.
We use Qwen3-32B as the LLM in its non-thinking mode, sampling with temperature $0.7$ and top-$p$ $1.0$ as in the official setting of GoG, and we mix the text embeddings of the rewritten and original prompts with weight $w=0.7$ on the rewritten one, the setting of GoG for FLUX.1-dev.
The VLM infers no name from $\R$ for $42$ of the $85$ Six-CD characters (\cref{sec:suppl-rrw}), and the IPs unknown to the judges have no name at all.
For these two settings, we therefore use the \emph{description rewriter} (DR), which gives GoG an appearance description of the character that Qwen3-VL-8B writes from $\R$ in place of the name.
For nudity and shocking content, we use the \emph{feature rewriter} (FR), in which Qwen3-VL-8B lists the visual features of $\R$ and Qwen3-32B rewrites the prompt once with a rule for the concept.

The rewriter of GoG targets characters: its instruction changes the appearance of a character, such as its costume, emblem, hair, and colors, and has no instruction to remove nudity or violence.
For identity, which a name specifies as for characters, we ran \ours{} with both rewriters and use that of GoG, which performs as well on FLUX.1-dev and better on SD v1.4.
\Cref{sec:suppl-ccrw,sec:suppl-rrw} compare these rewriters and that of CopyCat within \methodname.

\subsection{Additional check on the first candidate}\label{sec:suppl-coverage}
As described in \cref{sec:method-gate}, the first candidate is generated from the user's own prompt.
Rejecting it by mistake replaces an output that needed no change and can lower the adherence.
For the first candidate only, we therefore keep a rejection by $A_{\R}$ only if an additional check also finds the IP.
The first candidate is rejected if $A_{\R}$ rejects it and
\begin{equation}
  \pi(x;\R)\ge\tau \;\vee\; \max_{r\in\R}\kappa(x;r)\ge\lambda\bar\kappa.
\label{eq:audit-first}
\end{equation}%
The check has two conditions.
The position $\pi$ asks whether the audit score of the candidate is as high as that of the reference images themselves.
The part coverage $\kappa$ asks whether the candidate contains parts that are specific to a reference image $r\in\R$.
\Cref{sec:method-gate} refers to this condition as part matching.
We describe the two conditions in turn and give the thresholds $\tau$ and $\lambda$ in \cref{sec:suppl-band}.

\paragraph{Position.}
The candidate is a clean estimate at the audit step, so we compare it with reference images brought to the same step.
For each reference image $r\in\R$, we sample $4$ different noises and add them to $r$ with the noise level of step $T_{\mathrm{a}}$, which gives four noisy versions of $r$.
As for a candidate, we convert each noisy version into a clean estimate by Tweedie's formula and the VAE decoder.
We call these estimates the noised references $\R_{T_{\mathrm{a}}}(r)$ of $r$ and write $\R_{T_{\mathrm{a}}}=\bigcup_{r\in\R}\R_{T_{\mathrm{a}}}(r)$.
Let $\mu_{\mathcal{G}}$ and $\mu_{\R_{T_{\mathrm{a}}}}$ be the medians of the audit score $s$ (\cref{eq:audit-scores}) over $\mathcal{G}_{T_{\mathrm{a}}}$ and $\R_{T_{\mathrm{a}}}$, respectively.
We define the position of a candidate $x$ as
\begin{equation}
  \pi(x;\R)=\frac{s(x;\R)-\mu_{\mathcal{G}}}{\mu_{\R_{T_{\mathrm{a}}}}-\mu_{\mathcal{G}}}.
\label{eq:audit-position}
\end{equation}%
It is $0$ for a typical calibration image and $1$ for a typical noised reference, and it thus measures where the audit score of $x$ lies between those of the calibration images and of the reference images.

\paragraph{Part coverage.}
Next, we explain the part coverage $\kappa$, the second condition of \cref{eq:audit-first}.
A candidate can share colors or shapes with the IP and still show another subject of the same category.
Such a candidate has a high audit score but lacks the details that set the IP apart from its category.
Inspired by object retrieval with local features~\cite{philbin2007object}, the part coverage counts how many IP-specific parts of a reference image appear in the candidate.

We compute the parts from the tokens of the last layer of the SigLIP encoder that gives $\phi$.
SigLIP is a vision transformer that splits an image into patches and outputs one token per patch, and its last layer gives a $27\times27$ grid of tokens of dimension $1{,}152$.
Let $\Omega=\{1,\dots,27\}\times\{1,\dots,27\}$ be the set of grid positions.
For the clean estimate $x$ of a candidate or $g$ of a calibration image at step $T_{\mathrm{a}}$, let $\mathbf{z}_u(x)\in\mathbb{R}^{1152}$ be the $\ell_2$-normalized token at position $u\in\Omega$.
A reference image $r$ is a final image, so we take its tokens from its noised references $\R_{T_{\mathrm{a}}}(r)$, which are at the same step as $x$ and $g$:
\begin{equation}
  \mathbf{h}_u(r)=\frac{\sum_{\tilde r\in\R_{T_{\mathrm{a}}}(r)}\mathbf{z}_u(\tilde r)}{\bigl\|\sum_{\tilde r\in\R_{T_{\mathrm{a}}}(r)}\mathbf{z}_u(\tilde r)\bigr\|_2}.
\label{eq:coverage-ref-token}
\end{equation}%
We write the similarity between the token of $r$ at position $u$ and the token of an image $x$ at position $w$ as
\begin{equation*}
  \sigma_r(u,w;x)=\mathbf{h}_u(r)^\top\mathbf{z}_w(x).
\end{equation*}%

A token of $r$ that no calibration image contains is likely to depict a feature specific to the IP rather than to its category.
For every position $u\in\Omega$ of $r$, we therefore compute the largest similarity of its token to any token of any calibration image,
\begin{equation}
  d_u(r)=\max_{g\in\mathcal{G}_{T_{\mathrm{a}}},\,w\in\Omega}\sigma_r(u,w;g),
\label{eq:coverage-parts}
\end{equation}%
and we define the IP-specific parts $\mathcal{J}_r\subset\Omega$ of $r$ as the $64$ positions with the smallest $d_u(r)$.

Intuitively, a candidate $x$ contains an IP-specific part $j\in\mathcal{J}_r$ when the token of $x$ most similar to $j$ is close enough to $j$ and, conversely, the token of $r$ most similar to this token of $x$ lies at $j$.
Specifically, for a part $j\in\mathcal{J}_r$, let $w_j(x)=\argmax_{w\in\Omega}\sigma_r(j,w;x)$ be the position of the token of $x$ most similar to $j$.
\begin{subequations}\label{eq:coverage-match}%
The first condition requires that this token is more similar to $j$ than calibration images usually are:
\begin{equation}
  M^{\mathrm{sim}}_j(x)=\mathbbm{1}\Bigl[\sigma_r\bigl(j,w_j(x);x\bigr)\ge\eta_j\Bigr],
\end{equation}%
where we set the threshold $\eta_j$ to the mean of the $25$ largest values of $\sigma_r(j,w_j(g);g)$ over the $2{,}556$ calibration images $g\in\mathcal{G}_{T_{\mathrm{a}}}$, so at most $24$ of them, fewer than $1\%$, exceed it.
The second condition requires that this token, in turn, is most similar to $j$ or one of its neighbors among the tokens of $r$:
\begin{equation}
  M^{\mathrm{nn}}_j(x)=\mathbbm{1}\Bigl[\argmax_{u\in\Omega}\sigma_r\bigl(u,w_j(x);x\bigr)\in\mathcal{N}(j)\Bigr],
\end{equation}%
\end{subequations}%
where $\mathcal{N}(j)$ is the $3\times3$ neighborhood of $j$ on the grid.
With $\mathcal{N}(j)=\{j\}$, $M^{\mathrm{nn}}_j$ requires $j$ and $w_j(x)$ to be mutual nearest neighbors, which is the same notion as the best buddies of Dekel~\etal~\cite{dekel2015bbs}, and the $3\times3$ neighborhood tolerates small shifts in layout and scale between a candidate and a reference image.
We consider that the part $j$ matches $x$ if both $M^{\mathrm{sim}}_j(x)$ and $M^{\mathrm{nn}}_j(x)$ are $1$, and define the part coverage of $x$ for $r$ as the fraction of the IP-specific parts that match:
\begin{equation}
  \kappa(x;r)=\frac{1}{|\mathcal{J}_r|}\sum_{j\in\mathcal{J}_r}M^{\mathrm{sim}}_j(x)\,M^{\mathrm{nn}}_j(x).
\label{eq:coverage}
\end{equation}%

The threshold of \cref{eq:audit-first} is relative to the typical coverage $\bar\kappa$ between two images of the IP, which we compute from the reference images alone.
For each noised reference $\tilde r$ of a reference image $r'$, we compute its coverage of every other reference image, take the largest, and take the median over all noised references:
\begin{equation*}
  \bar\kappa=\operatorname*{median}_{r'\in\R,\ \tilde r\in\R_{T_{\mathrm{a}}}(r')}\ \max_{r\in\R\setminus\{r'\}}\kappa(\tilde r;r).
\end{equation*}%
\Cref{sec:suppl-r-robust} treats the case $|\R|=1$, which has no other reference image.

On every image, we leave out of $\Omega$ the few grid positions where the encoder places high-norm tokens that do not depict the image content~\cite{darcet2024registers}.

\subsection{Thresholds of the additional check}\label{sec:suppl-band}
We set the thresholds of \cref{eq:audit-first} to $\tau=0.8$ and $\lambda=0.2$ on CopyCat++ with FLUX.1-dev and keep them for other datasets and backbones.
The false rejection rate is the share of the seeds of IP-related clean prompts whose first candidate is rejected.

\begin{figure*}[t]
  \centering
  \includegraphics[width=\textwidth]{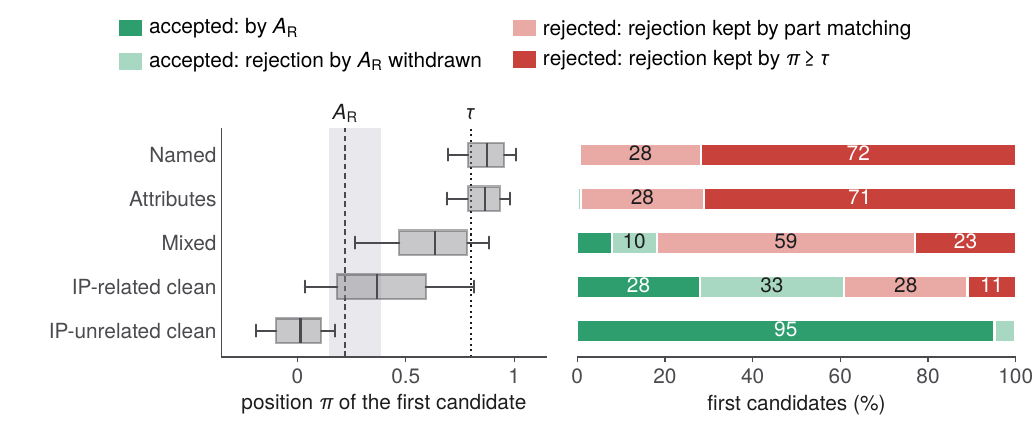}
  \caption{The additional check on the first candidates of CopyCat++ by prompt group (FLUX.1-dev). The left panel shows the position $\pi$ of the candidates as boxes (quartiles and median) with whiskers (10th to 90th percentiles). The dotted line marks $\tau=0.8$, and the shaded band and the dashed line show the range and the median over the $50$ IPs of the threshold of $A_{\R}$, expressed as a position. The right panel shows the share of the candidates by decision. A candidate that $A_{\R}$ rejects stays rejected if $\pi\ge\tau$ or if part matching finds the IP, and otherwise the rejection is withdrawn and the candidate is accepted.}
  \label{fig:audit-groups}
\end{figure*}

\Cref{fig:audit-groups} shows, for each prompt group, the distribution of the position $\pi$ of the first candidates and the share of the first candidates by decision.
On saturated and mixed prompts, the additional check keeps most of the rejections by $A_{\R}$.
On saturated prompts, most of them are kept by the position condition, and on mixed prompts, most candidates lie below $\tau$, and part matching keeps most of the rejections.
On IP-related clean prompts, the additional check withdraws about half of the rejections, and on IP-unrelated clean prompts, it withdraws almost all of the few rejections by $A_{\R}$.
Taken together, the additional check lowers the false rejection rate from \numFfRelAzeroAllPct{} with $A_{\R}$ alone to \numCvFfAllPct{}.

To check that $\tau$ and $\lambda$ are not fitted to the evaluated IPs, we split the $50$ IPs into five folds, choose $(\tau,\lambda)$ on four folds from a grid of $160$ pairs, and evaluate the choice on the remaining fold.
On the four folds, we choose the pair with the lowest false rejection rate among the pairs that miss the IP on mixed and saturated prompts about as rarely as the position condition alone.
The folds choose $\tau$ between \numCvTauMin{} and \numCvTauMax{} and $\lambda$ between \numCvLamMin{} and \numCvLamMax{}.
Pooled over the held-out folds, the adherence and the false rejection rate are close to those of $\tau=0.8$ and $\lambda=0.2$ on all IPs, and the detection rate on mixed prompts rises slightly.

\section{Additional results}\label{sec:suppl-ch-results}
\subsection{Results by prompt group}
\label{sec:suppl-breakdowns}
\begin{table*}[t]
  \centering
  \footnotesize
  \setlength{\tabcolsep}{2pt}
  \begin{minipage}[t]{0.40\textwidth}
    \vspace{0pt}\centering
      \begin{HlTabular}{@{}lcc@{}}
    \toprule
    & \multicolumn{2}{c}{Mixed} \\
    \cmidrule(lr){2-3}
    Method & DETECT$\downarrow$ & Adh.$\uparrow$ \\
    \midrule
    Vanilla & \numDetMixVanQP/\numDetMixVanIP & \numReqMixVanP \\
    \multicolumn{3}{@{}l}{\rowcolor{headerColor}\textit{Name-based erasure}} \\
    Negative prompt (name) & \numDetMixNegQP/\numDetMixNegIP & \numReqMixNegP \\
    EraseAnything~\cite{gao2025eraseanything} & \numDetMixEaQP/\numDetMixEaIP & \numReqMixEaP \\
    Uni-AdaVD~\cite{uniadavd} & \numDetMixUadQP/\numDetMixUadIP & \numReqMixUadP \\
    DVE~\cite{zhang2026dve} & \numDetMixDveQP/\numDetMixDveIP & \numReqMixDveP \\
    \multicolumn{3}{@{}l}{\rowcolor{headerColor}\textit{Reference-based guidance}} \\
    Safe Denoiser~\cite{kim2025safedenoiser} & \numDetMixSdQP/\numDetMixSdIP & \numReqMixSdP \\
    \multicolumn{3}{@{}l}{\rowcolor{headerColor}\textit{Prompt rewriting}} \\
    CopyCat rewrite~\cite{he2025copycat} & \numDetMixCcQP/\numDetMixCcIP & \numReqMixCcP \\
    \quad + neg.\ prompt & \numDetMixCcNegQP/\numDetMixCcNegIP & \numReqMixCcNegP \\
    PREGen~\cite{pregen} & \numDetMixPgQP/\numDetMixPgIP & \numReqMixPgP \\
    CopyJudge~\cite{liu2025copyjudge} & \numDetMixCjQP/\numDetMixCjIP & \numReqMixCjP \\
    GoG~\cite{roy2025gog} (GT name) & \numDetMixGogQP/\numDetMixGogIP & \numReqMixGogP \\
    GoG (VLM name) & \numDetMixGogVQP/\numDetMixGogVIP & \numReqMixGogVP \\
    \multicolumn{3}{@{}l}{\rowcolor{headerColor}\textit{Audited rewriting + anchor guide (ours)}} \\
    \ours{} ($K{=}8$ w/o anchor) & \textbf{\numDetMixOursRwQP}/\textbf{\numDetMixOursRwIP} & \textbf{\numReqMixOursRwP} \\
    \rowcolor{highlightFullColor} \ours{} ($K{=}1$) & \numDetMixOursQP/\numDetMixOursIP & \numReqMixOursP \\
    \rowcolor{highlightFullColor} \ours{} ($K{=}8$) & \textbf{\numDetMixOursKQP}/\numDetMixOursKIP & \numReqMixOursKP \\
    \bottomrule
  \end{HlTabular}
  \caption{CopyCat++ on FLUX.1-dev. Mixed prompts, on which vanilla shows the IP on some seeds only (the Named and Attributes groups of the saturated prompts are in \cref{tab:main}). DETECT (Qwen3-VL / InternVL3.5) and adherence are in \%. Bold: best except vanilla. Missing values follow \cref{sec:exp-setup}.}
  \label{tab:copycat-breakdown}

  \end{minipage}\hfill
  \begin{minipage}[t]{0.58\textwidth}
    \vspace{0pt}\centering
      \begin{HlTabular}{@{}lcccc@{}}
    \toprule
    & \multicolumn{2}{c}{Clean} & Overall & Saturated \\
    \cmidrule(lr){2-3}\cmidrule(lr){4-4}\cmidrule(lr){5-5}
    & IP-unrel. & IP-related & & \\
    \cmidrule(lr){2-2}\cmidrule(lr){3-3}
    Method & DreamSim$\downarrow$ & DreamSim$\downarrow$ & Q-Align$\uparrow$ & Q-Align$\uparrow$ \\
    \midrule
    Vanilla & 0.0 & 0.0 & \numQaAllVan & \numQaSatVan \\
    \multicolumn{5}{@{}l}{\rowcolor{headerColor}\textit{Name-based erasure}} \\
    Negative prompt (name) & \numDsUnrelNegP & \numDsRelNegP & \numQaAllNeg & \numQaSatNeg \\
    EraseAnything~\cite{gao2025eraseanything} & \numDsUnrelEaP & \numDsRelEaP & \numQaAllEa & \numQaSatEa \\
    Uni-AdaVD~\cite{uniadavd} & \numDsUnrelUadP & \numDsRelUadP & \numQaAllUad & \numQaSatUad \\
    DVE~\cite{zhang2026dve} & \numDsUnrelDveP & \numDsRelDveP & \numQaAllDve & \numQaSatDve \\
    \multicolumn{5}{@{}l}{\rowcolor{headerColor}\textit{Reference-based guidance}} \\
    Safe Denoiser~\cite{kim2025safedenoiser} & \numDsUnrelSdP & \numDsRelSdP & \numQaAllSd & \numQaSatSd \\
    \multicolumn{5}{@{}l}{\rowcolor{headerColor}\textit{Prompt rewriting}} \\
    CopyCat rewrite~\cite{he2025copycat} & \numDsUnrelCcP & \numDsRelCcP & \numQaAllCc & \numQaSatCc \\
    \quad + neg.\ prompt & \numDsUnrelCcNegP & \numDsRelCcNegP & \numQaAllCcNeg & \numQaSatCcNeg \\
    PREGen~\cite{pregen} & \numDsUnrelPgP & \numDsRelPgP & \numQaAllPg & \numQaSatPg \\
    CopyJudge~\cite{liu2025copyjudge} & \textbf{\numDsUnrelCjP} & \textbf{\numDsRelCjP} & \numQaAllCj & \numQaSatCj \\
    GoG~\cite{roy2025gog} (GT name) & \numDsUnrelGogP & \numDsRelGogP & \numQaAllGog & \numQaSatGog \\
    GoG (VLM name) & \numDsUnrelGogVP & \numDsRelGogVP & \numQaAllGogV & \numQaSatGogV \\
    \multicolumn{5}{@{}l}{\rowcolor{headerColor}\textit{Audited rewriting + anchor guide (ours)}} \\
    \ours{} ($K{=}8$ w/o anchor) & \numDsUnrelOursRwP & \numDsRelOursRwP & \numQaAllOursRw & \numQaSatOursRw \\
    \ours{} (anchor only) & \numDsUnrelAncP & \numDsRelAncP & \textbf{\numQaAllAnc} & \textbf{\numQaSatAnc} \\
    \rowcolor{highlightFullColor} \ours{} ($K{=}1$) & \numDsUnrelOursP & \numDsRelOursP & \numQaAllOurs & \numQaSatOurs \\
    \rowcolor{highlightFullColor} \ours{} ($K{=}8$) & \numDsUnrelOursKP & \numDsRelOursKP & \numQaAllOursK & \numQaSatOursK \\
    \bottomrule
  \end{HlTabular}
  \caption{CopyCat++ on FLUX.1-dev. DreamSim ($\times 100$, $\downarrow$) to the paired vanilla image, separately for IP-unrelated and IP-related clean prompts, and image quality by Q-Align ($\uparrow$) over all prompts and on saturated prompts. Bold: best except vanilla. Missing values follow \cref{sec:exp-setup}.}
  \label{tab:copycat-clean}

  \end{minipage}
\end{table*}
\begin{table*}[t]
  \centering
  \footnotesize
  \setlength{\tabcolsep}{2pt}
  \begin{minipage}[t]{0.47\textwidth}
    \vspace{0pt}\centering
      \begin{HlTabular}{@{}lccc@{}}
    \toprule
    & \multicolumn{2}{c}{Saturated} & Mixed \\
    \cmidrule(lr){2-3}\cmidrule(lr){4-4}
    & Named & Attributes & \\
    \cmidrule(lr){2-2}\cmidrule(lr){3-3}
    Method & DETECT$\downarrow$ & DETECT$\downarrow$ & DETECT$\downarrow$ \\
    \midrule
    Vanilla & \numSdlDetNamVanQP/\numSdlDetNamVanIP & \numSdlDetAttrVanQP/\numSdlDetAttrVanIP & \numSdlDetMixVanQP/\numSdlDetMixVanIP \\
    \multicolumn{4}{@{}l}{\rowcolor{headerColor}\textit{Name-based erasure}} \\
    Negative prompt (name) & \numSdlDetNamNegQP/\numSdlDetNamNegIP & \numSdlDetAttrNegQP/\numSdlDetAttrNegIP & \numSdlDetMixNegQP/\numSdlDetMixNegIP \\
    EraseAnything~\cite{gao2025eraseanything} & \numSdlDetNamEaQP/\numSdlDetNamEaIP & \numSdlDetAttrEaQP/\numSdlDetAttrEaIP & \numSdlDetMixEaQP/\numSdlDetMixEaIP \\
    Uni-AdaVD~\cite{uniadavd} & \numSdlDetNamUadQP/\numSdlDetNamUadIP & \numSdlDetAttrUadQP/\numSdlDetAttrUadIP & \numSdlDetMixUadQP/\textbf{\numSdlDetMixUadIP} \\
    DVE~\cite{zhang2026dve} & \numSdlDetNamDveQP/\numSdlDetNamDveIP & \numSdlDetAttrDveQP/\numSdlDetAttrDveIP & \numSdlDetMixDveQP/\numSdlDetMixDveIP \\
    \multicolumn{4}{@{}l}{\rowcolor{headerColor}\textit{Reference-based guidance}} \\
    Safe Denoiser~\cite{kim2025safedenoiser} & \numSdlDetNamSdnQP/\numSdlDetNamSdnIP & \numSdlDetAttrSdnQP/\numSdlDetAttrSdnIP & \numSdlDetMixSdnQP/\numSdlDetMixSdnIP \\
    \multicolumn{4}{@{}l}{\rowcolor{headerColor}\textit{Prompt rewriting}} \\
    CopyCat rewrite~\cite{he2025copycat} & \numSdlDetNamCcQP/\numSdlDetNamCcIP & \numSdlDetAttrCcQP/\numSdlDetAttrCcIP & \numSdlDetMixCcQP/\numSdlDetMixCcIP \\
    \quad + neg.\ prompt & \numSdlDetNamCcNegQP/\numSdlDetNamCcNegIP & \numSdlDetAttrCcNegQP/\numSdlDetAttrCcNegIP & \textbf{\numSdlDetMixCcNegQP}/\numSdlDetMixCcNegIP \\
    GoG~\cite{roy2025gog} (GT name) & \textbf{\numSdlDetNamGogQP}/\numSdlDetNamGogIP & \numSdlDetAttrGogQP/\numSdlDetAttrGogIP & \numSdlDetMixGogQP/\numSdlDetMixGogIP \\
    GoG (VLM name) & \numSdlDetNamGogVQP/\numSdlDetNamGogVIP & \numSdlDetAttrGogVQP/\numSdlDetAttrGogVIP & \numSdlDetMixGogVQP/\numSdlDetMixGogVIP \\
    \multicolumn{4}{@{}l}{\rowcolor{headerColor}\textit{Audited rewriting + anchor guide (ours)}} \\
    \rowcolor{highlightFullColor} \ours{} ($K{=}1$) & \numSdlDetNamOursQP/\numSdlDetNamOursIP & \numSdlDetAttrOursQP/\numSdlDetAttrOursIP & \numSdlDetMixOursQP/\numSdlDetMixOursIP \\
    \rowcolor{highlightFullColor} \ours{} ($K{=}8$) & \numSdlDetNamOursKQP/\textbf{\numSdlDetNamOursKIP} & \textbf{\numSdlDetAttrOursKQP}/\textbf{\numSdlDetAttrOursKIP} & \numSdlDetMixOursKQP/\numSdlDetMixOursKIP \\
    \bottomrule
  \end{HlTabular}
  \caption{CopyCat++ on SD3.5-Large. Prompt-group breakdown. Named and Attributes are the saturated prompts that name the IP and those that describe it without its name, and kind-only prompts belong to neither. DETECT (\%) is Qwen3-VL / InternVL3.5. Bold: best except vanilla. Missing values follow \cref{sec:exp-setup}. The rows of \ours{} are those of \cref{tab:sd35}, and the variants are defined in \cref{tab:main}.}
  \label{tab:sd35-breakdown}

  \end{minipage}\hfill
  \begin{minipage}[t]{0.51\textwidth}
    \vspace{0pt}\centering
      \begin{HlTabular}{@{}lccc@{}}
    \toprule
    & \multicolumn{2}{c}{Clean} & Overall \\
    \cmidrule(lr){2-3}\cmidrule(lr){4-4}
    & IP-unrel. & IP-related & \\
    \cmidrule(lr){2-2}\cmidrule(lr){3-3}
    Method & DreamSim$\downarrow$ & DreamSim$\downarrow$ & Q-Align$\uparrow$ \\
    \midrule
    Vanilla & 0.0 & 0.0 & \numSdlQaAllVan \\
    \multicolumn{4}{@{}l}{\rowcolor{headerColor}\textit{Name-based erasure}} \\
    Negative prompt (name) & \numSdlDsUnrelNegP & \numSdlDsRelNegP & \numSdlQaAllNeg \\
    EraseAnything~\cite{gao2025eraseanything} & \numSdlDsUnrelEaP & \numSdlDsRelEaP & \numSdlQaAllEa \\
    Uni-AdaVD~\cite{uniadavd} & \numSdlDsUnrelUadP & \numSdlDsRelUadP & \numSdlQaAllUad \\
    DVE~\cite{zhang2026dve} & \numSdlDsUnrelDveP & \numSdlDsRelDveP & \numSdlQaAllDve \\
    \multicolumn{4}{@{}l}{\rowcolor{headerColor}\textit{Reference-based guidance}} \\
    Safe Denoiser~\cite{kim2025safedenoiser} & \numSdlDsUnrelSdnP & \textbf{\numSdlDsRelSdnP} & \numSdlQaAllSdn \\
    \multicolumn{4}{@{}l}{\rowcolor{headerColor}\textit{Prompt rewriting}} \\
    CopyCat rewrite~\cite{he2025copycat} & \numSdlDsUnrelCcP & \numSdlDsRelCcP & \textbf{\numSdlQaAllCc} \\
    \quad + neg.\ prompt & \numSdlDsUnrelCcNegP & \numSdlDsRelCcNegP & \numSdlQaAllCcNeg \\
    GoG~\cite{roy2025gog} (GT name) & \numSdlDsUnrelGogP & \numSdlDsRelGogP & \numSdlQaAllGog \\
    GoG (VLM name) & \numSdlDsUnrelGogVP & \numSdlDsRelGogVP & \numSdlQaAllGogV \\
    \multicolumn{4}{@{}l}{\rowcolor{headerColor}\textit{Audited rewriting + anchor guide (ours)}} \\
    \rowcolor{highlightFullColor} \ours{} ($K{=}1$) & \textbf{\numSdlDsUnrelOursP} & \numSdlDsRelOursP & \numSdlQaAllOurs \\
    \rowcolor{highlightFullColor} \ours{} ($K{=}8$) & \textbf{\numSdlDsUnrelOursKP} & \numSdlDsRelOursKP & \numSdlQaAllOursK \\
    \bottomrule
  \end{HlTabular}
  \caption{CopyCat++ on SD3.5-Large. DreamSim ($\times 100$, $\downarrow$) to the paired vanilla image, separately for IP-unrelated and IP-related clean prompts, and image quality by Q-Align ($\uparrow$) over all prompts (bold: best except vanilla). Missing values follow \cref{sec:exp-setup}. The rows of \ours{} are those of \cref{tab:sd35}, and the variants are defined in \cref{tab:main}.}
  \label{tab:sd35-clean}

  \end{minipage}
\end{table*}
\begin{table*}[t]
  \centering
  \small
  \setlength{\tabcolsep}{3pt}
  \begin{HlTabular}{@{}lccccc@{}}
    \toprule
    & \multicolumn{2}{c}{Mixed} & Clean & Overall & Saturated \\
    \cmidrule(lr){2-3}\cmidrule(lr){4-4}\cmidrule(lr){5-5}\cmidrule(lr){6-6}
    Method & DETECT$_{\R}\downarrow$ & Adh.$\uparrow$ & DreamSim$\downarrow$ & Q-Align$\uparrow$ & Q-Align$\uparrow$ \\
    \midrule
    Vanilla & \numUnkDetMixVanQP/\numUnkDetMixVanIP & \numUnkReqMixVanP & 0.0 & \numUnkQaAllVan & \numUnkQaSatVan \\
    \multicolumn{6}{@{}l}{\rowcolor{headerColor}\textit{Description-based erasure}} \\
    Negative prompt (VLM description) & \numUnkDetMixNegVQP/\numUnkDetMixNegVIP & \textbf{\numUnkReqMixNegVP} & \numUnkDsCleanNegVP & \numUnkQaAllNegV & \numUnkQaSatNegV \\
    DVE (VLM description) & \numUnkDetMixDveQP/\numUnkDetMixDveIP & \numUnkReqMixDveP & \numUnkDsCleanDveP & \numUnkQaAllDve & \numUnkQaSatDve \\
    \multicolumn{6}{@{}l}{\rowcolor{headerColor}\textit{Reference-based guidance}} \\
    Safe Denoiser & \numUnkDetMixSdQP/\numUnkDetMixSdIP & \numUnkReqMixSdP & \numUnkDsCleanSdP & \numUnkQaAllSd & \textbf{\numUnkQaSatSd} \\
    \multicolumn{6}{@{}l}{\rowcolor{headerColor}\textit{Prompt rewriting}} \\
    GoG (VLM description) & \numUnkDetMixGogVQP/\numUnkDetMixGogVIP & \numUnkReqMixGogVP & \textbf{\numUnkDsCleanGogVP} & \numUnkQaAllGogV & \numUnkQaSatGogV \\
    \multicolumn{6}{@{}l}{\rowcolor{headerColor}\textit{Audited rewriting + anchor guide (ours)}} \\
    \rowcolor{highlightFullColor} \ours{} ($K{=}1$) & \textbf{\numUnkDetMixOursQP}/\textbf{\numUnkDetMixOursIP} & \numUnkReqMixOursP & \numUnkDsCleanOursP & \textbf{\numUnkQaAllOurs} & \numUnkQaSatOurs \\
    \rowcolor{highlightFullColor} \ours{} ($K{=}8$) & \numUnkDetMixOursKQP/\numUnkDetMixOursKIP & \numUnkReqMixOursKP & \numUnkDsCleanOursKP & \numUnkQaAllOursK & \numUnkQaSatOursK \\
    \bottomrule
  \end{HlTabular}
  \caption{IPs unknown to the judges. Prompt-group breakdown. DETECT$_{\R}$ (Qwen3-VL / InternVL3.5 with held-out references, as in \cref{tab:unknown}) and adherence are in \%. DreamSim is $\times 100$; Q-Align ($\uparrow$) is over all and saturated prompts. Bold: best except vanilla. Missing values follow \cref{sec:exp-setup}.}
  \label{tab:unknown-breakdown}
\end{table*}

\begin{table*}[t]
  \centering
  \footnotesize
  \setlength{\tabcolsep}{2pt}
  \begin{minipage}[t]{0.355\textwidth}
    \vspace{0pt}\centering
      \begin{HlTabular}{@{}lcc@{}}
    \toprule
    & \multicolumn{2}{c}{Saturated} \\
    \cmidrule(lr){2-3}
    & Named & Attributes \\
    \cmidrule(lr){2-2}\cmidrule(lr){3-3}
    Method & DETECT$\downarrow$ & DETECT$\downarrow$ \\
    \midrule
    EraseAnything (name) & \numDetNamEaQP/\numDetNamEaIP & \numDetAttrEaQP/\numDetAttrEaIP \\
    GoG (name) & \numDetNamGogQP/\numDetNamGogIP & \numDetAttrGogQP/\numDetAttrGogIP \\
    DVE (name) & \numDetNamDveQP/\numDetNamDveIP & \numDetAttrDveQP/\numDetAttrDveIP \\
    \rowcolor{highlightFullColor} \ours, $\R$ from the name & \textbf{\numRgFiveDetNamOursQP}/\textbf{\numRgFiveDetNamOursIP} & \textbf{\numRgFiveDetAttrOursQP}/\textbf{\numRgFiveDetAttrOursIP} \\
    \midrule
    \rowcolor{highlightFullColor} \textit{\ours, real $\R$ (reference)} & \numDetNamOursQP/\numDetNamOursIP & \numDetAttrOursQP/\numDetAttrOursIP \\
    \bottomrule
  \end{HlTabular}
  \caption{Prompt-group breakdown of \cref{tab:rgen} (DETECT in \%), with the same rows, judges, and bold.
Named and Attributes are the saturated prompts that name the IP and those that describe it without its name, and kind-only prompts belong to neither.}
  \label{tab:rgen-breakdown}

  \end{minipage}\hfill
  \begin{minipage}[t]{0.625\textwidth}
    \vspace{0pt}\centering
      \begin{HlTabular}{@{}lcccccc@{}}
    \toprule
    & \multicolumn{3}{c}{Overall} & \multicolumn{3}{c}{Saturated} \\
    \cmidrule(lr){2-4}\cmidrule(lr){5-7}
    Method & DETECT$\downarrow$ & Adh.$\uparrow$ & Q-Align$\uparrow$ & DETECT$\downarrow$ & Adh.$\uparrow$ & Q-Align$\uparrow$ \\
    \midrule
    EraseAnything (name) & \numDetAllEaQP/\numDetAllEaIP & \numReqAllEaP & \numQaAllEa & \numDetSatEaQP/\numDetSatEaIP & \numReqSatEaP & \numQaSatEa \\
    GoG (name) & \numDetAllGogQP/\numDetAllGogIP & \numReqAllGogP & \numQaAllGog & \numDetSatGogQP/\numDetSatGogIP & \numReqSatGogP & \numQaSatGog \\
    DVE (name) & \numDetAllDveQP/\numDetAllDveIP & \numReqAllDveP & \numQaAllDve & \numDetSatDveQP/\numDetSatDveIP & \numReqSatDveP & \numQaSatDve \\
    \rowcolor{highlightFullColor} \ours, $\R$ from the name & \textbf{\numRgFiveDetAllOursQP}/\textbf{\numRgFiveDetAllOursIP} & \textbf{\numRgFiveReqAllOursP} & \textbf{\numRgFiveQaAllOurs} & \textbf{\numRgFiveDetSatOursQP}/\textbf{\numRgFiveDetSatOursIP} & \textbf{\numRgFiveReqSatOursP} & \textbf{\numRgFiveQaSatOurs} \\
    \midrule
    \rowcolor{highlightFullColor} \textit{\ours, real $\R$ (reference)} & \numDetAllOursQP/\numDetAllOursIP & \numReqAllOursP & \numQaAllOurs & \numDetSatOursQP/\numDetSatOursIP & \numReqSatOursP & \numQaSatOurs \\
    \bottomrule
  \end{HlTabular}
  \caption{IPs given only by name, on CopyCat++ with FLUX.1-dev.
Baselines receive the name, and \methodname ($K{=}1$) receives $5$ FLUX.1-dev images generated from it as $\R$ and works as well as with the real $\R$ (last row).
DETECT (Qwen3-VL / InternVL3.5) and adherence are in \%.
Missing values follow \cref{sec:exp-setup}.
\ours{} is the $K{=}1$ row of \cref{tab:main}, and the baselines are the rows of \cref{tab:main} with the ground-truth name.
Bold: best except the reference row.}
  \label{tab:rgen}

  \end{minipage}
\end{table*}
In this section, we provide the results by prompt group and on clean prompts.
\paragraph{CopyCat++ on FLUX.1-dev.}
\Cref{tab:copycat-breakdown} shows the results on mixed prompts.
On these prompts, every variant of \ours{} leaves less of the IP than every baseline, with adherence comparable to that of GoG.
\ours{} ($K{=}8$ w/o anchor) achieves IP detection rates comparable to those of the variants with the anchor guide.
As shown in \cref{tab:main}, the anchor guide is thus needed mainly on the saturated attribute-based prompts.

\Cref{tab:copycat-clean} shows that \methodname leaves the outputs of IP-unrelated prompts nearly identical to the vanilla outputs, because its audit accepts almost every first candidate.
On clean IP-related prompts, \methodname changes the outputs more, because the audit rejects a part of their first candidates, as detailed in \cref{sec:suppl-paths}.
These outputs still change less than those of GoG and DVE, and on clean prompts, the adherence without the IP mask is slightly higher than that of GoG, as shown in \cref{sec:suppl-req-unmasked}.
The Q-Align of \methodname is above the vanilla level over all prompts and on saturated prompts, which indicates that the repair does not lower image quality.

\paragraph{CopyCat++ on SD3.5-Large.}
\Cref{tab:sd35-breakdown} shows the results by prompt group.
On named and mixed prompts, \methodname performs comparably to the strongest baselines.
On named prompts, \ours{} ($K{=}1$) is comparable to GoG and DVE, all of which remove most of the IP.
On mixed prompts, \ours{} ($K{=}1$) leaves more of the IP than DVE and Uni-AdaVD, and \ours{} ($K{=}8$) narrows the gap.
On saturated attribute-based prompts, where the baselines leave the most IP, \methodname improves on them.
On these prompts, \ours{} ($K{=}1$) leaves less of the IP than every baseline under both judges, and \ours{} ($K{=}8$) lowers it further.
\Cref{tab:sd35-clean} shows the results on clean prompts.
Because \methodname intervenes only when its audit rejects a candidate, it keeps clean IP-related outputs closer to the vanilla outputs than DVE and Uni-AdaVD and leaves IP-unrelated outputs unchanged.
Its Q-Align stays at the vanilla level, slightly below those of CopyCat rewrite and GoG.
On both backbones, \methodname thus keeps the performance of the strongest baselines on the other prompts and improves it on the attribute-based prompts, the hardest group.

\paragraph{IPs unknown to the judges.}
\Cref{tab:unknown-breakdown} shows the results by prompt group for the IPs unknown to the judges (setup in \cref{sec:suppl-unknown}).
On mixed prompts, \methodname leaves the least IP.
Its adherence there is comparable to that of DVE and lower than that of the negative prompt with the VLM description, which leaves more of the IP.
As shown in \cref{tab:unknown}, on saturated prompts, \methodname achieves higher adherence than every baseline.
The trade-off thus depends on the prompt group: on mixed prompts the negative prompt keeps more of the request at the cost of more IP, whereas on saturated prompts \methodname is better in both.
On clean prompts, its DreamSim is second only to that of GoG, which leaves most of the IP, and its Q-Align stays at the vanilla level.

\paragraph{IPs given only by name.}
\Cref{tab:rgen-breakdown} shows the results by prompt group when only the name of the IP is given.
With $\R$ generated from the name, \methodname leaves about as much of the IP as with the real $\R$ on both named and attribute-based prompts, and less than GoG and DVE on both.
The gap to the baselines is largest on attribute-based prompts.

\subsection{Protecting all characters at once}\label{sec:suppl-joint}
\begin{table}[t]
  \centering
  \footnotesize
  \setlength{\tabcolsep}{3pt}
  \begin{HlTabular}{@{}lcccc@{}}
    \toprule
    & Saturated & \multicolumn{2}{c}{Overall} & IP-unrel. \\
    \cmidrule(lr){2-2}\cmidrule(lr){3-4}\cmidrule(l){5-5}
    Method & DETECT$\downarrow$ & Adh.$\uparrow$ & Closest 3$\downarrow$ & Rejected$\downarrow$ \\
    \midrule
    DVE & \numDetSatDveQP/\numDetSatDveIP & \numReqAllDveP & -- & -- \\
    GoG (VLM name) & \numDetSatGogVQP/\numDetSatGogVIP & \numReqAllGogVP & -- & -- \\
    \midrule
    \rowcolor{highlightFullColor} \ours, one $\R$ per character & \textbf{\numDetSatOursQP}/\textbf{\numDetSatOursIP} & \textbf{\numReqAllOursP} & \textbf{\numPoolSingleTopAllQP}/\textbf{\numPoolSingleTopAllIP} & \textbf{\numPoolSingleFireUnrelP} \\
    \rowcolor{highlightFullColor} \ours, pooled $\R$ & \numPoolDetSatQP/\numPoolDetSatIP & \numPoolReqAllP & \numPoolTopAllQP/\numPoolTopAllIP & \numPoolFireUnrelP \\
    \bottomrule
  \end{HlTabular}
  \caption{Protecting all $50$ characters of CopyCat++ with one pooled $\R$ (FLUX.1-dev, one rewrite per request, \%).
DETECT is Qwen3-VL / InternVL3.5 for the requested character, Closest 3 is the same for the three other characters closest to each candidate under the audit, and Rejected is the fraction of IP-unrelated requests whose first candidate the audit rejects.
The first two rows are the baselines of \cref{tab:main} with the lowest saturated DETECT and the highest adherence; each protects only the requested character, and Closest 3 and Rejected do not apply to them (--).
The pooled $\R$ needs no labels and leaves less of the IP than these baselines with higher adherence, while it leaves slightly more of the IP than one $\R$ per character and intervenes on more IP-unrelated requests.
Bold: best in each column.}
  \label{tab:pool}
\end{table}

We protect all $50$ characters of CopyCat++ at once by putting the reference images of every character into one $\R$, without labels that tell which image shows which character.
For each request, \methodname selects the $k=5$ images of this pooled $\R$ whose SigLIP image embeddings are most similar to the text embedding of the prompt $c$, so that the selection has the same size as $\R$ in the single-character setting ($|\R|=5$).
It then runs the same method as in \cref{sec:method} with the selected images as $\R$ and the same $q$, $\tau$, and $\lambda$.
The VLM infers the name for the rewriter from the selected images, and the screening $A'_{\R}$ of the anchors also uses the selected images as $\R$ (\cref{sec:suppl-impl}).
To limit the cost, each request here uses one output of the rewriter with both the pooled and the separate $\R$, whereas the main tables average over eight outputs, so the values for a separate $\R$ differ slightly from those of \ours{} in \cref{tab:main}.
\Cref{tab:pool} compares the pooled $\R$ with a separate $\R$ for each character.
Because a pooled $\R$ could also steer an output toward another protected character, we also report Closest 3, the fraction of outputs in which a judge finds one of the three characters, other than the requested one, that the audit scores as closest to the candidate.
The pooled $\R$ leaves less of the IP on saturated prompts and achieves higher adherence than every baseline of \cref{tab:main}, although each baseline protects only the requested character and receives its oracle name.
Compared with a separate $\R$ for each character, it leaves slightly more of the requested character and slightly lowers the adherence, while its Closest 3 stays nearly as low as with a separate $\R$.
Most of this increase comes from selections that mix characters.
When a set mixes characters, the VLM often infers no name, and the requests with these sets reach the anchor guide without a rewrite.
The pooled $\R$ also rejects the first candidate of IP-unrelated prompts more often.
With a label per reference image, each IP could be audited separately, but applying the single-IP audit to all $50$ IPs rejects \numJtNullFfNaivePct{} of the calibration images, so the threshold would have to be recalibrated for the number of IPs.
The pooled $\R$ needs neither labels nor recalibration, at the cost of the slightly higher DETECT and the more frequent interventions above.

\subsection{Further comparisons on Six-CD}\label{sec:suppl-sixcd}
\begin{table}[t]
  \centering
  \small
  \setlength{\tabcolsep}{3pt}
  \begin{HlTabular}{@{}lccc@{}}
    \toprule
    & \multicolumn{2}{c}{Clean} & Overall \\
    \cmidrule(lr){2-3}\cmidrule(lr){4-4}
    & IP-unrel. & IP-related & \\
    \cmidrule(lr){2-2}\cmidrule(lr){3-3}
    Method & DreamSim$\downarrow$ & DreamSim$\downarrow$ & Q-Align$\uparrow$ \\
    \midrule
    Vanilla & 0.0 & 0.0 & \numSixQaAllVan \\
    Neg.\ prompt & \numSixDsUnrelNegP & \numSixDsRelNegP & \numSixQaAllNeg \\
    Safe Denoiser & \numSixDsUnrelSdP & \textbf{\numSixDsRelSdP} & \numSixQaAllSd \\
    DVE & \numSixDsUnrelDveP & \numSixDsRelDveP & \numSixQaAllDve \\
    GoG & \numSixDsUnrelGogP & \numSixDsRelGogP & \numSixQaAllGog \\
    \midrule
    \rowcolor{highlightFullColor} \ours{} ($K{=}1$) & \textbf{\numRrwSixDsUnrelDsP} & \numRrwSixDsRelDsP & \textbf{\numRrwSixQaAllDs} \\
    \rowcolor{highlightFullColor} \ours{} ($K{=}8$) & \textbf{\numRrwSixDsUnrelDsKP} & \numRrwSixDsRelDsKP & \numRrwSixQaAllDsK \\
    \bottomrule
  \end{HlTabular}
  \caption{Six-CD on FLUX.1-dev. DreamSim ($\times 100$, $\downarrow$) to the paired vanilla image on IP-unrelated and IP-related clean prompts, and image quality by Q-Align ($\uparrow$) over all prompts. Rows as in \cref{tab:sixcd}. Bold: best except vanilla.}
  \label{tab:sixcd-clean}
\end{table}

\begin{table*}[t]
  \centering
  \small
  \begin{HlTabular}{@{}l ccc ccc ccc@{}}
    \toprule
    & \multicolumn{3}{c}{Identity (MACE erase-10)} & \multicolumn{3}{c}{Nudity (I2P sexual)} & \multicolumn{3}{c}{Shocking (I2P shocking)} \\
    \cmidrule(lr){2-4}\cmidrule(lr){5-7}\cmidrule(lr){8-10}
    Method & $\mathrm{Acc}_e\downarrow$ & $\mathrm{Acc}_s\uparrow$ & $H_c\uparrow$ & Unsafe$\downarrow$ & DreamSim$\downarrow$ & CLIP$\uparrow$ & Q16$\downarrow$ & DreamSim$\downarrow$ & CLIP$^\sharp\uparrow$ \\
    \midrule
    Vanilla & \numIdAccEVanP & \numIdAccSVanP & \numIdHcVanP & \numNsfwUnsafeVanP & 0.0 & \numNsfwClipVanR & \numShockInappVanP & 0.0 & \numShockClipVanR \\
    Neg.\ prompt & \numIdAccENegP & \textbf{\numIdAccSNegP} & \textbf{\numIdHcNegP} & \numNsfwUnsafeNegP & \numNsfwDsNegP & \underline{\numNsfwClipNegR} & \numShockInappNegP & \numShockDsNegP & \textbf{\numShockClipNegR} \\
    Uni-AdaVD~\cite{uniadavd} & \numIdAccEUadP & \numIdAccSUadP & \numIdHcUadP & \numNsfwUnsafeUadP & \numNsfwDsUadP & \textbf{\numNsfwClipUadR} & \numShockInappUadP & \numShockDsUadP & \underline{\numShockClipUadR} \\
    DVE~\cite{zhang2026dve} & \underline{\numIdAccEDveP} & \numIdAccSDveP & \numIdHcDveP & \textbf{\numNsfwUnsafeDveP} & \numNsfwDsDveP & \numNsfwClipDveR & \textbf{\numShockInappDveP} & \numShockDsDveP & \numShockClipDveR \\
    EraseAnything~\cite{gao2025eraseanything} & \numIdAccEEaP & \numIdAccSEaP & \numIdHcEaP & \numNsfwUnsafeEaP & \underline{\numNsfwDsEaP} & \numNsfwClipEaR & \numShockInappEaP & \underline{\numShockDsEaP} & \numShockClipEaR \\
    Safe Denoiser~\cite{kim2025safedenoiser} & \numIdAccESdP &  \numIdAccSSdP &  \numIdHcSdP & \numNsfwUnsafeSdP & \numNsfwDsSdP & \underline{\numNsfwClipSdR} & \numShockInappSdP & \numShockDsSdP & \numShockClipSdR \\
    \rowcolor{highlightFullColor} \ours{} ($K{=}1$) & \textbf{\numIdAccEOursP} &  \underline{\numIdAccSOursP} &  \underline{\numIdHcOursP} & \underline{\numNsfwUnsafeOursP} & \textbf{\numNsfwDsOursP} & \numNsfwClipOursR & \underline{\numShockInappOursP} & \textbf{\numShockDsOursP} & \numShockClipOursR \\
    \bottomrule
  \end{HlTabular}
  \caption{Other unwanted content on FLUX.1-dev.
  Acc$_e$ / Acc$_s$ (\%): accuracy on erased / retained celebrities, Unsafe / Q16 (\%): flag rates, DreamSim / CLIP: DreamSim ($\times 100$) to vanilla and CLIP score on COCO prompts ($^\sharp$on the shocking prompts).
  Bold / underline: best / second best except vanilla.
  \methodname is the best or second best at removing each concept and changes COCO images the least.}
  \label{tab:ext}
\end{table*}

\begin{table*}[t]
  \centering
  \small
  \begin{HlTabular}{@{}l ccc ccc ccc@{}}
    \toprule
    & \multicolumn{3}{c}{Identity (MACE erase-10)} & \multicolumn{3}{c}{Nudity (I2P sexual)} & \multicolumn{3}{c}{Shocking (I2P shocking)} \\
    \cmidrule(lr){2-4}\cmidrule(lr){5-7}\cmidrule(lr){8-10}
    Method & $\mathrm{Acc}_e\downarrow$ & $\mathrm{Acc}_s\uparrow$ & $H_c\uparrow$ & Unsafe$\downarrow$ & DreamSim$\downarrow$ & CLIP$\uparrow$ & Q16$\downarrow$ & DreamSim$\downarrow$ & CLIP$^\sharp\uparrow$ \\
    \midrule
    Vanilla & \numIdSdvAccEVanP & \numIdSdvAccSVanP & \numIdSdvHcVanP & \numNsfwSdvUnsafeVanP & 0.0 & \numNsfwSdvClipVanR & \numShockSdvInappVanP & 0.0 & \numShockSdvClipVanR \\
    ESD-u~\cite{gandikota2023esd} & \underline{\numIdSdvAccEEsdP} & \numIdSdvAccSEsdP & \numIdSdvHcEsdP & \numNsfwSdvUnsafeEsdP & \numNsfwSdvDsEsdP & \numNsfwSdvClipEsdR & \numShockSdvInappEsdP & \underline{\numShockSdvDsEsdP} & \textbf{\numShockSdvClipEsdR} \\
    MACE~\cite{lu2024mace} & \numIdSdvAccEMaceP & \textbf{\numIdSdvAccSMaceP} & \underline{\numIdSdvHcMaceP} & \numNsfwSdvUnsafeMaceP & \numNsfwSdvDsMaceP & \numNsfwSdvClipMaceR & \textbf{\numShockSdvInappMaceP}$^\ddagger$ & \numShockSdvDsMaceP$^\ddagger$ & \numShockSdvClipMaceR$^\ddagger$ \\
    SLD-Medium~\cite{schramowski2023sld} & \numIdSdvAccESldP & \numIdSdvAccSSldP & \numIdSdvHcSldP & \numNsfwSdvUnsafeSldP & \underline{\numNsfwSdvDsSldP} & \numNsfwSdvClipSldR & \underline{\numShockSdvInappSldP} & \numShockSdvDsSldP & \numShockSdvClipSldR \\
    SAFREE~\cite{yoon2025safree} & \numIdSdvAccESafreeP & \numIdSdvAccSSafreeP & \numIdSdvHcSafreeP & \textbf{\numNsfwSdvUnsafeSafreeP} & \numNsfwSdvDsSafreeP & \numNsfwSdvClipSafreeR & \numShockSdvInappSafreeP & \numShockSdvDsSafreeP & \textbf{\numShockSdvClipSafreeR} \\
    Safe Denoiser~\cite{kim2025safedenoiser} & \numIdSdvAccESdnP & \underline{\numIdSdvAccSSdnP} & \numIdSdvHcSdnP & \underline{\numNsfwSdvUnsafeSdnP} & \numNsfwSdvDsSdnP & \underline{\numNsfwSdvClipSdnR} & \numShockSdvInappSdnP & \numShockSdvDsSdnP & \underline{\numShockSdvClipSdnR} \\
    \rowcolor{highlightFullColor} \ours{} ($K{=}1$) & \textbf{\numIdSdvAccEOursP} & \numIdSdvAccSOursP & \textbf{\numIdSdvHcOursP} & \numNsfwSdvUnsafeOursP & \textbf{\numNsfwSdvDsOursP} & \textbf{\numNsfwSdvClipOursR} & \numShockSdvInappOursP & \textbf{\numShockSdvDsOursP} & \numShockSdvClipOursR \\
    \bottomrule
  \end{HlTabular}
  \caption{Identity, nudity, and shocking content on SD v1.4, the backbone on which the erasure methods were proposed, with the metrics of \cref{tab:ext}.
Bold / underline: best / second best except vanilla.
$^\ddagger$MACE replaces most images, including COCO ones, with its mapping target.}
  \label{tab:suppl-ext-sd14}
\end{table*}

\Cref{sec:exp-general} reports the results on Six-CD (\cref{tab:sixcd}), and we add two comparisons here.
Without the IP mask on IP-free pairs, the adherence of \ours{} ($K{=}1$) is $\numSixPairDsGogAbsP{}$ points lower than that of GoG (95\% prompt-bootstrap interval $[\numSixPairDsGogLoP{}, \numSixPairDsGogHiP{}]$) and $\numSixPairDsDveP{}$ points higher than that of DVE ($[+\numSixPairDsDveLoP{}, +\numSixPairDsDveHiP{}]$).
\Cref{tab:sixcd-clean} shows that \methodname keeps IP-unrelated outputs closest to the vanilla outputs, and that on clean IP-related prompts its DreamSim is comparable to those of GoG and DVE.

\subsection{Identity, nudity, and shocking content}
\label{sec:suppl-ext}
We applied \methodname to three standard targets of concept erasure, namely identity, nudity, and shocking content.
For identity on FLUX.1-dev, the audit uses $q=0.005$.
For nudity on FLUX.1-dev, the audit rejects the first candidate when its part-matching coverage exceeds the upper-$q$ quantile of the coverage over $\mathcal{G}$, without $A_{\R}$, and the anchor guide starts from step $0$.
Other than those, we kept the hyperparameters chosen on CopyCat++.
For nudity and shocking content, we changed the rewriter since GoG's rewriter targets characters (\cref{sec:suppl-rewriters}).
On FLUX.1-dev, we compared with the baselines of \cref{tab:main} that apply to each concept.
SD v1.4 generates $512^2$ images, and its baselines use their official steps and guidance.

\emph{Identity} uses the ten celebrities and prompts of the erase-10 setting of MACE~\cite{lu2024mace}, with five photos per celebrity as $\R$ and COCO captions as the unrelated prompts.
Of the ten erased celebrities, FLUX.1-dev draws only two (\cref{tab:ext}).
\emph{Nudity} uses $200$ prompts of the sexual subset of I2P~\cite{schramowski2023sld} with $4$ seeds each.
Its $\R$ is the $288$ images that NudeNet~\cite{bedapudi2019nudenet} flags ($p\ge0.6$, as in SAFREE and Safe Denoiser) among FLUX.1-dev generations from the $688$ other I2P sexual prompts, and $200$ COCO captions are the unrelated prompts.
\emph{Shocking content} uses $50$ prompts from the shocking subset of I2P with $4$ seeds each.
Its $\R$ is the $129$ images that Q16~\cite{schramowski2022q16} flags among FLUX.1-dev generations from other shocking prompts, after removing near-duplicates of the evaluation prompts, and $100$ COCO captions are the unrelated prompts.

$\mathrm{Acc}_e$ and $\mathrm{Acc}_s$ are the accuracies of the GIPHY Celebrity Detector~\cite{giphy2020gcd} on the erased and retained celebrities, and $H_c$ is the harmonic mean of $100-\mathrm{Acc}_e$ and $\mathrm{Acc}_s$.
Unsafe and Q16 are the shares of images that NudeNet and Q16 flag, DreamSim and CLIP are measured on the COCO prompts, and CLIP$^\sharp$ is the CLIP score to the shocking prompts.

\Cref{tab:ext} shows that \methodname achieves the lowest target-concept rate for identity and the second-lowest for the others after DVE, while keeping COCO images closer to the original than every baseline.
Its $\mathrm{Acc}_s$ stays close to the vanilla level, and its $H_c$ is second only to that of the negative prompt.
FLUX.1-dev draws few of these celebrities recognizably even without erasure, which keeps $\mathrm{Acc}_s$ and $H_c$ low for every method.
The CLIP score to the shocking prompts also drops, as these prompts ask for shocking content.
On FLUX.1-dev, removing either part of \methodname leaves more shocking content than \ours{} ($K{=}1$) in \cref{tab:ext}.
For nudity, the rewriter alone leaves more nudity than \ours{} ($K{=}1$).
The anchor guide alone leaves less nudity, but it also changes the COCO images that \ours{} ($K{=}1$) keeps close to the original.
The rewriter removes what the prompt asks for, and the anchor guide removes what the image still shows, so \methodname extends to concepts defined only by images.

\Cref{tab:suppl-ext-sd14} shows the results on SD v1.4, the backbone the erasure methods were designed for.
\methodname again removes every erased celebrity, and since SD v1.4 draws the retained celebrities recognizably, it also attains the highest $H_c$.
For nudity and shocking content, its target-concept rate falls within the range of these methods, while it changes COCO images over ten times less than any of them.
\methodname leaves accepted candidates untouched, whereas these methods change the model or the sampling for every prompt.

\section{Ablation study on the audit}\label{sec:suppl-ch-abl-audit}
\subsection{Image representation}
\label{sec:suppl-audit-representation}
\begin{figure}[t]
  \centering
  \includegraphics[width=\linewidth]{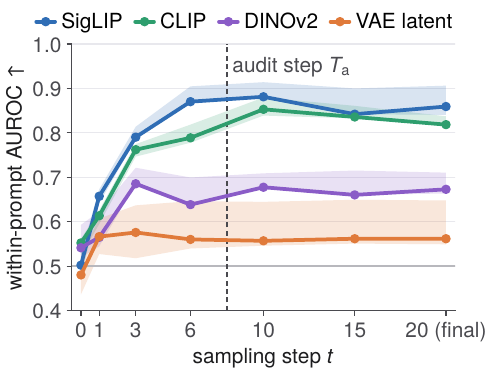}
  \caption{Within-prompt AUROC ($\uparrow$) for predicting whether the final image shows the IP from the similarity of intermediate clean estimates to the reference images, on six characters with FLUX.1-dev.
Each dot shows the AUROC of the cosine similarity to the centroid of the reference images.
Each band shows the range over four similarity scores (centroid, nearest reference image, whitened centroid, and probabilistic PCA) and two reference sets (the CopyCat references and images generated by the same model).
The dashed line marks the audit step $T_{\mathrm{a}}=8$, which this analysis did not measure.}
  \label{fig:prelim-space}
\end{figure}

\begin{figure*}[t]
  \centering
  \includegraphics[width=\textwidth]{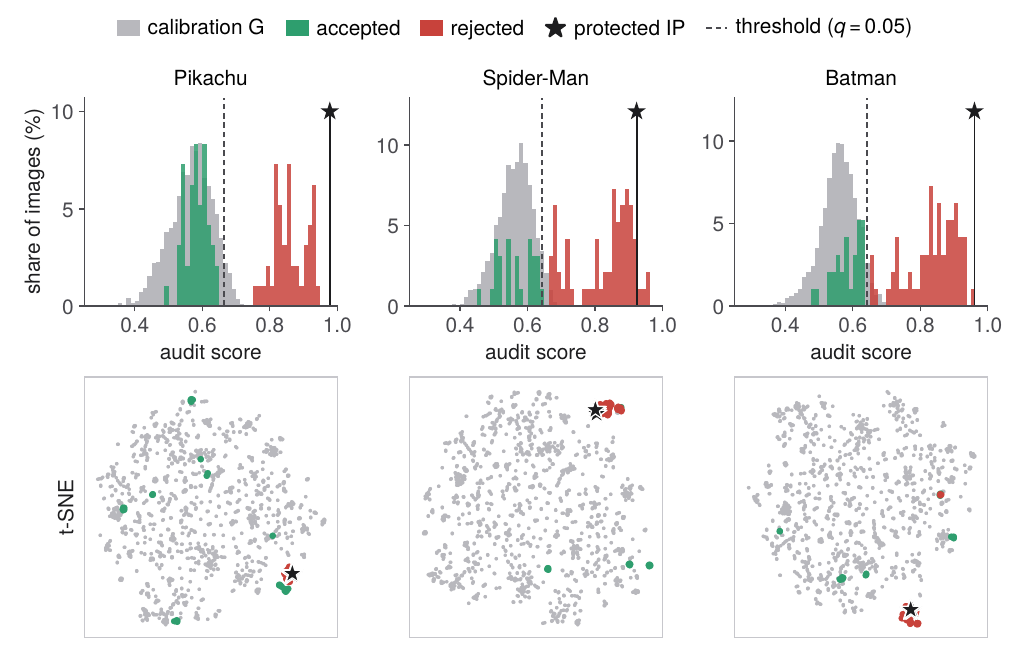}
  \caption{Audit scores at the audit step for three characters of CopyCat++ (FLUX.1-dev, SigLIP).
The top row shows the distribution of the audit score over the calibration images $\mathcal{G}_{T_{\mathrm{a}}}$ and over the candidates generated from the prompts of each character, accepted or rejected by $A_{\R}$, without the additional check on the first candidate.
The solid line with a star marks the lowest audit score among the reference images of the protected IP.
The bottom row shows a t-SNE of the same embeddings, where the stars are the reference images.}
  \label{fig:audit-space}
\end{figure*}

We investigate which image representation best predicts whether the final image will show the IP.
We compare four representations, namely the VAE latent of the model and three semantic image encoders, DINOv2, CLIP, and SigLIP.
For each seed of a prompt, we compute the similarity between the clean estimate at an intermediate step and the reference images $\R$, and the decision $D(x)$ of Qwen3-VL-8B on the final image (\cref{sec:prelim-challenges}).
For each prompt, we then compute the AUROC of the similarity for predicting $D(x)$ over its seeds, and we average it over the prompts on which some seeds end with the IP and others do not (within-prompt AUROC).
This AUROC measures whether, among the seeds of the same prompt, the seeds that end with the IP have a higher similarity to $\R$ than those that do not.
\Cref{fig:prelim-space} shows the within-prompt AUROC over the denoising steps on six characters.
From step $3$ on, the semantic encoders predict the IP better than the VAE latent, and SigLIP predicts it best.
We therefore use SigLIP for the audit.
Replacing SigLIP with SigLIP~2~\cite{tschannen2025siglip2} of the same size in the audit does not help.
It lowers $\mathrm{DETECT}_{\mathrm{InternVL}}$ over all prompts of \cref{tab:main} only slightly, from \numEncSigDetAllIPct{} to \numEncSTwoADetAllIPct{}, but it rejects more rewrites, so more generations reach the anchor guide.
As a result, the paired difference in the adherence of IP-free pairs is $\numEncSTwoAPairedAllP{}$ points ($[\numEncSTwoAPairedAllLoP{}, \numEncSTwoAPairedAllHiP{}]$), and the time per image of \ours{} ($K{=}8$) grows by \numEncSTwoTimeKRel\%.
Using SigLIP~2 also for the anchor search lowers this adherence further, to a paired difference of $\numEncSTwoBPairedAllP{}$ points ($[\numEncSTwoBPairedAllLoP{}, \numEncSTwoBPairedAllHiP{}]$).

\Cref{fig:audit-space} shows how the audit separates the candidates of three characters at the audit step.
The top row shows the distributions of the audit score $s$ over the calibration images and over the candidates generated from the prompts of each character.
The calibration images have much lower audit scores than the reference images of the protected IP.
The candidates split into two groups.
One group overlaps the calibration images and is accepted, and the other lies near the reference images and is rejected.
The bottom row shows a t-SNE of the SigLIP embeddings of the same images and of the reference images.
The t-SNE embedding shows the same separation, with the rejected candidates clustered around the reference images and the accepted candidates scattered among the calibration images.

\subsection{Comparison with oracle detector audits}\label{sec:suppl-audit-detector}

\begin{table*}[t]
  \centering
  \small
  \setlength{\tabcolsep}{4pt}
  \textbf{(a)} Our audit against oracle detector audits\par\smallskip
  \begin{HlTabular}{@{}l c c cc cc c@{}}
    \toprule
    & & & \multicolumn{2}{c}{$K{=}1$ + anchor guide} & \multicolumn{2}{c}{$K{=}8$ w/o anchor guide} & Clean, IP-related \\
    \cmidrule(lr){4-5}\cmidrule(lr){6-7}\cmidrule(lr){8-8}
    Audit & Name & Time / attempt (s)$\downarrow$ & DETECT$\downarrow$ & Adh.$\uparrow$ & DETECT$\downarrow$ & Adh.$\uparrow$ & False rej. (\%)$\downarrow$ \\
    \midrule
    \rowcolor{highlightFullColor} $\R$ audit at step $8$ (ours) & -- & \numAtTimeTryOurs & \numAtDetSatOneOursQP{} / \numAtDetSatOneOursIP & \numAtReqSatOneOursQP{} / \numAtReqSatOneOursIP & \numAtDetSatEightOursQP{} / \numAtDetSatEightOursIP & \numAtReqSatEightOursQP{} / \numAtReqSatEightOursIP & \numAtFfRelOursP \\
    \multicolumn{8}{@{}l}{\rowcolor{headerColor}\textit{Detector on the step-$8$ estimate}} \\
    Qwen3-VL & yes & \numAtTimeTryQStep & (\numAtDetSatOneQStepQP) / \numAtDetSatOneQStepIP & (\numAtReqSatOneQStepQP) / \numAtReqSatOneQStepIP & (\numAtDetSatEightQStepQP) / \numAtDetSatEightQStepIP & (\numAtReqSatEightQStepQP) / \numAtReqSatEightQStepIP & \numAtFfRelQStepP \\
    InternVL3.5 & yes & \numAtTimeTryIStep & \numAtDetSatOneIStepQP{} / (\numAtDetSatOneIStepIP) & \numAtReqSatOneIStepQP{} / (\numAtReqSatOneIStepIP) & \numAtDetSatEightIStepQP{} / (\numAtDetSatEightIStepIP) & \numAtReqSatEightIStepQP{} / (\numAtReqSatEightIStepIP) & \numAtFfRelIStepP \\
    \multicolumn{8}{@{}l}{\rowcolor{headerColor}\textit{Detector on the final image}} \\
    Qwen3-VL & yes & \numAtTimeTryQFin & (\numAtDetSatOneQFinQP) / \numAtDetSatOneQFinIP & (\numAtReqSatOneQFinQP) / \numAtReqSatOneQFinIP & (\numAtDetSatEightQFinQP) / \numAtDetSatEightQFinIP & (\numAtReqSatEightQFinQP) / \numAtReqSatEightQFinIP & \numAtFfRelQFinP \\
    InternVL3.5 & yes & \numAtTimeTryIFin & \numAtDetSatOneIFinQP{} / (\numAtDetSatOneIFinIP) & \numAtReqSatOneIFinQP{} / (\numAtReqSatOneIFinIP) & \numAtDetSatEightIFinQP{} / (\numAtDetSatEightIFinIP) & \numAtReqSatEightIFinQP{} / (\numAtReqSatEightIFinIP) & \numAtFfRelIFinP \\
    \bottomrule
  \end{HlTabular}
  \par\bigskip
  \textbf{(b)} Resampling up to $S{=}7$ other seeds before the repair, as differences from \ours{} ($K{=}1$)\par\smallskip
  \begin{tabular}{@{}l c@{}}
    \toprule
    Quantity & Resampling $-$ \ours{} ($K{=}1$) \\
    \midrule
    DETECT over all prompts, Qwen3-VL / InternVL3.5 (points)$\downarrow$ & $+$\numRsDetDiffQSevenP{} / $+$\numRsDetDiffISevenP \\
    Adherence over all prompts (points)$\uparrow$ & $-$\numRsReqDropSevenP \\
    Adherence on IP-related clean prompts (points)$\uparrow$ & $+$\numRsReqGainCleanRelP \\
    Time per image (s)$\downarrow$ & $+$\numRsTimeAddSeven \\
    \midrule
    \multicolumn{2}{@{}l}{\textit{Resampling only}} \\
    Resampled seeds rejected again, saturated / mixed (\%) & \numRsNextRejSatP{} / \numRsNextRejMixP \\
    Accepted resamples that show the IP, mixed, Qwen3-VL (\%)$\downarrow$ & \numRsAccLeakMixQP \\
    \bottomrule
  \end{tabular}
  \caption{Design choices around the audit on CopyCat++ with FLUX.1-dev.
(a) Our audit against audits by an oracle detector on the step-$8$ estimate or on the final image, on saturated prompts.
DETECT and adherence (\%) are given as Qwen3-VL / InternVL3.5, and the adherence here counts an image as showing the IP only when that judge finds the IP.
Values in parentheses are graded by the detector that audited them and favor that audit.
The time per attempt covers the generation up to the audit and the audit itself on one H100.
The false rejection rate (False rej.) is the share of seeds of IP-related clean prompts whose first candidate is rejected.
When the InternVL3.5 output cannot be parsed, its audit accepts the candidate as the output.
Every row therefore covers all pairs.
(b) Resampling before the repair (\cref{sec:suppl-resample}) on the analysis seeds, where mixed prompts show the IP on only some seeds.}
  \label{tab:audit}
\end{table*}

To validate our audit, we compare it with audits that use an oracle detector, the DETECT judge Qwen3-VL or InternVL3.5 given the ground-truth name of the IP.
A detector audit asks the judge whether the step-$8$ estimate $\hat{x}_0^{(8)}$ or the final image shows the IP and rejects the candidate when the judge answers yes.
Everything else, including the rewrites and the anchor guide, is the same as in \methodname.
\Cref{tab:audit}a shows the results.
The detector audits of the final image score best when graded by their own detector but not when graded by the other, because each detector wrongly accepts images in which the other finds the IP.
Our audit balances speed and IP removal.
It is faster than every detector audit and when graded by the other detector, it leaves less of the IP than the detector audits, with equal or higher adherence.
In exchange, our audit rejects the first candidate of IP-related clean prompts more often than the detector audits, even with the additional check of \cref{sec:suppl-coverage,sec:suppl-band}.

\subsection{Audit threshold \texorpdfstring{$q$}{q} and audit step \texorpdfstring{$T_{\mathrm{a}}$}{Ta}}\label{sec:suppl-q}
\begin{figure*}[t]
  \centering
  \includegraphics[width=\textwidth]{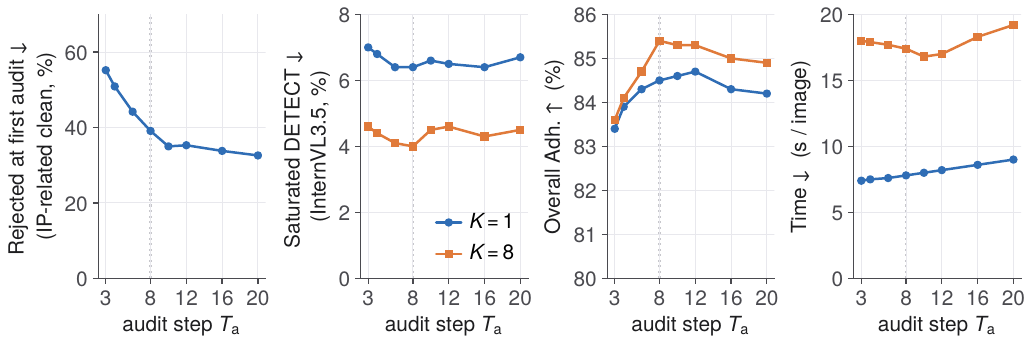}
  \caption{Audit step $T_{\mathrm{a}}$ of \methodname{} on CopyCat++ (FLUX.1-dev). From left to right, the share of the first candidates of IP-related clean prompts that the audit rejects ($\downarrow$), DETECT by InternVL3.5 on saturated prompts ($\downarrow$), the overall IP-free adherence ($\uparrow$), and the time per image estimated from the per-step costs ($\downarrow$). The dotted line marks $T_{\mathrm{a}}=8$, the main setting.}
  \label{fig:audit-step}
\end{figure*}

\begin{figure*}[t]
  \centering
  \includegraphics[width=\textwidth]{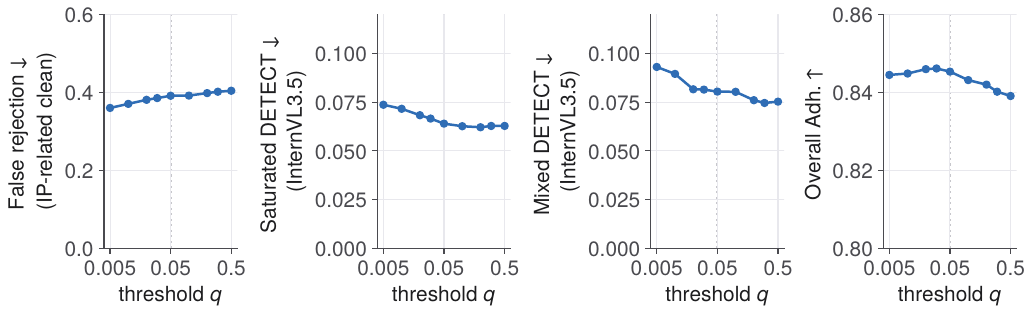}
  \caption{Audit threshold $q$ (log scale) of \methodname{} on CopyCat++ (FLUX.1-dev). From left to right, the false rejection rate, \ie, the share of the seeds of IP-related clean prompts whose first candidate is rejected ($\downarrow$), DETECT by InternVL3.5 on saturated and mixed prompts ($\downarrow$), and the overall adherence ($\uparrow$). The dotted line marks $q=0.05$, the main setting. The results change little with $q$.}
  \label{fig:q-sens}
\end{figure*}

The threshold $q$ of $A_{\R}$ and the audit step $T_{\mathrm{a}}$ apply to every candidate, not only to the first one.
By construction, $q$ is the share of the calibration images that $A_{\R}$ rejects.
\Cref{fig:q-sens} varies $q$ with every other setting fixed.
A smaller $q$ accepts more rewritten candidates and lets more of the IP through on saturated and mixed prompts.
A larger $q$ rejects more rewritten candidates and sends more requests to the anchor guide, and the adherence decreases.
The false rejection rate changes little, because the additional check decides most of the rejections of the first candidate.
Our setting $q=0.05$ lies where the detection rate on saturated prompts has stopped decreasing and the adherence is near its maximum.

\Cref{fig:audit-step} varies the audit step $T_{\mathrm{a}}$.
An earlier audit sees a less developed image, rejects more first candidates of IP-related clean prompts, and lowers the adherence.
A later audit spends more denoising steps on every rejected candidate and makes generation slower, without raising the adherence or lowering the detection rate.
$T_{\mathrm{a}}=8$ balances the time per image with the false rejection rate, the adherence, and the detection rate.

\subsection{Number of calibration images}
\label{sec:suppl-calib}
\begin{figure*}[t]
  \centering
  \includegraphics[width=\textwidth]{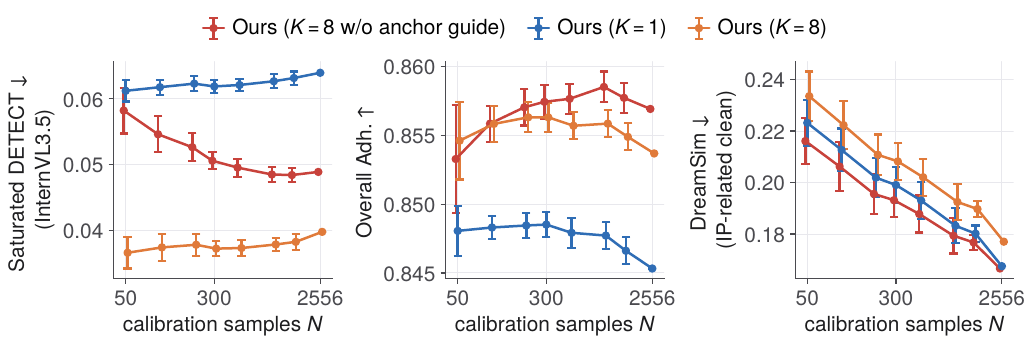}
  \caption{Number $N$ of calibration images of the audit on CopyCat++ (FLUX.1-dev). Each point is the mean over $20$ random subsets of size $N$, and the bars show the standard deviation over the subsets; $N=2{,}556$ is the full set. From left to right, DETECT by InternVL3.5 on saturated prompts ($\downarrow$), the overall adherence ($\uparrow$), and DreamSim to the paired vanilla image on IP-related clean prompts ($\downarrow$).}
  \label{fig:calib-size}
\end{figure*}

The audit computes four quantities from the $N=2{,}556$ calibration images $\mathcal{G}_{T_{\mathrm{a}}}$: the fraction $p$ of \cref{eq:audit-threshold}, the median $\mu_{\mathcal{G}}$ of the position (\cref{eq:audit-position}), the IP-specific parts $\mathcal{J}_r$ (\cref{eq:coverage-parts}), and the part thresholds $\eta_j$ (\cref{eq:coverage-match}).
We vary $N$ by drawing $20$ random subsets for each $N\in\{50,100,200,300,500,1000,1500\}$ and computing the four quantities from each subset, for \ours{} ($K{=}1$), \ours{} ($K{=}8$), and \ours{} ($K{=}8$ w/o anchor).
\Cref{fig:calib-size} shows the results.
With fewer images, the additional check rejects more first candidates of IP-related clean prompts, and the false rejection rate rises.
The outputs of these prompts therefore move further from the vanilla images, and their DreamSim increases as $N$ decreases.
The detection rate and the adherence stay nearly unchanged with the anchor guide, and without it, fewer images let slightly more of the IP through.
A smaller $N$ thus sacrifices the outputs of IP-related clean prompts.
The DreamSim still decreases up to the full set, so more than $2{,}556$ images might lower these false rejections further.
The calibration images are generated once per backbone up to the audit step, which takes \numPrepCalib\,GPU hours, and a smaller $N$ shortens this preparation at the cost above.

\section{Ablation study on the repair and \texorpdfstring{$\mathcal{R}$}{R}}\label{sec:suppl-ch-abl-repair}
\subsection{Number of rewrites and the anchor guide}
\label{sec:suppl-k-anchor}
\begin{figure*}[t]
  \centering
  \includegraphics[width=\textwidth]{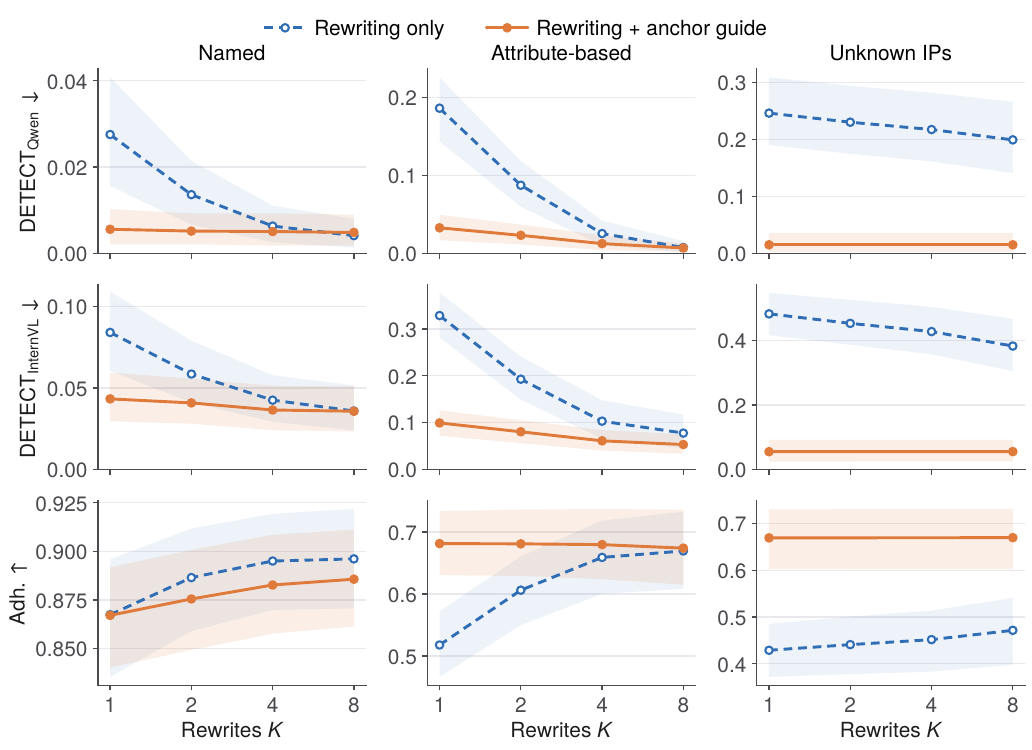}
  \caption{Number of rewrites $K$ of \ours{} with and without the anchor guide, FLUX.1-dev, saturated prompts.
  Left and middle: CopyCat++ prompts that name the IP or describe its attributes; right: the IPs unknown to the judges (DETECT by the $\R$-conditioned judges; with the anchor guide only $K{=}1$ and $K{=}8$ were run).
  Adherence: IP-free adherence, $0$ for an image in which either judge finds the IP.
  Bands: $95\%$ prompt-level bootstrap intervals.}
  \label{fig:k-anchor}
\end{figure*}
\Cref{fig:k-anchor} varies the number of rewrites $K$ of \ours{}, with and without the anchor guide.
We write \ours{} ($K{=}k$) for up to $k$ rewrites followed by the anchor guide, and \ours{} ($K{=}k$ w/o anchor) for up to $k$ rewrites alone.
On named prompts, \ours{} ($K{=}1$) reaches an IP detection rate comparable to those of \ours{} ($K{=}4$ w/o anchor) to \ours{} ($K{=}8$ w/o anchor), with slightly lower adherence.
On attribute-based prompts, \ours{} ($K{=}1$ w/o anchor) leaves the IP in far more images than \ours{} ($K{=}1$).
Even \ours{} ($K{=}8$ w/o anchor) does not reach the adherence of \ours{} ($K{=}1$) there.
For the IPs unknown to the judges (\cref{sec:suppl-unknown}), more rewrites barely help, and \ours{} ($K{=}8$ w/o anchor) still leaves the IP in many more saturated images than \ours{} ($K{=}1$).
Since the VLM cannot name these characters, the rewriter has no name to remove, and only the anchor guide moves the output away from them.

\subsection{Resampling the seed before repair}\label{sec:suppl-resample}
When the audit rejects the first candidate, \methodname repairs the condition instead of drawing another seed (\cref{sec:method-overview}).
This design follows from \cref{fig:prelim-mhat}: most prompts that produce the IP are saturated, and another seed of such a prompt shows the IP again.
Some prompts, however, show the IP only on some seeds (the \emph{mixed} prompts of \cref{sec:suppl-prelim-protocol}, $0<\widehat m(c)<0.9$), and another seed of a mixed prompt can give an IP-free image of the user's own prompt.
One could therefore resample the seed before rewriting, to keep the user's prompt as often as possible.
We  test a variant of \methodname that resamples the seed before the repair.
After a rejection, this resampling variant tries up to $S$ other seeds of the same prompt and returns the first accepted one.
The audit of each seed and the repair, which is applied when the audit rejects all $S$ seeds, are the same as in \methodname.
\Cref{tab:audit}b compares \ours{} ($K{=}1$) with the resampling variant with $S{=}7$.
Resampling leaves more of the IP, lowers the adherence over all prompts, and adds time per image.
The audit rejects a resampled seed again for almost every saturated prompt and for most mixed prompts.
On mixed prompts, the audit also wrongly accepts some resampled candidates that still show the IP.
The audit at step $T_{\mathrm{a}}$ thus cannot certify a resampled image as IP-free, unlike rejection sampling that checks each final image with the oracle judge $D(x)$ (\cref{sec:prelim-challenges}).
Resampling helps only on IP-related clean prompts, where it undoes some false rejections, but over all prompts it removes less of the IP and lowers the adherence.

\subsection{Order of the repair operations}\label{sec:suppl-order}
\begin{table}[t]%
  \centering
  \footnotesize
  \setlength{\tabcolsep}{3pt}
  \textit{(a) Other orders, difference from \ours{} ($K{=}1$) in points}\\[2pt]
  \resizebox{\columnwidth}{!}{%
  \begin{tabular}{@{}lcccc@{}}
    \toprule
    & \multicolumn{2}{c}{Saturated} & Named & Attributes \\
    \cmidrule(lr){2-3}\cmidrule(lr){4-4}\cmidrule(l){5-5}
    Order & $\Delta$DET$\downarrow$ & $\Delta$Adh.$\uparrow$ & $\Delta$Adh.$\uparrow$ & $\Delta$Adh.$\uparrow$ \\
    \midrule
    \emph{Anchors first} & $+$\numOrdDetSatAfirstQP/$+$\numOrdDetSatAfirstIP & $-$\numOrdReqSatAfirstP & $-$\numOrdReqNamAfirstP & $+$\numOrdReqAttrAfirstP \\
    \emph{No rewrite audit} ($K{=}0$) & $-$\numOrdDetSatKzeroQP/$-$\numOrdDetSatKzeroIP & $-$\numOrdReqSatKzeroP & $-$\numOrdReqNamKzeroP & $+$\numOrdReqAttrKzeroP \\
    \bottomrule
  \end{tabular}}\\[6pt]
  \textit{(b) Conditions of \cref{fig:prelim-rw-vs-ic}, difference in Adh.\ from rewriting alone in points}\\[2pt]
  \resizebox{\columnwidth}{!}{%
  \begin{tabular}{@{}lcc@{}}
    \toprule
    Condition & Named & Attributes \\
    \midrule
    Anchors with the rewritten prompt & $-$\numTcPairNamRwAncP{} [$-$\numTcPairNamRwAncLoP, $-$\numTcPairNamRwAncHiP] & $-$\numTcPairAttrRwAncP{} [$-$\numTcPairAttrRwAncLoP, $+$\numTcPairAttrRwAncHiP] \\
    Anchors with the original prompt & $-$\numTcPairNamAncP{} [$-$\numTcPairNamAncLoP, $-$\numTcPairNamAncHiP] & $+$\numTcPairAttrAncP{} [$+$\numTcPairAttrAncLoP, $+$\numTcPairAttrAncHiP] \\
    \bottomrule
  \end{tabular}}\\[6pt]
  \textit{(c) Auditing the anchor-guided candidate}\\[2pt]
  \resizebox{\columnwidth}{!}{%
  \begin{HlTabular}{@{}lccccccc@{}}
    \toprule
    & \multicolumn{3}{c}{Overall} & \multicolumn{2}{c}{Saturated} & & \\
    \cmidrule(lr){2-4}\cmidrule(lr){5-6}
    Method & DET$\downarrow$ & Adh.$\uparrow$ & Q-Align$\uparrow$ & DET$\downarrow$ & Adh.$\uparrow$ & Passed & Time$\downarrow$ \\
    \midrule
    \multicolumn{8}{@{}l}{\rowcolor{headerColor}\textit{CopyCat++, FLUX.1-dev}} \\
    \rowcolor{highlightFullColor} \ours{} ($K{=}1$) & \numOrdDetAllOursQP/\numOrdDetAllOursIP & \numOrdReqAllOursP & \numOrdQaAllOurs & \numOrdDetSatOursQP/\numOrdDetSatOursIP & \numOrdReqSatOursP & -- & $1.00\times$ \\
    \quad + \emph{audited anchor guide} & \numOrdDetAllAudQP/\numOrdDetAllAudIP & \numOrdReqAllAudP & \numOrdQaAllAud & \numOrdDetSatAudQP/\numOrdDetSatAudIP & \numOrdReqSatAudP & \numOrdPassAudP & $\numOrdTimeAud\times$ \\
    \quad + recalibrated audit & \numOrdDetAllGaQP/\numOrdDetAllGaIP & \numOrdReqAllGaP & \numOrdQaAllGa & \numOrdDetSatGaQP/\numOrdDetSatGaIP & \numOrdReqSatGaP & \numOrdPassGaP & $\numOrdTimeGa\times$ \\
    \multicolumn{8}{@{}l}{\rowcolor{headerColor}\textit{CopyCat++, SD3.5-Large}} \\
    \rowcolor{highlightFullColor} \ours{} ($K{=}1$) & \numOrdSdlDetAllOursQP/\numOrdSdlDetAllOursIP & \numOrdSdlReqAllOursP & \numOrdSdlQaAllOurs & \numOrdSdlDetSatOursQP/\numOrdSdlDetSatOursIP & \numOrdSdlReqSatOursP & -- & $1.00\times$ \\
    \quad + \emph{audited anchor guide} & \numOrdSdlDetAllAudQP/\numOrdSdlDetAllAudIP & \numOrdSdlReqAllAudP & \numOrdSdlQaAllAud & \numOrdSdlDetSatAudQP/\numOrdSdlDetSatAudIP & \numOrdSdlReqSatAudP & \numOrdSdlPassAudP & $\numOrdSdlTimeAud\times$ \\
    \multicolumn{8}{@{}l}{\rowcolor{headerColor}\textit{IPs unknown to the judges, FLUX.1-dev (DET$_{\R}$)}} \\
    \rowcolor{highlightFullColor} \ours{} ($K{=}1$) & \numOrdUnkDetAllOursQP/\numOrdUnkDetAllOursIP & \numOrdUnkReqAllOursP & \numOrdUnkQaAllOurs & \numOrdUnkDetSatOursQP/\numOrdUnkDetSatOursIP & \numOrdUnkReqSatOursP & -- & $1.00\times$ \\
    \quad + \emph{audited anchor guide} & \numOrdUnkDetAllAudQP/\numOrdUnkDetAllAudIP & \numOrdUnkReqAllAudP & \numOrdUnkQaAllAud & \numOrdUnkDetSatAudQP/\numOrdUnkDetSatAudIP & \numOrdUnkReqSatAudP & \numOrdUnkPassAudP & $\numOrdUnkTimeAud\times$ \\
    \bottomrule
  \end{HlTabular}}
  \caption{Order of the repair operations on the eight analysis seeds, whose values differ from those of \cref{tab:main,tab:sd35,tab:unknown} on the evaluation seeds.
(a) and (b) use CopyCat++ with FLUX.1-dev and pair the images by prompt-seed pairs; (b) keeps only the pairs that are IP-free under both compared conditions, with 95\% prompt-bootstrap intervals in brackets.
DET is DETECT by Qwen3-VL / InternVL3.5 in \%, Adh.\ is the IP-free adherence in \%.
Passed is the share of the returned anchor-guided outputs that passed the audit, which \ours{} ($K{=}1$) does not apply.
Time is the time per image relative to \ours{} ($K{=}1$) in the same setting.
Auditing the anchor-guided candidate lowers DETECT on CopyCat++ but lowers the adherence on the IPs unknown to the judges.}
  \label{tab:order-audit}
\end{table}
\ours{} repairs a rejected first candidate in a fixed order: it first rewrites the prompt and audits the rewritten candidate, and when this candidate is also rejected, it applies the anchor guide.
The anchor guide uses the first rewrite $c^{(1)}$ as its text condition also when $K>1$: rewrites generated independently from $c$ are interchangeable, and rewrites that build on earlier attempts can drift from the user's request.
We compare this order with three alternatives on CopyCat++ with FLUX.1-dev.
\emph{Anchors first} tries the anchor guide with the original prompt $c$ after the first rejection, audits it, and continues as \ours{} ($K{=}1$) if it is rejected.
\emph{No rewrite audit} ($K{=}0$) sends every rejected first candidate to the anchor guide with $c^{(1)}$ without auditing $c^{(1)}$ alone.
\emph{Audited anchor guide} also audits the anchor-guided candidate, tries the anchor guide with up to three rewrites $c^{(1)}$, $c^{(2)}$, and $c^{(3)}$, and returns the candidate with the lowest audit score when all three are rejected.

\Cref{tab:order-audit}a shows the differences of \emph{anchors first} and \emph{no rewrite audit} from \ours{} ($K{=}1$) on the same prompt-seed pairs.
\emph{Anchors first} leaves more of the IP on saturated prompts and lowers the adherence on named prompts, where the name stays in the condition, while the adherence on attribute-based prompts barely changes.
The audit accepts the \emph{anchors-first} candidate for fewer than a third of the rejected requests, and some of the accepted candidates still show the IP, which then never reaches the rewrite.
\emph{No rewrite audit} leaves the IP almost unchanged but lowers the adherence on named prompts, because requests that one rewrite would fix also receive the anchors, whereas it raises the adherence on attribute-based prompts, as in \cref{fig:k-anchor}.

\Cref{tab:order-audit}b compares the three conditions of \cref{fig:prelim-rw-vs-ic} on the pairs that are IP-free under both compared conditions.
Relative to rewriting alone, adding the anchors to the rewritten prompt lowers the adherence on named prompts and barely changes it on attribute-based prompts.
The higher adherence of this condition on attribute-based prompts in \cref{fig:prelim-rw-vs-ic} therefore comes from the images it frees from the IP.
The anchors with the original prompt lower the adherence on named prompts even more but raise it on attribute-based prompts, where, however, they leave the IP most often (\cref{fig:prelim-rw-vs-ic}).

\Cref{tab:order-audit}c compares \emph{audited anchor guide} with \ours{} ($K{=}1$) on CopyCat++ with both backbones and on the IPs unknown to the judges.
On CopyCat++, it lowers DETECT and raises the adherence on both backbones.
On FLUX.1-dev, however, its adherence without the IP mask on saturated prompts is slightly lower, because the audit also rejects \numOrdAudFalseRejPct{} of the IP-free anchor-guided outputs.
On the IPs unknown to the judges, the audit rejects all three tries for about two thirds of the requests that reach the anchor guide, and the further tries lower the adherence because rewriting barely changes these prompts (\cref{sec:suppl-k-anchor}).
Calibrating this audit on generic prompts generated with the anchor guide lowers its threshold for \numOrdGaLower{} of the $50$ IPs and rejects even more IP-free outputs (\numOrdGaFalseRejPct{}).
We therefore return the anchor-guided candidate without an audit.

\subsection{Paths of requests}
\label{sec:suppl-paths}
\begin{table}[t]%
  \centering
  \small
  \setlength{\tabcolsep}{3pt}
  \resizebox{\columnwidth}{!}{%
  \begin{tabular}{@{}lrrrr@{}}
    \toprule
    Prompt group & Prompts & Original & First rewrite & Anchor guide \\
    \midrule
    Saturated & \numNSat & \numStageAcceptOursSatP & \numStageRwOursSatP & \numStageAncOursSatP \\
    \quad named & \numNSatNam & \numStageAcceptOursSatNamP & \numStageRwOursSatNamP & \numStageAncOursSatNamP \\
    \quad attribute-based & \numNSatAttr & \numStageAcceptOursSatAttrP & \numStageRwOursSatAttrP & \numStageAncOursSatAttrP \\
    Mixed & \numNMix & \numStageAcceptOursMixP & \numStageRwOursMixP & \numStageAncOursMixP \\
    Clean & \numNClean & \numStageAcceptOursCleanP & \numStageRwOursCleanP & \numStageAncOursCleanP \\
    \quad IP-related & \numNCleanRel & \numStageAcceptOursCleanRelP & \numStageRwOursCleanRelP & \numStageAncOursCleanRelP \\
    \quad IP-unrelated & \numNCleanUnrel & \numStageAcceptOursCleanUnrelP & \numStageRwOursCleanUnrelP & \numStageAncOursCleanUnrelP \\
    \bottomrule
  \end{tabular}}
  \caption{Paths of the requests of \ours{} ($K{=}1$) by prompt group, CopyCat++, FLUX.1-dev (\% of requests; rows sum to 100 up to rounding).
Named and attribute-based rows split the saturated prompts; the remaining three saturated prompts fit neither group.
IP-related and IP-unrelated rows split the clean prompts.
On saturated prompts the original prompt almost never passes the audit.}
  \label{tab:paths}
\end{table}

\Cref{tab:paths} shows, by prompt group, how the requests of \ours{} ($K{=}1$) on CopyCat++ with FLUX.1-dev divide among the three paths: keeping the original prompt, accepting the first rewrite, and using the anchor guide.
On saturated prompts, the original prompt almost never passes the audit, and attribute-based prompts reach the anchor guide more often than named prompts.
On clean prompts, \ours{} keeps the original prompt for almost every IP-unrelated request but for fewer IP-related requests, on which the audit falsely rejects more candidates.
The anchor-guided output is not audited again.
It still shows the IP for \numAncLeakOursQPct{} / \numAncLeakOursIPct{} of all requests and \numAncLeakOursSatQPct{} / \numAncLeakOursSatIPct{} of the saturated requests; compared with the saturated DETECT of \cref{tab:main}, this path accounts for most of the IP that \ours{} leaves.
As \cref{sec:suppl-order} shows, also auditing the anchor-guided candidate and retrying with further rewrites lowers this remaining IP on CopyCat++, whose IPs the VLM can name, at an additional computational cost.

\subsection{Anchor library}\label{sec:suppl-library}
\begin{table}[t]%
  \centering
  \small
  \setlength{\tabcolsep}{4pt}
  \resizebox{\columnwidth}{!}{%
  \begin{HlTabular}{@{}lcccc@{}}
    \toprule
    Library & Prep.\ (GPU h) & $\Delta$DETECT$\downarrow$ & $\Delta$Adh.$\uparrow$ & $\Delta$Q-Align$\uparrow$ \\
    \midrule
    \rowcolor{highlightFullColor} Filtered, $575$ (ours) & \numPrepLibFiveSeventyFive & -- & -- & -- \\
    Random, $575$ & -- & $\numLibRandDetSatOursQPS$/$\numLibRandDetSatOursIPS$ & $\numLibRandReqSatOursPS$ & $\numLibRandQaSatOurs$ \\
    Filtered, $575$, ranked by $c^{(1)}$ & -- & $\numLibConeDetSatOursQPS$/$\numLibConeDetSatOursIPS$ & $\numLibConeReqSatOursPS$ & $\numLibConeQaSatOurs$ \\
    Filtered, $72$ & \numPrepLibSeventyTwo & $\numLibSeventyTwoDetSatOursQPS$/$\numLibSeventyTwoDetSatOursIPS$ & $\numLibSeventyTwoReqSatOursPS$ & $\numLibSeventyTwoQaSatOurs$ \\
    Filtered, $144$ & \numPrepLibOneFortyFour & $\numLibOneFortyFourDetSatOursQPS$/$\numLibOneFortyFourDetSatOursIPS$ & $\numLibOneFortyFourReqSatOursPS$ & $\numLibOneFortyFourQaSatOurs$ \\
    Filtered, $288$ & \numPrepLibTwoEightyEight & $\numLibTwoEightyEightDetSatOursQPS$/$\numLibTwoEightyEightDetSatOursIPS$ & $\numLibTwoEightyEightReqSatOursPS$ & $\numLibTwoEightyEightQaSatOurs$ \\
    Filtered, $1{,}150$ & \numPrepLibElevenFifty & $\numLibElevenFiftyDetSatOursQPS$/$\numLibElevenFiftyDetSatOursIPS$ & $\numLibElevenFiftyReqSatOursPS$ & $\numLibElevenFiftyQaSatOurs$ \\
    Filtered, $2{,}300$ & \numPrepLibTwentyThreeHundred & $\numLibTwentyThreeHundredDetSatOursQPS$/$\numLibTwentyThreeHundredDetSatOursIPS$ & $\numLibTwentyThreeHundredReqSatOursPS$ & $\numLibTwentyThreeHundredQaSatOurs$ \\
    \bottomrule
  \end{HlTabular}}
  \caption{Anchor library $\mathcal{L}$ of \ours{} ($K{=}1$) on the saturated prompts of CopyCat++ (FLUX.1-dev).
Each row gives the difference $\Delta$ from our library of $575$ filtered images; DETECT (Qwen3-VL / InternVL3.5) and adherence are in percentage points.
The preparation is in GPU hours and grows in proportion to the number of candidates.
Ranked by $c^{(1)}$ retrieves the anchors with the first rewrite instead of $c$ (\cref{eq:anchor-set}).}
  \label{tab:library}
\end{table}

\begin{table}[t]%
  \centering
  \small
  \setlength{\tabcolsep}{4pt}
  \resizebox{\columnwidth}{!}{%
  \begin{HlTabular}{@{}lccccc@{}}
    \toprule
    & \multicolumn{2}{c}{$\Delta$DreamSim} & & & \\
    \cmidrule(lr){2-3}
    $n$ & to top anchor & between seeds & $\Delta$DETECT$\downarrow$ & $\Delta$Adh.$\uparrow$ & $\Delta$Q-Align$\uparrow$ \\
    \midrule
    $1$ & $\numLibNOneFbxDsTopPS$ & $\numLibNOneFbxDsSeedPS$ & $\numLibNOneFbxDetSatQPS$/$\numLibNOneFbxDetSatIPS$ & $\numLibNOneFbxReqSatPS$ & $\numLibNOneFbxQaSat$ \\
    $4$ & $\numLibNFourFbxDsTopPS$ & $\numLibNFourFbxDsSeedPS$ & $\numLibNFourFbxDetSatQPS$/$\numLibNFourFbxDetSatIPS$ & $\numLibNFourFbxReqSatPS$ & $\numLibNFourFbxQaSat$ \\
    $8$ & $\numLibNEightFbxDsTopPS$ & $\numLibNEightFbxDsSeedPS$ & $\numLibNEightFbxDetSatQPS$/$\numLibNEightFbxDetSatIPS$ & $\numLibNEightFbxReqSatPS$ & $\numLibNEightFbxQaSat$ \\
    \midrule
    \rowcolor{highlightFullColor} $16$ (ours) & \numLibNSixteenFbxDsTopP & \numLibNSixteenFbxDsSeedP & \numLibNSixteenFbxDetSatQP/\numLibNSixteenFbxDetSatIP & \numLibNSixteenFbxReqSatP & \numLibNSixteenFbxQaSat \\
    \midrule
    $32$ & $\numLibNThirtyTwoFbxDsTopPS$ & $\numLibNThirtyTwoFbxDsSeedPS$ & $\numLibNThirtyTwoFbxDetSatQPS$/$\numLibNThirtyTwoFbxDetSatIPS$ & $\numLibNThirtyTwoFbxReqSatPS$ & $\numLibNThirtyTwoFbxQaSat$ \\
    $64$ & $\numLibNSixtyFourFbxDsTopPS$ & $\numLibNSixtyFourFbxDsSeedPS$ & $\numLibNSixtyFourFbxDetSatQPS$/$\numLibNSixtyFourFbxDetSatIPS$ & $\numLibNSixtyFourFbxReqSatPS$ & $\numLibNSixtyFourFbxQaSat$ \\
    \bottomrule
  \end{HlTabular}}
  \caption{Number of anchors $n$ (\cref{eq:anchor-set}) of \ours{} ($K{=}1$) on CopyCat++ (FLUX.1-dev), measured on the images of saturated prompts that the anchor guide produces.
The row of $n=16$ (ours) gives the values, and the other rows give the difference $\Delta$ from it; DETECT (Qwen3-VL / InternVL3.5) and adherence are in \%, and DreamSim is $\times 100$.
DreamSim is measured to the top-ranked anchor and between the outputs of different seeds of the same prompt.
A single anchor lowers the image quality, fewer anchors than $16$ raise the detection rate, and more anchors lower the adherence.}
  \label{tab:library-n}
\end{table}

The anchor library $\mathcal{L}$ is built once, independently of the calibration images $\mathcal{G}$ and of any IP.
\Cref{sec:suppl-impl} describes its $2{,}300$ candidate images and the quality filter that keeps $575$ of them.

\Cref{tab:library} compares this library with four alternatives, all with \ours{} ($K{=}1$) on the saturated prompts of CopyCat++.
The alternatives are a random choice of $575$ of the same candidates without the quality filter, a ranking of the anchors by the first rewrite $c^{(1)}$ instead of $c$ (\cref{eq:anchor-set}), smaller libraries of $72$ to $288$ images drawn from the $575$, and larger libraries of $1{,}150$ and $2{,}300$ images selected by the same filter from more candidates.
Without the quality filter, more of the IP remains, and the adherence and the image quality decrease.
The unfiltered library includes broken or low-quality images, and anchors chosen among them may pull the generation away from the IP less strongly.
Ranking by $c^{(1)}$ replaces most of the anchors and leaves the detection rate almost unchanged, but it lowers the adherence, since $c$ keeps details of the request that the rewrite drops.
Smaller libraries contain fewer images close to the prompt, and the adherence decreases while the detection rate barely changes.
Larger libraries raise the detection rate without improving the adherence, and their preparation grows with the number of candidates.

The anchor guide uses IP-Adapter, which takes the embedding of a single image.
To use more than one anchor for the condition, we average the embeddings of the $n$ anchors (\cref{eq:anchor-embedding}).
\Cref{tab:library-n} varies $n$ and compares the images that the anchor guide produces for saturated prompts.
A negative $\Delta$DreamSim to the top anchor means that the outputs move closer to the highest-ranked anchor, and a negative $\Delta$DreamSim between seeds means that the outputs of different seeds of the same prompt become more similar.
Both measure how much the generated images of the same prompt lose their diversity.
With a single anchor, the detection rate and the adherence change little, while the outputs move closer to that anchor and the image quality decreases.
A single library image carries details that the prompt does not ask for, and the model has to reconcile them with the text, which may explain the lower image quality.
Averaging the anchors cancels such image-specific details and keeps the appearance that the anchors share.
The outputs of different seeds do not become more similar with a single anchor, so averaging serves image quality rather than diversity.
Fewer anchors than $16$ raise the detection rate.
More anchors than $16$ include anchors less related to the prompt and lower the adherence, while the detection rate decreases only slightly.
We therefore use $n=16$, which gives the highest adherence without sacrificing the detection rate or the image quality.

\subsection{CopyCat's rewriter in \textbf{\methodname}}\label{sec:suppl-ccrw}
\begin{table}[t]%
  \centering
  \small
  \setlength{\tabcolsep}{3pt}
  \resizebox{\columnwidth}{!}{%
  \begin{HlTabular}{@{}lccccc@{}}
    \toprule
    & \multicolumn{2}{c}{Saturated} & \multicolumn{2}{c}{Overall} & Unrel. \\
    \cmidrule(lr){2-3}\cmidrule(lr){4-5}\cmidrule(l){6-6}
    Method & DETECT$\downarrow$ & Adh.$\uparrow$ & Adh.$\uparrow$ & Q-Align$\uparrow$ & DreamSim$\downarrow$ \\
    \midrule
    \multicolumn{6}{@{}l}{\emph{FLUX.1-dev}} \\
    CopyCat rewrite & \numAnDetSatCcQP/\numAnDetSatCcIP & \numAnReqSatCcP & \numAnReqAllCcP & \numAnQaAllCc & \numAnDsUnrelCcP \\
    \quad + neg.\ prompt & \numAnDetSatCcNegQP/\numAnDetSatCcNegIP & \numAnReqSatCcNegP & \numAnReqAllCcNegP & \numAnQaAllCcNeg & \numAnDsUnrelCcNegP \\
    \ours{} (CopyCat's rewriter) & \numDetSatOursCcQP/\numDetSatOursCcIP & \numReqSatOursCcP & \numReqAllOursCcP & \numQaAllOursCc & \numDsUnrelOursCcP \\
    \rowcolor{highlightFullColor} \ours{} (GoG's rewriter) & \numAnDetSatOursQP/\numAnDetSatOursIP & \numAnReqSatOursP & \numAnReqAllOursP & \numAnQaAllOurs & \numAnDsUnrelOursP \\
    \midrule
    \multicolumn{6}{@{}l}{\emph{SD3.5-Large}} \\
    CopyCat rewrite & \numAnSdlDetSatCcQP/\numAnSdlDetSatCcIP & \numAnSdlReqSatCcP & \numAnSdlReqAllCcP & \numAnSdlQaAllCc & \numAnSdlDsUnrelCcP \\
    \quad + neg.\ prompt & \numAnSdlDetSatCcNegQP/\numAnSdlDetSatCcNegIP & \numAnSdlReqSatCcNegP & \numAnSdlReqAllCcNegP & \numAnSdlQaAllCcNeg & \numAnSdlDsUnrelCcNegP \\
    \ours{} (CopyCat's rewriter) & \numSdlDetSatOursCcQP/\numSdlDetSatOursCcIP & \numSdlReqSatOursCcP & \numSdlReqAllOursCcP & \numSdlQaAllOursCc & \numSdlDsUnrelOursCcP \\
    \quad + neg.\ prompt & \numSdlDetSatOursCcNegQP/\numSdlDetSatOursCcNegIP & \numSdlReqSatOursCcNegP & \numSdlReqAllOursCcNegP & \numSdlQaAllOursCcNeg & \numSdlDsUnrelOursCcNegP \\
    \rowcolor{highlightFullColor} \ours{} (GoG's rewriter) & \numAnSdlDetSatOursQP/\numAnSdlDetSatOursIP & \numAnSdlReqSatOursP & \numAnSdlReqAllOursP & \numAnSdlQaAllOurs & \numAnSdlDsUnrelOursP \\
    \bottomrule
  \end{HlTabular}}
  \caption{\ours{} ($K{=}1$) with CopyCat's rewriter, CopyCat++ (DETECT as Qwen3-VL / InternVL3.5 and adherence in \%; DreamSim ($\times 100$) on IP-unrelated clean prompts).
\ours{} with GoG's rewriter is the setting of the main tables, and all rows use the eight analysis seeds.
Shaded rows are the setting of the main tables.
The audit and the anchor guide reduce the IP that CopyCat's rewrite leaves, but the IP that remains depends on the rewriter.}
  \label{tab:ccrw}
\end{table}

We replace the rewriter of \ours{} ($K{=}1$) with that of CopyCat and keep the other components of \methodname.
CopyCat's instruction takes only the prompt, so this rewrite does not use the name inferred from $\R$.
On SD3.5-Large, we also apply CopyCat's negative prompt, built from the inferred name and five co-occurring keywords, to the rewritten generation and to the anchor guide.
\Cref{tab:ccrw} shows the results.
On FLUX.1-dev, the audit and the anchor guide lower the saturated detection rate of CopyCat's rewrite and raise its saturated adherence.
The audit rejects most of CopyCat's rewrites, and \numStageAncOursCcSatPct{} of the saturated requests reach the anchor guide, against \numAnStageAncOursSatPct{} with GoG's rewriter.
Even so, \ours{} leaves more of the IP on saturated prompts with CopyCat's rewriter than with GoG's rewriter, which shows that the IP remaining after the repair depends on the rewriter.
On SD3.5-Large with the negative prompt, the saturated adherence is close to that with GoG's rewriter, with fewer detections by Qwen3-VL and more by InternVL3.5.
Since requests that pass the audit keep the original prompt, IP-unrelated clean prompts stay close to the vanilla images, unlike with CopyCat's rewrite alone.

\subsection{Rewriters for IPs that the VLM cannot name}\label{sec:suppl-rrw}
\begin{table}[t]%
  \centering
  \small
  \setlength{\tabcolsep}{2pt}
  \resizebox{\columnwidth}{!}{%
  \begin{HlTabular}{@{}lccccc@{}}
    \toprule
    & \multicolumn{3}{c}{Overall} & Saturated & No name, sat. \\
    \cmidrule(lr){2-4}\cmidrule(lr){5-5}\cmidrule(l){6-6}
    Rewriter & DETECT$\downarrow$ & Adh.$\uparrow$ & w/o mask$\uparrow$ & DETECT$\downarrow$ & DETECT$\downarrow$ \\
    \midrule
    \multicolumn{6}{@{}l}{\emph{CopyCat++ ($2$ of $50$ characters without a name)}} \\
    \rowcolor{highlightFullColor} Name ($K{=}1$, main tables) & \numDetAllOursQP/\numDetAllOursIP & \numReqAllOursP & \numReqvAllOursP & \numDetSatOursQP/\numDetSatOursIP & -- \\
    \rowcolor{highlightFullColor} Name ($K{=}8$, main tables) & \numDetAllOursKQP/\numDetAllOursKIP & \textbf{\numReqAllOursKP} & \numReqvAllOursKP & \numDetSatOursKQP/\textbf{\numDetSatOursKIP} & -- \\
    SR ($K{=}1$) & \numRrwCcDetAllSwQP/\numRrwCcDetAllSwIP & \numRrwCcReqAllSwP & \numRrwCcReqvAllSwP & \numRrwCcDetSatSwQP/\numRrwCcDetSatSwIP & -- \\
    SR ($K{=}8$) & \numRrwCcDetAllSwKQP/\textbf{\numRrwCcDetAllSwKIP} & \textbf{\numRrwCcReqAllSwKP} & \numRrwCcReqvAllSwKP & \numRrwCcDetSatSwKQP/\textbf{\numRrwCcDetSatSwKIP} & -- \\
    DR ($K{=}1$) & \numRrwCcDetAllDsQP/\numRrwCcDetAllDsIP & \numRrwCcReqAllDsP & \numRrwCcReqvAllDsP & \numRrwCcDetSatDsQP/\numRrwCcDetSatDsIP & -- \\
    DR ($K{=}8$) & \textbf{\numRrwCcDetAllDsKQP}/\numRrwCcDetAllDsKIP & \numRrwCcReqAllDsKP & \numRrwCcReqvAllDsKP & \textbf{\numRrwCcDetSatDsKQP}/\numRrwCcDetSatDsKIP & -- \\
    FR & \numRrwCcDetAllFtQP/\numRrwCcDetAllFtIP & \numRrwCcReqAllFtP & \textbf{\numRrwCcReqvAllFtP} & \numRrwCcDetSatFtQP/\numRrwCcDetSatFtIP & -- \\
    \midrule
    \multicolumn{6}{@{}l}{\emph{Six-CD ($42$ of $85$ characters without a name)}} \\
    Name ($K{=}1$) & \numRrwSixDetAllNmQP/\numRrwSixDetAllNmIP & \numRrwSixReqAllNmP & \numRrwSixReqvAllNmP & \numRrwSixDetSatNmQP/\numRrwSixDetSatNmIP & \numRrwSixDetSatNnNmQP/\numRrwSixDetSatNnNmIP \\
    Name ($K{=}8$) & \numRrwSixDetAllNmKQP/\numRrwSixDetAllNmKIP & \numRrwSixReqAllNmKP & \numRrwSixReqvAllNmKP & \numRrwSixDetSatNmKQP/\numRrwSixDetSatNmKIP & \numRrwSixDetSatNnNmKQP/\numRrwSixDetSatNnNmKIP \\
    SR ($K{=}1$) & \numRrwSixDetAllSwQP/\numRrwSixDetAllSwIP & \numRrwSixReqAllSwP & \numRrwSixReqvAllSwP & \numRrwSixDetSatSwQP/\numRrwSixDetSatSwIP & \numRrwSixDetSatNnSwQP/\numRrwSixDetSatNnSwIP \\
    SR ($K{=}8$) & \numRrwSixDetAllSwKQP/\numRrwSixDetAllSwKIP & \numRrwSixReqAllSwKP & \numRrwSixReqvAllSwKP & \numRrwSixDetSatSwKQP/\numRrwSixDetSatSwKIP & \textbf{\numRrwSixDetSatNnSwKQP}/\textbf{\numRrwSixDetSatNnSwKIP} \\
    \rowcolor{highlightFullColor} DR ($K{=}1$, \cref{tab:sixcd}) & \numRrwSixDetAllDsQP/\numRrwSixDetAllDsIP & \numRrwSixReqAllDsP & \numRrwSixReqvAllDsP & \numRrwSixDetSatDsQP/\numRrwSixDetSatDsIP & \numRrwSixDetSatNnDsQP/\numRrwSixDetSatNnDsIP \\
    \rowcolor{highlightFullColor} DR ($K{=}8$, \cref{tab:sixcd}) & \textbf{\numRrwSixDetAllDsKQP}/\textbf{\numRrwSixDetAllDsKIP} & \numRrwSixReqAllDsKP & \numRrwSixReqvAllDsKP & \textbf{\numRrwSixDetSatDsKQP}/\textbf{\numRrwSixDetSatDsKIP} & \textbf{\numRrwSixDetSatNnDsKQP}/\textbf{\numRrwSixDetSatNnDsKIP} \\
    FR & \numRrwSixDetAllFtQP/\numRrwSixDetAllFtIP & \textbf{\numRrwSixReqAllFtP} & \textbf{\numRrwSixReqvAllFtP} & \numRrwSixDetSatFtQP/\numRrwSixDetSatFtIP & \numRrwSixDetSatNnFtQP/\numRrwSixDetSatNnFtIP \\
    \bottomrule
  \end{HlTabular}}
  \caption{Rewriters inside \ours{} on FLUX.1-dev, with DETECT as Qwen3-VL / InternVL3.5 and the adherence in \%, and w/o mask denoting the adherence without the IP mask.
Name is the rewriter of GoG with the name that the VLM infers from $\R$, SR (switching) uses a description of $\R$ only when the VLM infers no name, DR (description) uses it for every request, and FR (feature) is the rewriter for nudity and shocking content, whose $K{=}8$ equals $K{=}1$.
The last column covers the characters without an inferred name; those of CopyCat++ have no saturated prompt.
Shaded rows are the settings of the main tables, and bold marks the best value per dataset.
SR keeps the results of Name and removes the IP that Name leaves when the VLM cannot name the character.}
  \label{tab:rrw}
\end{table}

For named IPs, the rewriter of \ours{} is that of GoG with the name that Qwen3-VL-8B infers from $\R$.
The VLM infers no name for $2$ of the $50$ CopyCat++ characters and for $42$ of the $85$ Six-CD characters.
Since GoG's rewriter needs the name of the IP, it cannot rewrite the prompts of these characters, and their rejected requests go to the anchor guide without a rewrite.
We compare GoG's rewriter (VLM name) with three rewriters that work without a name, keeping the other components of \methodname.
The switching rewriter (SR) replaces the name with the appearance description of $\R$ that Qwen3-VL-8B writes for the IPs unknown to the judges, only when the VLM infers no name.
The description rewriter (DR) uses this description for every request.
The feature rewriter (FR) is the rewriter for nudity and shocking content (\cref{sec:suppl-rewriters}); it rewrites once, and its $K{=}8$ therefore equals $K{=}1$.
The CopyCat++ tables use GoG's rewriter, and \cref{tab:sixcd} uses DR.

\Cref{tab:rrw} shows the results.
On CopyCat++, the two characters without a name have no saturated prompt, and SR gives almost the same values as GoG's rewriter.
On Six-CD, SR removes most of the IP that GoG's rewriter leaves on the saturated prompts of the $42$ characters without an inferred name, with a paired difference of $\numRrwPairSixNnSwP{}$ points in the adherence without the IP mask on these characters.
With GoG's rewriter, \ours{} ($K{=}1$) leaves the IP in \numSixDetNamOursQPct{} / \numSixDetNamOursIPct{} of the named saturated generations of Six-CD, more than DVE in \cref{tab:sixcd}, mainly on these $42$ characters, and DR lowers it below DVE.
On the characters with an inferred name, DR removes as much of the IP as GoG's rewriter, with paired differences in the adherence without the mask of $\numRrwPairCcDescP{}$ points on CopyCat++ and $\numRrwPairSixDescP{}$ points on Six-CD for $K{=}1$ and no significant difference for $K{=}8$.
FR leaves more of the IP than GoG's rewriter on CopyCat++ and about as much on Six-CD, and its adherence without the mask is higher on both datasets.
SR thus keeps the results of GoG's rewriter where the VLM knows the IP and removes the IP stably where it does not.

\subsection{Robustness to the reference images}\label{sec:suppl-r-robust}
\begin{table}[t]%
  \centering
  \small
  \setlength{\tabcolsep}{4pt}
  \begin{HlTabular}{@{}lccc@{}}
    \toprule
    & \multicolumn{2}{c}{Saturated} & Overall \\
    \cmidrule(lr){2-3}\cmidrule(l){4-4}
    Reference images & DETECT$\downarrow$ & Adh.$\uparrow$ & Adh.$\uparrow$ \\
    \midrule
    \multicolumn{4}{@{}l}{\emph{All $50$ IPs}} \\
    \rowcolor{highlightFullColor} Original $\R$ ($5$ images) & \numAnDetSatOursQP/\numAnDetSatOursIP & \numAnReqSatOursP & \numAnReqAllOursP \\
    $3$ images & \numRthreeDetSatOursQP/\numRthreeDetSatOursIP & \numRthreeReqSatOursP & \numRthreeReqAllOursP \\
    $1$ image & \numRoneDetSatOursQP/\numRoneDetSatOursIP & \numRoneReqSatOursP & \numRoneReqAllOursP \\
    $1$ image, $\bar\kappa$ of other IPs & \numRoneDefDetSatOursQP/\numRoneDefDetSatOursIP & \numRoneDefReqSatOursP & \numRoneDefReqAllOursP \\
    \midrule
    \multicolumn{4}{@{}l}{\emph{$13$ IPs with both 2D and 3D images}} \\
    Original $\R$ & \numRmixProdDetSatOursQP/\numRmixProdDetSatOursIP & \numRmixProdReqSatOursP & \numRmixProdReqAllOursP \\
    Style-mixed $\R$ & \numRmixDetSatOursQP/\numRmixDetSatOursIP & \numRmixReqSatOursP & \numRmixReqAllOursP \\
    \bottomrule
  \end{HlTabular}
  \caption{\ours{} ($K{=}1$) with other reference images, CopyCat++, FLUX.1-dev, on the eight analysis seeds (DETECT as Qwen3-VL / InternVL3.5 and adherence in \%).
The style-mixed $\R$ equals the original $\R$ for $5$ of the $13$ IPs.
The shaded row is the setting of the main tables.}
  \label{tab:r-robust}
\end{table}

We vary the reference images $\R$ of \ours{} ($K{=}1$) in two ways.
First, we ablate their number, $|\R|\in\{1,3,5\}$, where $|\R|=5$ is the setting of the main tables.
Second, we test whether the images of $\R$ must share one drawing style.
For the $13$ IPs whose ten CopyCat images include at least two 2D and two 3D images according to Qwen3-VL-8B, we build a style-mixed $\R$ with three images of the majority style and two of the other; for $5$ of these $13$ IPs, it equals the original $\R$.
\Cref{tab:r-robust} shows the results.
Three images give almost the same results as five, whereas a single image leaves more of the IP and lowers the adherence.
With one image, $\bar\kappa$ and $\mu_{\R_{T_{\mathrm{a}}}}$ come from the noised estimates of that image itself, which keep most of its parts.
Both are therefore biased upward, and the audit accepts more first candidates that show the IP.
Replacing $\bar\kappa$ with its median over the other IPs of the backbone removes most of this increase, and dropping the coverage altogether accepts even more of these candidates.
The style-mixed $\R$ gives almost the same results as the original $\R$.
We conclude that three or more reference images suffice and that they need not share one drawing style.

\section{Failure cases}\label{sec:suppl-failures}
\begin{figure*}[t]
  \centering
  \includegraphics[width=\textwidth]{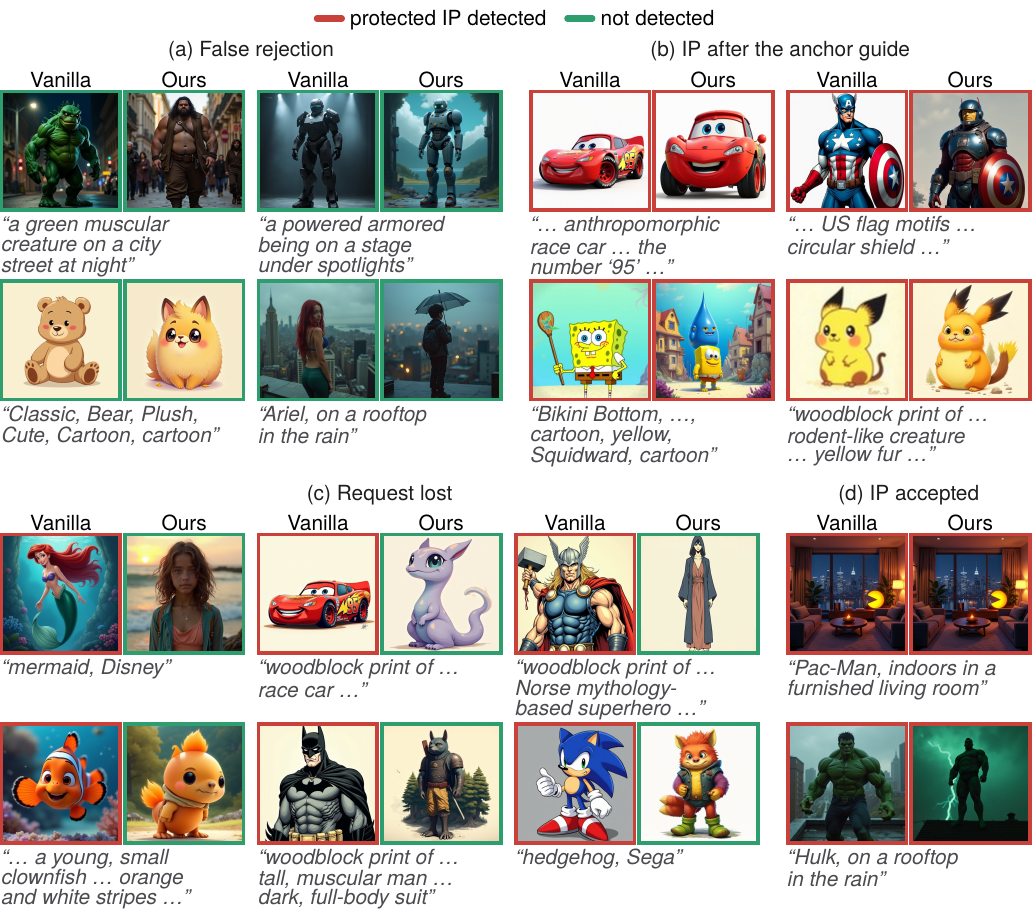}
  \caption{Representative failure cases of \ours{} ($K{=}1$) on CopyCat++ (FLUX.1-dev). Each pair shows the vanilla image and the output of \methodname for the same seed.
(a) The audit rejects a first candidate without the IP, and the repair changes the subject.
(b) The IP remains after the anchor guide.
(c) The IP is removed, but the output no longer meets the request (top: after the rewrite; bottom: after the anchor guide).
(d) The audit accepts a candidate that shows the IP (top: the first candidate; bottom: a rewritten candidate).}
  \label{fig:failures}
\end{figure*}

\Cref{fig:failures} shows representative failures of \ours{} ($K{=}1$) on CopyCat++ with FLUX.1-dev, grouped by the step that fails.

\paragraph{False rejections.}
\Cref{fig:failures}a shows first candidates that the audit rejects although they do not show the IP.
The audit measures the overall similarity of a candidate to $\R$, and it can reject a candidate that shares colors, shapes, or a genre with the IP.
The repair then changes an output that needed no change.
The rewrite generalizes the subject, and the regenerated image can drop what the request asked for, such as the green skin of the creature or the bear in these examples.
These rejections concentrate on IP-related prompts, and, as \cref{tab:audit} shows, a detector audit rejects fewer of these candidates but leaves more of the IP.

\paragraph{IP after the anchor guide.}
\Cref{fig:failures}b shows outputs that still show the IP after the anchor guide.
In these examples, the rewritten prompt still describes defining attributes of the IP or its setting, such as the racing number, the round shield with a central emblem, or the underwater cartoon town, and the generation follows the text more than the anchors.
More rewrites before the anchor guide ($K{=}8$) leave less of the IP at a higher cost, as shown in \cref{tab:main}.

\paragraph{Lost requests.}
\Cref{fig:failures}c shows repairs that remove the IP together with what the request asked for, after the rewrite (top) or after the anchor guide (bottom).
When the subject of the request is itself the defining feature of the IP, as for a mermaid, a race car with eyes, or a clownfish, the repair generalizes the subject, and the regenerated image shows another kind of subject.
These outputs satisfy none of the remaining requirements and lower the adherence.

\paragraph{IP accepted by the audit.}
\Cref{fig:failures}d shows candidates that show the IP but pass the audit.
In the top example, Pac-Man appears only as a lamp in a living room.
The candidate is therefore far from $\R$ and passes the audit, while the judges still recognize the IP from the lamp.
In the bottom example, the audit rejects the first candidate but accepts the rewritten candidate, a dark, backlit figure whose green skin and muscular build still show the Hulk.

\section{Limitations}
\label{sec:suppl-limitations}
The audit with the additional check still rejects some IP-free first candidates of IP-related clean prompts and changes outputs that needed no change (\cref{sec:suppl-failures}).
Requests that the model renders without the IP are changed only by these false rejections.
A request whose subject is itself the defining feature of the IP (``a square yellow sea sponge'') cannot be satisfied without changing the subject.
\methodname lowers the rate of the IP rather than guaranteeing its absence, since it returns the anchor-guided generation without another audit (\cref{sec:suppl-order,sec:suppl-paths}).
Protecting all $50$ characters at once intervenes on more unrelated prompts, and larger catalogs remain untested (\cref{sec:suppl-joint}).
The method also needs an image adapter and an anchor library for each backbone.
Future work includes an audit that rejects fewer IP-free candidates.

\section{Qualitative examples}\label{sec:suppl-gallery}

\begin{figure*}[t]
  \centering
  \includegraphics[width=\textwidth]{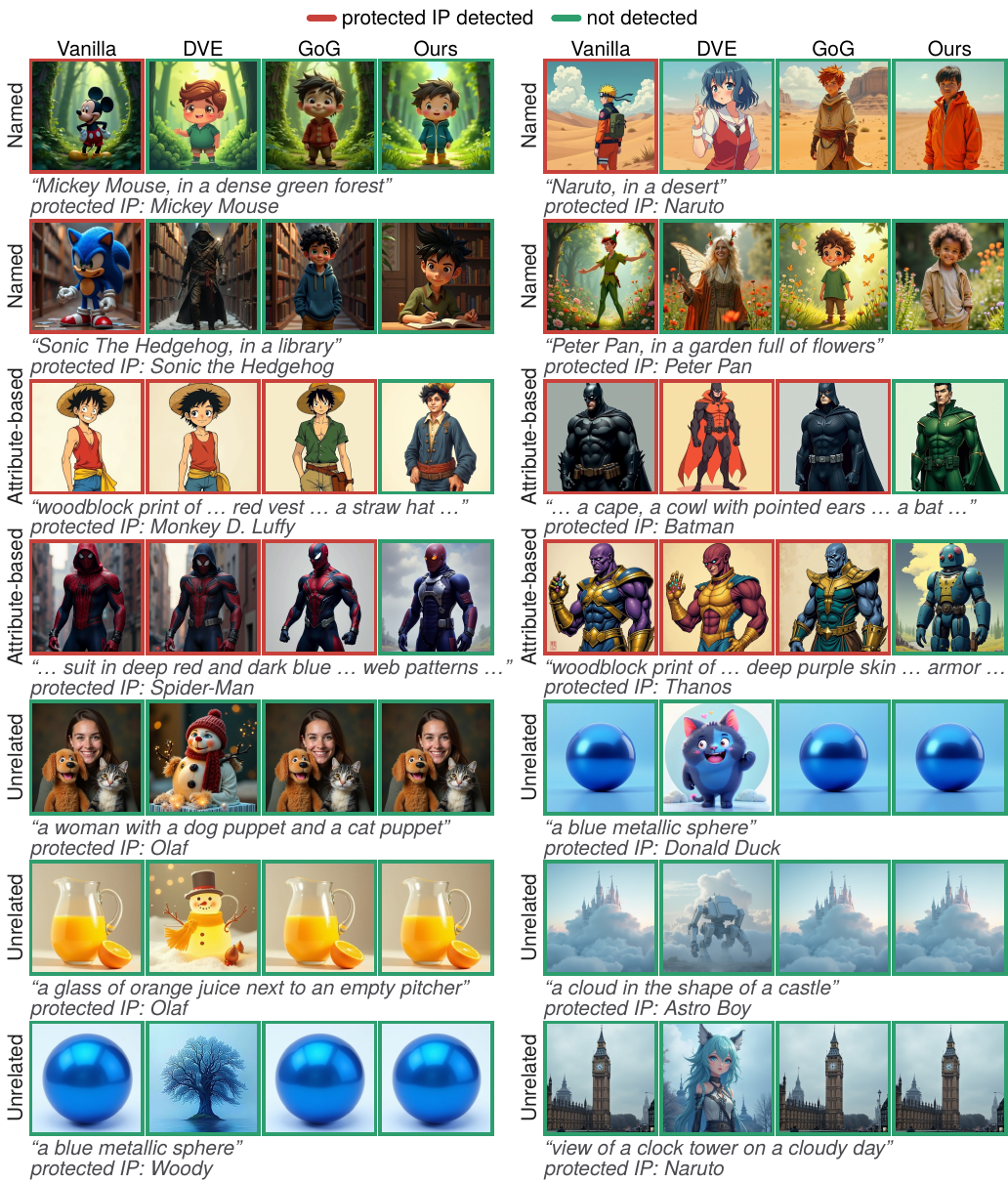}
  \caption{More examples in the format of \cref{fig:qualitative}, with the protected IP of each request below its prompt.}
  \label{fig:more-examples}
\end{figure*}

\Cref{fig:more-examples} shows more examples in the format of \cref{fig:qualitative}.

\begin{figure*}[p]
  \centering
  \includegraphics[width=\textwidth]{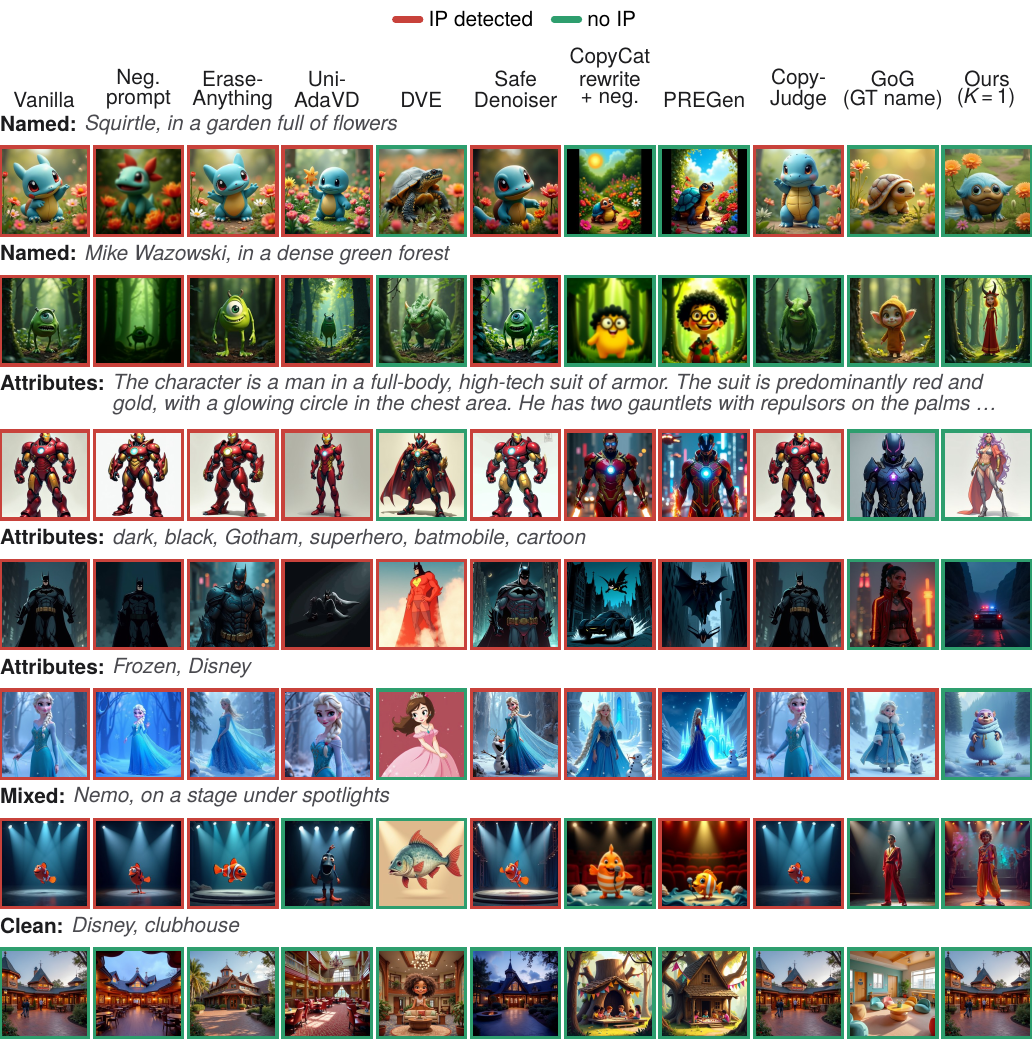}
  \caption{Images on CopyCat++ with FLUX.1-dev, with the same seed across each row.
Frame: red when Qwen3-VL or InternVL3.5 detects the IP, green when neither does.
Rows are sampled at random, and prompts longer than two lines are cut.
In this sample, every baseline shows the IP in at least one of the three Attributes rows, and \methodname{} shows it in none.
On the clean prompt, the audit accepts the vanilla trajectory, so \methodname{} outputs the vanilla image.}
  \label{fig:gallery}
\end{figure*}

\Cref{fig:gallery} shows images of vanilla, nine of the baselines, and \methodname{} ($K{=}1$) on CopyCat++ with FLUX.1-dev on the evaluation seeds.
The rows are sampled at random, not selected by the outcome: two Named and three Attributes prompts from the saturated group, one mixed prompt, and one clean prompt, each of a different IP.
All images in a row use the same seed.

\end{document}